\documentclass{article}
\usepackage[normalem]{ulem}

\usepackage{graphicx} 

\usepackage{booktabs}
\usepackage{siunitx}
\usepackage{float}
\usepackage{placeins}
\usepackage{needspace}
\usepackage{enumitem}

\usepackage{titlesec}

\usepackage[a4paper,margin=1in]{geometry}

\usepackage{amsmath,amssymb,amsthm,mathtools}
\usepackage{bm}

\usepackage{enumitem}
\usepackage{comment}

\usepackage{tikz}
\usetikzlibrary{positioning,arrows.meta,shapes.geometric}
\usepackage{xcolor}
\usepackage{longtable}

\usepackage[colorlinks=true,linkcolor=blue,citecolor=blue,urlcolor=blue]{hyperref}

\newtheorem{theorem}{Theorem}
\newtheorem{lemma}{Lemma}

\newtheorem{remark}{Remark}

\DeclareMathOperator{\dist}{dist}
\DeclareMathOperator{\reach}{reach}
\DeclareMathOperator{\vol}{vol}
\DeclareMathOperator*{\argmin}{arg\,min}

\newcommand{\R}{\mathbb{R}}
\newcommand{\E}{\mathbb{E}}

\newcommand{\dd}{\,\mathrm{d}}

\newcommand{\ip}[2]{\left\langle #1,#2\right\rangle}
\newcommand{\norm}[1]{\left\lVert #1\right\rVert}
\newcommand{\Jac}{\mathcal J}

\DeclareRobustCommand{\zhairev}[2]{%
  {\color{red}%
    \ifmmode
      \text{\sout{\ensuremath{#1}}}\,#2%
    \else
      \sout{#1}\ #2%
    \fi
  }%
}

\DeclareRobustCommand{\zhangrev}[2]{%
  {\color{purple}%
    \ifmmode
      \text{\sout{\ensuremath{#1}}}\,#2%
    \else
      \sout{#1}\ #2%
    \fi
  }%
}

\title{Implicit Manifold Reconstruction by Potential Learning with Diffusion Score Function}
\author{Shiliang Zhang \quad Yiming Xu \quad Jiayu Zhai\textsuperscript{*}}

\date{}

\begin{document}

\nocite{Isomap,LLE,LaplacianEigenmaps,NiyogiSmaleWeinberger2008,MovingLeastSquares,PoissonReconstruction,DensityRidges,SAL,IGR,NeuralPull,DiGS,SSP,NNVIPSS,DWG,SongEtAl2021,FeffermanMitterNarayanan2016,StanczukEtAl2024,KamkariEtAl2024,KharitenkoEtAl2026,liu2025improving,DeBortoliEtAl2024,AamariLevrard2019,BoucheronLugosiMassart2013,AbsilMahonyAndrews2005,pavlova_low_noise,zhang_score_decomp,FukunagaHostetler1975,ComaniciuMeer2002,Bentley1975,LorensenCline1987,Koch2019ABC,Du2023EnergyDiffusion,Chao2023ConservativeScore,HorvatPfister2024GaugeFreedom,sitzmann2020siren}

\maketitle

\begingroup
\small
\noindent Institute of Mathematical Sciences, ShanghaiTech University, Shanghai 201210, China\par
\smallskip
\noindent\textbf{Corresponding author:} Jiayu Zhai\textsuperscript{*} (\href{mailto:zhaijy@shanghaitech.edu.cn}{\nolinkurl{zhaijy@shanghaitech.edu.cn}})\par
\smallskip
\noindent\textbf{Other authors:} Shiliang Zhang (\href{mailto:zhangshiliang502@gmail.com}{\nolinkurl{zhangshiliang502@gmail.com}})\par
\noindent Yiming Xu (\href{mailto:misakasagiri73@gmail.com}{\nolinkurl{misakasagiri73@gmail.com}})\par
\endgroup
\medskip

\begingroup
\small
\renewenvironment{abstract}
  {\noindent\textbf{\abstractname}\par\smallskip}
  {\par\medskip}
\begin{abstract}
We propose a score-guided potential learning framework for implicit manifold
reconstruction from unoriented point clouds.
In the variance-exploding diffusion process, adding isotropic Gaussian noise
$\phi_\sigma$ of scale $\sigma$ to a manifold-supported distribution $\mu$
produces the marginal density $p_\sigma = \phi_\sigma * \mu$
with score $s_\sigma = \nabla \log p_\sigma$.
We prove that, uniformly in an $O(\sigma)$-tubular neighborhood of the
target manifold $M$, the scaled score satisfies
$\sigma^2 s_\sigma(x) = \pi(x) - x + O(\sigma^2)$,
where $\pi(x)$ denotes the nearest-point projection onto $M$.
We compute an empirical score directly from the input point cloud
using Gaussian-weighted sample barycenters.
We establish a pointwise high-probability projection estimate.
We then learn a potential $H_\theta = \frac{1}{2}\Phi_\theta^2$
by fitting the empirical score displacement near the manifold
and retaining score-direction alignment outside this region.
Under suitable assumptions, we prove that the learned potential remains
strictly positive away from the manifold, thereby excluding unsupported
exterior zero components.
Numerical experiments demonstrate accurate reconstruction and effective
suppression of ghost surfaces.
\end{abstract}

\medskip
\noindent\textbf{Mathematics Subject Classification (MSC) 2020}

\noindent
65D18 (primary);
53Z50, 68T07 (secondary).

\par
\endgroup
\medskip

\section{Introduction}

Reconstructing a smooth manifold from a finite point cloud is a fundamental
problem in geometry processing, computer vision, and high-dimensional data
analysis. Given samples
$
    X=\{x_i\}_{i=1}^N\subset\mathbb R^D
$
from an unknown low-dimensional manifold $\mathcal M$, our goal is to recover
a continuous representation of $\mathcal M$ in the original ambient space,
rather than merely embedding or denoising the observed points.

Classical manifold-learning methods construct low-dimensional coordinates,
while denoising methods return corrected point samples
\cite{Isomap,LLE,LaplacianEigenmaps}. More direct reconstruction approaches,
including triangulation, moving least squares, Poisson reconstruction, and
density-ridge methods, recover geometric objects in the ambient space
\cite{NiyogiSmaleWeinberger2008,MovingLeastSquares,
PoissonReconstruction,DensityRidges}. However, they often require oriented
normals, tangent-space estimation, mesh connectivity, or iterative geometric
procedures, and may not provide a differentiable implicit
representation.

\begin{figure}[t]
    \centering
    \includegraphics[width=\linewidth]
    {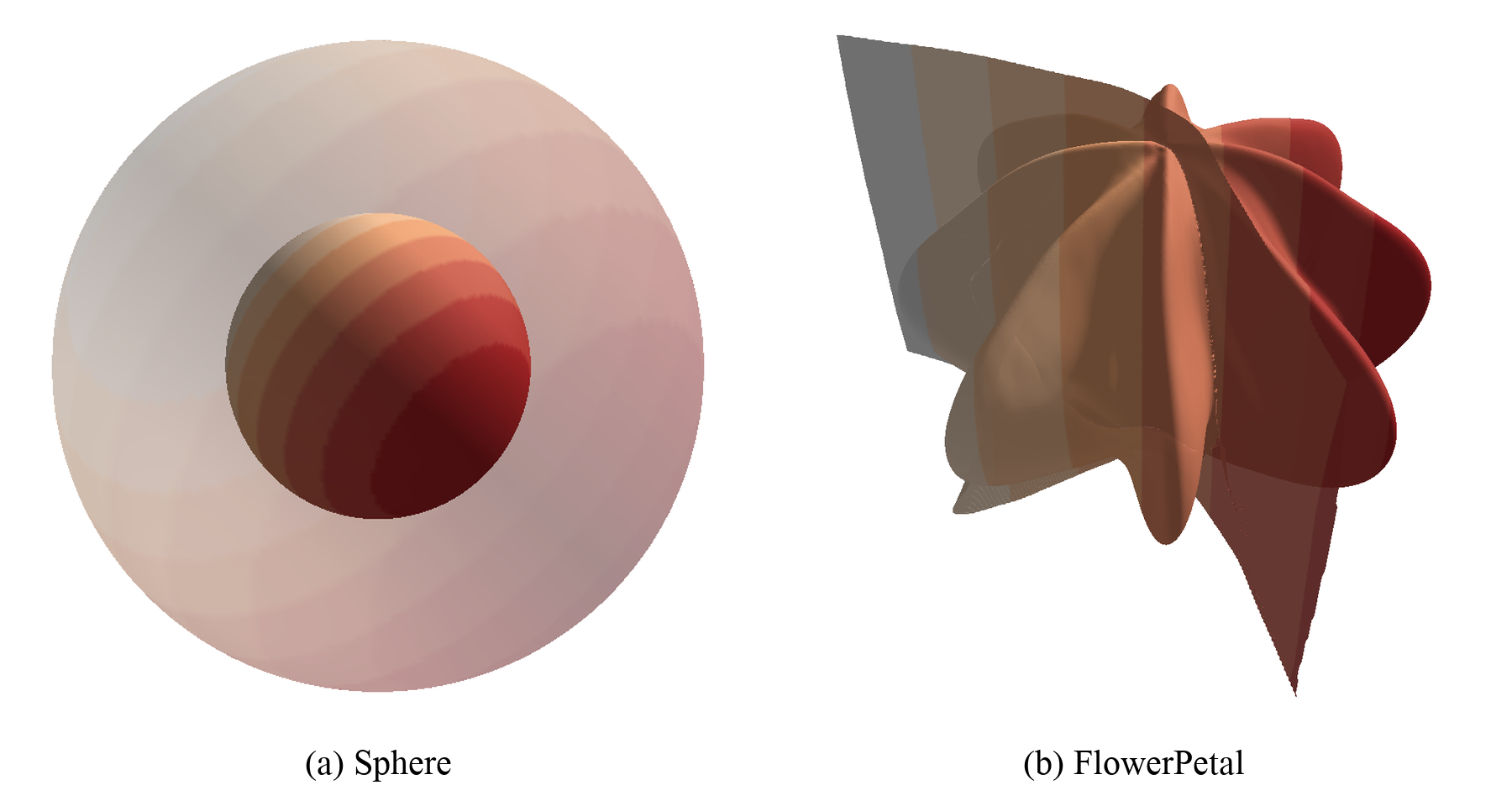}
    \caption{
        Representative ghost-zero failure modes.
        (a) The case that reconstructs an additional closed zero-level
        component inside the target sphere.
        (b) The case that produces a fragmented zero-level set with
        spurious sheets extending away from the sampled manifold.
    }
    \label{fig:ghost_surface_examples}
\end{figure}

Neural implicit methods instead represent the manifold as the zero level set
of a scalar field,
\[
    \widehat{\mathcal M}_\theta
    :=
    \{x\in\mathbb R^D:\Phi_\theta(x)=0\}.
\]
Although some methods can learn such representations from unoriented point
clouds using unsigned distances, geometric regularization, pull-back losses,
or auxiliary vector fields
\cite{SAL,IGR,NeuralPull,DiGS,SSP,NNVIPSS,DWG},
their supervision is mainly local. Consequently, a model may fit the observed points well while still producing fragmented zero level sets or spurious zero-level components away from the data. 
Representative failure modes are shown in
Fig.~\ref{fig:ghost_surface_examples}.

In the remainder of this paper, we refer to these unsupported components as ghost surfaces. The main challenge is therefore to construct an implicit field
that accurately captures the manifold locally while remaining globally free
of unsupported zero components.

Our work is inspired by the remarkable generative ability of score-based
diffusion models. A diffusion model gradually perturbs the data distribution
into a simple noise distribution through a forward stochastic process and then generates
new samples by approximately reversing this process. A central quantity in the
reverse process is the time-dependent score function
$
    s_t(x)
    :=
    \nabla_x \log p_t(x),
$
where $p_t$ denotes the probability density of the perturbed data at noise
level $t$. The score specifies the direction of the steepest increase of the
log-density and provides the essential drift information required to transport
noisy samples back toward the data distribution
\cite{SongEtAl2021}.

One geometric explanation for the success of diffusion models is closely
related to the manifold hypothesis. Although natural data such as images,
shapes, and physical observations are represented in a high-dimensional
ambient space, their meaningful variations are often assumed to concentrate
on or near a much lower-dimensional manifold
\cite{FeffermanMitterNarayanan2016}. Under this viewpoint, generating realistic
data requires the model to recover not only the probability density of the
observations, but also the geometric support on which meaningful observations
are concentrated.

Several recent works have revealed increasingly precise geometric information
encoded by diffusion scores. Sta\'nczuk et al.
\cite{StanczukEtAl2024} showed that, in the low-noise regime, the score near
the data manifold is asymptotically aligned with its normal direction.
Kamkari et al. \cite{KamkariEtAl2024} further leveraged the Fokker--Planck
structure of diffusion models to develop an estimator of the local intrinsic
dimension of the data manifold.More
recently, Kharitenko et al. \cite{KharitenkoEtAl2026} established a
quantitative relation between the score and the nearest-point projection,
showing that
\[
    x+\sigma^2\nabla\log p_\sigma(x)
    \to \pi(x)
\]
as $\sigma\to0$ in a tubular neighborhood. Together, these results suggest
that the score encodes rich local geometry that can be exploited for manifold
reconstruction.

Motivated by this observation, we ask whether the geometric information
contained in the score can be used not only to generate individual data
samples, but also to reconstruct the entire manifold on which those samples
lie. In score-based generation, the learned score guides a noisy point toward
the data distribution. In our setting, we instead use the score field as
geometric supervision in the ambient space and seek to recover the geometric
object toward which nearby points are directed.

Our method reconstructs the manifold by transferring the geometric
information encoded by a Gaussian-smoothed score into a neural implicit
potential. Let $\mu$ be supported on an unknown manifold
$\mathcal M\subset\mathbb R^D$, and define
$
    p_\sigma=\varphi_\sigma*\mu,
$ $
    s_\sigma=\nabla\log p_\sigma .
$
For sufficiently small $\sigma$, we prove that, uniformly in an
$O(\sigma)$-tubular neighborhood of $\mathcal M$,
\[
    \sigma^2s_\sigma(x)
    =
    \pi(x)-x+O(\sigma^2),
\]
where $\pi(x)$ is the nearest-point projection onto $\mathcal M$.
Thus, the negative scaled score approximates the normal displacement
from the manifold to an ambient query point.

This relation naturally connects the score with the squared-distance
potential $H(x)=\frac12d_{\mathcal M}(x)^2$, whose gradient satisfies
\[
    \nabla H(x)
    =
    x-\pi(x)
    =
    -\sigma^2s_\sigma(x)+O(\sigma^2).
\]
Motivated by this observation, we come up with a new method to reconstruct manifold which will be denoted by SGR (Score-Guided Reconstruction) in the rest of the paper. We parameterize a nonnegative neural
potential as
$
    H_\theta(x)=\frac12\Phi_\theta(x)^2
$
and use the negative scaled score as the training target for its gradient.
The reconstructed manifold is represented by the zero level set of
$\Phi_\theta$.
 
Normally, we can train score using denoising score matching. However, at small noise
levels, the learned score can exhibit substantial estimation errors relative
to the true score function \cite{DeBortoliEtAl2024}. We therefore compute an empirical
score directly from the input point cloud using Gaussian-weighted sample
barycenters and establish a pointwise high-probability guarantee for its
approximation to the nearest-point displacement.

However, this projection interpretation is valid only near the manifold.
This motivates a two-regime training strategy. In a tubular neighborhood of
the manifold, we use the full empirical score displacement as the gradient
target,
\[
    \nabla H_\theta(x)
    \approx
    -\sigma^2\widehat s_{\sigma,N}(x).
\]

Outside this neighborhood, the score magnitude no longer provides a reliable
estimate of the distance to the manifold. Nevertheless, the score direction
still points approximately from the ambient point toward the manifold. We therefore discard the
magnitude information and retain only the directional constraint,
\[
    -\nabla H_\theta(x)
    \parallel
    \widehat s_{\sigma,N}(x).
\]

Under idealized local fitting and suitable regularity assumptions, we prove that the potential
remains strictly positive outside the neighborhood, so that
\[
    H^{-1}(0)=\mathcal M.
\]
Consequently, the learned implicit representation recovers the target
manifold without introducing unsupported exterior zero components.

The main contributions of this work are summarized as follows:
\begin{itemize}
    \item \textbf{Mathematical foundations.}
Building on recent geometric interpretations of diffusion scores, we develop
a reconstruction-oriented theory that makes this connection quantitative and
algorithmically usable. In a shrinking tubular neighborhood, we prove that the
Gaussian-smoothed score approximates the nearest-point displacement with
$O(\sigma^2)$ error. We further show that the empirical score constructed from
point-cloud barycenters satisfies a pointwise high-probability projection
estimate. Moreover, under the stated assumptions, we prove
that exterior score-flow alignment keeps the learned potential strictly positive
away from the manifold, thereby guaranteeing that the target manifold is its
complete zero set. Together,
these results rigorously turn the geometric meaning of diffusion scores into
an operational principle for reconstructing the entire manifold.

    \item \textbf{A simple score-guided reconstruction algorithm.}
To the best of our knowledge, we introduce the first score-guided neural
implicit framework that reconstructs a manifold directly from an unoriented
point cloud by learning a nonnegative potential. The method computes the
empirical score directly from the input samples, and employs a simple two-regime loss consisting
of local displacement fitting and exterior direction regularization.

    \item \textbf{General theory and high-dimensional applicability.}
Our theoretical results hold for manifolds of arbitrary codimension in
$\mathbb R^D$. We further test the proposed reconstruction method on
codimension-one manifolds in both low- and high-dimensional ambient spaces,
where it achieves consistently strong reconstruction performance.

    \item \textbf{Experimental performance.}
    Extensive experiments on standard surface-reconstruction benchmarks show
that our method achieves better overall reconstruction accuracy
than recent methods, including Diffusing Winding Gradients (DWG)
\cite{DWG} (ACM TOG 2025).
\end{itemize}

\section{Potential Formulation of Implicit Manifold Learning}

Let $\mathcal M\subset\mathbb R^D$ be a closed, $d$-dimensional,
$C^3$ embedded manifold, where ``closed'' means compact and
without boundary.
For a closed set $A\subset\mathbb R^D$, its reach is defined as
\[
    \operatorname{reach}(A)
    :=
    \sup\left\{
    r>0:
    \text{every } x\in\mathbb R^D \text{ with } \operatorname{dist}(x,A)<r
    \text{ has a unique nearest point on } A
    \right\}.
\]
We assume that $\mathcal{M}$ has positive reach,
$
    \operatorname{reach}(\mathcal M)= \tau>0.
$
Hence, for every $x$ satisfying $\operatorname{dist}(x,\mathcal M)<\tau$, the nearest-point projection
$
    \pi(x):=\argmin_{y\in\mathcal M}\|x-y\|
$
is well-defined and unique.

We are interested in learning an implicit representation of $\mathcal{M}$ as the zero level set of a $D$-dimensional function. 
For clarity, we first present the hypersurface case, where $\mathcal{M}=\{x\in\mathbb R^D:\Phi(x)=0\}$ is represented via a scalar function $\Phi:\mathbb R^D\to \mathbb R$. Instead of directly learning $\Phi$, we learn the nonnegative potential
$
    H(x):=\frac12\Phi(x)^2
$
whose nice properties will be discussed later. So $\mathcal{M}$ can be also represented as
\[
    \mathcal M=\{x:H(x)=0\}=H^{-1}(0).
\]

We now give an explicit construction of $\Phi$ and $H.$ Assume for the moment that $\mathcal{M}$ is an orientable hypersurface. A canonical choice of $\Phi$ is the so-called signed distance function. 
In the tubular neighborhood of radius $<\tau$, so that the nearest-point projection $\pi(x)$ is well-defined, the signed distance function (SDF) $\phi$ is defined by
\[
    \phi(x)
    :=
    \begin{cases}
    \operatorname{dist}(x,\mathcal M), & x \text{ lies on the positive side of } \mathcal M\\
    -\operatorname{dist}(x,\mathcal M), & x \text{ lies on the negative side of } \mathcal M
    \end{cases}.
\]
In addition, $\nabla\phi$ is well defined in the tubular neighborhood.
Hence inside the reach tube, this potential is smooth and satisfies
\begin{equation}
     \nabla H(x)=\phi\nabla\phi= \operatorname{dist}(x,\mathcal M)\nabla\operatorname{dist}(x,\mathcal M) =x-\pi(x).
     \label{eq:1-H}
\end{equation}

Therefore, learning the squared-distance potential is equivalent to learning the normal displacement from the closest point of $x$ on the manifold to $x$ itself. This observation gives the main local principle of our method: If we can estimate $x-\pi(x)$ using only samples from $\mathcal{M}$, then the potential $H$ can be learned inside the tubular neighborhood.

\section{Local Score Geometry in a Tubular Neighborhood}

Assume that the collocation data distribution is supported on $\mathcal{M}$ and has density
$
    \mu(dy)=\rho(y)\,d\operatorname{vol}_M(y)
$
with
\[
    \rho\in C^2(\mathcal M),
    \qquad
    0<\rho_{\min}\le \rho(y)\le \rho_{\max}<\infty.
\]
For $\sigma>0$, define the Gaussian-smoothed density in the ambient space by
\[
    p_\sigma(x)
    =
    \int_\mathcal M
    \varphi_\sigma(x-y)\rho(y)\,d\operatorname{vol}_M(y), \quad x\in \mathbb{R}^D,
\]
where
\[
    \varphi_\sigma(z)
    =
    (2\pi\sigma^2)^{-D/2}
    \exp\left(-\frac{\|z\|^2}{2\sigma^2}\right)
\]
is the Gauss kernel.
Define the score function as
\[
    s_\sigma(x):=\nabla_x\log p_\sigma(x).
\]

\begin{theorem}[Local estimation of score projection]
\label{thm:local-score-projection}
Let $\mathcal M\subset\mathbb R^D$ be a closed $C^3$, $d$-dimensional embedded submanifold, and assume
$
    \operatorname{reach}(\mathcal M)= \tau>0.
$
Let $\rho\in C^2(\mathcal M)$ satisfy
$
    0<\rho_{\min}\le \rho(y)\le \rho_{\max}<\infty
$
on $\mathcal M$. Fix $C_0>0$, and define the shrinking tubular neighborhood
\[
    T_\sigma
    :=
    \{x\in\mathbb R^D:\operatorname{dist}(x,\mathcal M)\le C_0\sigma\}.
\]
Then there exist constants $C_A=C_A({\mathcal M},\rho,C_0)>0$ and $\sigma_0=\sigma_0({\mathcal M},\rho,C_0)>0$, depending only on $\mathcal M,\rho$ and $C_0$, such that for all $0<\sigma\le\sigma_0$ and all $x\in T_\sigma$,
\[
    \left\|
    x+\sigma^2s_\sigma(x)-\pi(x)
    \right\|
    \le
    C_A\sigma^2,
\]
where $\pi(x)$ denotes the nearest-point projection onto ${\mathcal M}$. Equivalently,
\[
    \sigma^2s_\sigma(x)
    =
    \pi(x)-x+O(\sigma^2),
    \qquad
    x\in T_\sigma.
\]
\end{theorem}

Previous work has established similar estimates relating diffusion
scores to the nearest-point projection.
Kharitenko et al.~\cite{KharitenkoEtAl2026} prove uniform
projection approximations on fixed tubular neighborhoods,
while Liu et al.~\cite{liu2025improving} obtain the pointwise expansion
$s_\sigma(x) = (\pi(x)-x)/\sigma^2 + O(1)$ under their assumptions.
In Appendix \ref{Appendix A}, we prove the uniform $O(\sigma^2)$ projection estimate
on the shrinking tubular neighborhood $T_\sigma$ using local graph
coordinates and Gaussian moment estimates.
This proof also provides the denominator estimates and local integral
bounds needed for the finite-sample analysis in Appendix \ref{Appendix B}.

Hence theoretically, combining with \eqref{eq:1-H}, we have
\begin{equation}\label{gradient_potential_estimate}
        -\nabla H(x)=-\phi\nabla\phi(x)=\pi(x)-x=
    \sigma^2s_\sigma(x)+O(\sigma^2),
    \qquad x\in T_\sigma.
\end{equation}
Define the learned potential to be $H_\theta.$ Then \eqref{gradient_potential_estimate} motivates our fitting strategy for the learned potential by the condition
\begin{equation}
        \nabla H_\theta(x)
    \approx
    -\sigma^2s_\sigma(x),
    \qquad x\in T_\sigma.
    \label{eq:2-loss_1}
\end{equation}

\section{Empirical Score Approximation}

The previous section uses the population-level score
$
    s_\sigma=\nabla\log p_\sigma.
$
A direct approach would be to obtain a neural-network score approximation
$s^{\mathrm{train}}_\theta(x,\sigma)$
through denoising score matching, as in standard diffusion models.
However, recent studies of low-noise diffusion models indicate that
neural-network score approximations may become unstable or biased
near the data manifold \cite{pavlova_low_noise,zhang_score_decomp}. 
Therefore, we use an empirical score approximation.

Let
$
    X_1,\dots,X_N\sim \rho
$
be i.i.d. samples on $\mathcal{M}$. 
Define the Gaussian kernel density estimator
$
    \widehat p_{\sigma,N}(z)
    :=
    \frac1N
    \sum_{i=1}^N
    \varphi_\sigma(z-X_i).
$
Then define the empirical score as
$
    \widehat s_{\sigma,N}(z)
    :=
    \nabla_z\log \widehat p_{\sigma,N}(z).
$
A direct computation gives
\[
    \widehat s_{\sigma,N}(z)
    =
    \frac{\widehat\pi_{\sigma,N}(z)-z}{\sigma^2},
\]
where
\[
    \widehat\pi_{\sigma,N}(z)
    :=
    \sum_{i=1}^N w_i(z)X_i,
    \qquad
    w_i(z)
    :=
    \frac{
        \exp\left(-\frac{\|z-X_i\|^2}{2\sigma^2}\right)
    }{
        \sum_{j=1}^N
        \exp\left(-\frac{\|z-X_j\|^2}{2\sigma^2}\right)
    }.
\]
Thus,
\[
    z+\sigma^2\widehat s_{\sigma,N}(z)
    =
    \widehat\pi_{\sigma,N}(z).
\]
In fact the barycentric representation above is closely related to the classical
mean-shift method \cite{FukunagaHostetler1975,ComaniciuMeer2002}. For the
Gaussian kernel, the mean-shift vector at $z$ is given by the displacement
from $z$ to its Gaussian-weighted barycenter,
\[
\widehat\pi_{\sigma,N}(z)-z.
\]
Therefore, the identity above gives
\[
\widehat\pi_{\sigma,N}(z)-z
=
\sigma^2\widehat s_{\sigma,N}(z),
\]
so the empirical score displacement used in our method is precisely the
Gaussian mean-shift vector, up to the scale factor $\sigma^2$.

The following theorem shows that this empirical projection recovers the population-level projection geometry in a suitable tubular neighborhood.

\begin{theorem}[Pointwise empirical projection estimate] \label{thm:empirical-projection} Let $\mathcal M\subset\mathbb R^D$ be a compact, $d$-dimensional, $C^3$ embedded submanifold without boundary. Fix $C_0>0$. There exist constants $C_B,c_0,\sigma_0>0$, depending only on $\mathcal M,\rho,C_0$ and the ambient dimension $D$, such that the following holds: For every $0<\sigma\le\sigma_0$, every fixed $x\in T_\sigma$, and every $1\le t\le c_0N\sigma^d$, we have, with probability at least $1-C_Be^{-t/C_B}$, \[ \left\|\widehat\pi_{\sigma,N}(x)-\pi(x)\right\| \le C_B\left( \sigma^2+\frac{t}{N\sigma^d} +\sqrt{\frac{t}{N\sigma^{d-2}}} \right). \] Consequently, if $N\ge C_B\sigma^{-(d+3)}$, then with probability at least $1-C_Be^{-1/(C_B\sigma)}$, \[ \left\|\widehat\pi_{\sigma,N}(x)-\pi(x)\right\| \le C_B\sigma^2. \] \end{theorem}

The proof is given in Appendix \ref{Appendix B}.

Theorem~\ref{thm:empirical-projection} justifies replacing the population-level score by the empirical score in the local training objective. 
Indeed, in $T_\sigma$,
\[
    \sigma^2\widehat s_{\sigma,N}(x)
    =
    \widehat\pi_{\sigma,N}(x)-x
    =
    \pi(x)-x+O(\sigma^2)
\]
with high probability. 
Therefore we get a better learning target (which can be computed directly from the finite samples) for potential 

\begin{equation}
    \nabla H_\theta(x)\approx -\sigma^2\widehat s_{\sigma,N}(x),\qquad x \in T_\sigma.
\end{equation}

\section{Global Direction Regularization}
The preceding conditions constrain the potential only near
$\mathcal M$.
Outside the tubular neighborhood, the nearest-point projection may no longer be unique, and the empirical barycenter
$
    \widehat\pi_{\sigma,N}(x)
    =
    \sum_{i=1}^N w_i(x)X_i
$
should no longer be interpreted as the projection of $x$ onto $\mathcal{M}$. 
It is a weighted average of all samples visible at scale $\sigma$, and its magnitude does not generally represent the true distance to $\mathcal{M}$.

Therefore, outside the tubular neighborhood, we do not fit the full vector field
$
    \nabla H_\theta(x)
    \approx
    -\sigma^2\widehat s_{\sigma,N}(x).
$
Instead, we only use the direction of the score. 
Although the magnitude of the empirical score may not be a reliable distance target in the exterior region, its direction still points toward increasing smoothed density and thus provides useful global information (see (C2) below).

We now state the theorem associated with this exterior direction constraint.

\begin{theorem}[Exterior non-vanishing from score-flow alignment]
\label{thm:global-nonvanishing}
Fix $C_0>\sqrt D$. Let $r_\sigma=C_0\sigma$
and
\[
    T_\sigma
    :=
    \{x\in\mathbb R^D:dist(x,\mathcal M)\le r_\sigma\},
    \qquad
    E_\sigma
    :=
    \mathbb R^D\setminus\operatorname{int}(T_\sigma).
\]
Assume that the learned potential $H:\mathbb R^D\to\mathbb R$
satisfies the following conditions.
\begin{enumerate}[label=\textnormal{(C\arabic*)}]
    \item
    \[
        H(x)=\frac12 \dist(x,\mathcal M)^2,
        \qquad x\in T_\sigma.
    \]

    \item
\[
 \langle \nabla H(x),s_\sigma(x)\rangle\le 0,
        \qquad x\in E_\sigma.
\]
   
\end{enumerate}
Then $H$ has no zeros outside $\mathcal{M}$.
More precisely,
\[
    H(x)\ge \frac12r_\sigma^2,
    \qquad x\in E_\sigma.
\]
Thus \[
    H^{-1}(0)=\mathcal M.
\]
\end{theorem}

The proof is given in Appendix \ref{Appendix C}. 

In fact, (C1) comes from \eqref{eq:2-loss_1}. Hence it's enough to train $H_\theta$ such that $H_\theta$ satisfies condition (C2).
One possible way is setting the direction of $-s_\sigma(x)$ to be the target, that is, minimize
\begin{equation}
   \mathbb E_Z
\left[
1-
\left\langle
\frac{-\nabla H_\theta(Z)}{\|\nabla H_\theta(Z)\|},
\frac{s_\sigma(Z)}{\|s_\sigma(Z)\|}
\right\rangle
\right].
\label{eq:global loss 2}
\end{equation}

\begin{remark}[Existence of $H$]
Let $C'_A=C_A(\mathcal M,\rho,2C_0)$ and
$\sigma'_0=\sigma_0(\mathcal M,\rho,2C_0)$ be the constants obtained in
Theorem~\ref{thm:local-score-projection} by replacing $C_0$ with $2C_0$.
A function $H\in C^2(\mathbb R^D)$ satisfying conditions (C1)--(C2)
of Theorem~\ref{thm:global-nonvanishing} exists whenever
\[
    0<\sigma<
    \min\left\{
        \sigma'_0,\,
        \frac{C_0}{C'_A}
    \right\}.
\]
Set $Q(x)=\tfrac12d_{\mathcal M}(x)^2$, where
$d_{\mathcal M}(x)=\operatorname{dist}(x,\mathcal M)$.
Choose a nonnegative smooth bump function $\vartheta\in C_c^\infty(\mathbb R)$
with
\[
    \operatorname{supp}\vartheta
        \subset[r_\sigma^2/2,\,2r_\sigma^2],
    \qquad
    \int_{\mathbb R}\vartheta(t)\,dt=1,
\]
and define
\[
    \chi(u)=\int_u^\infty\vartheta(t)\,dt.
\]
Then $\chi\in C^\infty(\mathbb R;[0,1])$ and
$\chi'=-\vartheta\le0$. More precisely,
\[
    \chi(u)=
    \begin{cases}
        1,&u\le r_\sigma^2/2,\\
        0,&u\ge2r_\sigma^2.
    \end{cases}
\]
Define
$
    H(x)=\int_0^{Q(x)}\chi(u)\,du.
$
We first prove global regularity. On the open set
$\{x:d_{\mathcal M}(x)<\tau\}$, $Q$ is $C^2$.
By the definition of $H$,
$
    \nabla H(x)=\chi(Q(x))\,\nabla Q(x).
$
The right-hand side is $C^1$, so $H$ is $C^2$ on this open set.
On the open set $\{x:d_{\mathcal M}(x)>2r_\sigma\}$, $H$ is constant.
Since $2r_\sigma<\tau$, these open sets cover $\mathbb R^D$;
hence $H\in C^2(\mathbb R^D)$.

We now verify (C1)--(C2) in three regions.

\begin{enumerate}
    \item[(i)] \textbf{$d_{\mathcal M}(x)\le r_\sigma$.} Here $Q(x)\le r_\sigma^2/2$, and therefore
\[
    H(x)=\int_0^{Q(x)}1\,du=Q(x),
\]
which proves (C1).
    \item[(ii)] \textbf{$r_\sigma\le d_{\mathcal M}(x)<2r_\sigma$.} Define the error vector
\[
    e_\sigma(x):=x+\sigma^2s_\sigma(x)-\pi(x).
\]
Theorem~\ref{thm:local-score-projection} gives
$
    \|e_\sigma(x)\|
    \le C'_A\sigma^2.
$
Since $\|x-\pi(x)\|=d_{\mathcal M}(x)$, we have
\[
    \begin{aligned}
    \langle x-\pi(x),s_\sigma(x)\rangle
    &=-\frac{d_{\mathcal M}(x)^2}{\sigma^2}
      +\frac{\langle x-\pi(x),e_\sigma(x)\rangle}{\sigma^2}\\
    &\le-\frac{d_{\mathcal M}(x)^2}{\sigma^2}
      +\frac{\|x-\pi(x)\|\,\|e_\sigma(x)\|}{\sigma^2}\\
    &\le-\frac{d_{\mathcal M}(x)^2}{\sigma^2}
      +C'_Ad_{\mathcal M}(x)\\
    &=\frac{d_{\mathcal M}(x)}{\sigma^2}
      \bigl(C'_A\sigma^2-d_{\mathcal M}(x)\bigr).
    \end{aligned}
\]
Since $\sigma<C_0/C'_A$, we have
$
    C'_A\sigma^2<C_0\sigma=r_\sigma\le d_{\mathcal M}(x),
$
so the final expression is negative.
Finally, $\nabla Q(x)=x-\pi(x)$ and $\chi(Q(x))\ge0$ imply
\[
    \langle\nabla H(x),s_\sigma(x)\rangle
    =\chi(Q(x))\langle x-\pi(x),s_\sigma(x)\rangle\le0.
\]
    \item[(iii)] \textbf{$d_{\mathcal M}(x)\ge2r_\sigma$.} Since $Q(x)\ge2r_\sigma^2$ and $\chi(u)=0$ for $u\ge2r_\sigma^2$,
\[
    H(x)=\int_0^{2r_\sigma^2}\chi(u)\,du
         +\underbrace{\int_{2r_\sigma^2}^{Q(x)}\chi(u)\,du}_{=0}
\]
is a constant. Hence $\nabla H=0$
on the region $d_{\mathcal M}\geq2r_\sigma$.
Thus $\langle\nabla H,s_\sigma\rangle=0$ throughout region (iii).

The last two cases cover $E_\sigma=\{x:d_{\mathcal M}(x)\ge r_\sigma\}$
and establish (C2).
\end{enumerate}
\end{remark}

\begin{remark}
A score trajectory starting from $x$ is the integral curve
$\Psi_t(x)$ of the score field, defined by
\[
    \frac{d}{dt}\Psi_t(x)
    =s_\sigma(\Psi_t(x)),
    \qquad
    \Psi_0(x)=x.
\]
Condition (C2) has the form of a Lyapunov condition: along every such
trajectory contained in $E_\sigma$,
\[
    \frac{d}{dt}H(\Psi_t(x))
    =
    \bigl\langle
    \nabla H(\Psi_t(x)),
    s_\sigma(\Psi_t(x))
    \bigr\rangle
    \le 0.
\]
Standard Lyapunov stability theory uses this type of monotonicity to
establish stability of an equilibrium or an invariant set. Our objective
is different: we use the monotonicity to obtain a positive lower bound for
$H$ throughout $E_\sigma$, and hence to exclude ghost zeros outside
$\mathcal M$. If every exterior score trajectory reached
$\partial T_\sigma$, this conclusion would follow immediately from
\[
    H(x)\ge H(\Psi_{\tau}(x))
    =\frac12 r_\sigma^2,
    \qquad
    \Psi_{\tau}(x)\in\partial T_\sigma.
\]
In general, however, a score trajectory starting in $E_\sigma$ need not reach $\partial T_\sigma$ and may instead converge to an exterior critical point of $f_\sigma$. To handle these exceptional trajectories, we use the convergence properties of analytic gradient flows together with a center-stable manifold argument. This shows that the boundary-reachable points are dense in $E_\sigma$, and the same lower bound then extends to all of $E_\sigma$ by continuity.

\end{remark}
\begin{remark}
    Again, in numerical experiments, we use empirical score $\widehat s_{\sigma,N}$ instead of $s_\sigma.$
\end{remark}

\begin{remark}[A weaker local hypothesis]
The proof of the theorem does not require the exact identity
\[
    H(x)=\frac12dist(x,\mathcal M)^2
    \qquad
    \text{on all of }T_\sigma.
\]
It is sufficient to assume
\[
    H^{-1}(0)\cap T_\sigma=\mathcal M,\qquad and \qquad
    c_\partial
    :=
    \inf_{x\in\partial T_\sigma}H(x)
    >0.
\]
Under these weaker assumptions, the same argument gives
\[
    H(x)\ge c_\partial
    \qquad
    \text{for every }x\in E_\sigma,
\]
and hence
\[
    H^{-1}(0)=\mathcal M.
\]
\end{remark}

\section{Numerical Experiments}

Our experiments focus on two-dimensional manifolds embedded in $\mathbb R^3$. We also test some high-dimensional manifolds with codimension one. 
Given an input point cloud
$
    X=\{x_i\}_{i=1}^N\subset\mathbb R^D,
$
we regard these points as samples from an unknown closed surface manifold
$
    \mathcal M\subset\mathbb R^D.
$
We learn a scalar implicit function $\Phi_\theta:\mathbb R^D\to\mathbb R$, and the reconstructed surface is defined as the zero level set
$
    \mathcal M_\theta
    =
    \{x\in\mathbb R^D:\Phi_\theta(x)=0\}.
$
As in the theoretical formulation, we define the associated potential by
$
    H_\theta(x)
    =
    \frac12\Phi_\theta(x)^2.
$
Therefore, the reconstructed surface can equivalently be written as the zero level set of $H_\theta$:
$
    \mathcal M_\theta
    =
    \{x\in\mathbb R^D:H_\theta(x)=0\}.
$
If $\Phi_\theta$ approximates the signed distance function, then $H_\theta$ approximates the squared-distance potential.

We train and evaluate the model in the normalized coordinate system inside
an axis-aligned computational bounding box (see \ref{P:Normalize}). For each normalized point
\[
\widehat{x}_i
=
\bigl(
\widehat{x}_i^{(1)},\ldots,\widehat{x}_i^{(D)}
\bigr)\in\mathbb R^D,
\]
we use $\widehat{x}_i^{(j)}$ to denote its $j$-th coordinate. Define
\[
a_j:=\min_{1\le i\le N}\widehat{x}_i^{(j)},\qquad
b_j:=\max_{1\le i\le N}\widehat{x}_i^{(j)},\qquad
j=1,\ldots,D.
\] Unless otherwise specified, the normalized computational bounding box is
obtained by adding a per-coordinate margin equal to $30\%$ of the observed
coordinate range:
\[
    \Omega_{\mathrm n}
    =
    \prod_{j=1}^{D}
    \left[
        a_j-0.3(b_j-a_j),
        \;
        b_j+0.3(b_j-a_j)
    \right].
\]
Global training points are sampled uniformly from $\Omega_{\mathrm n}$.
The domain used for zero-level-set extraction is specified in
Section~\ref{P:Extraction}. The following figure shows the pipeline of our method.

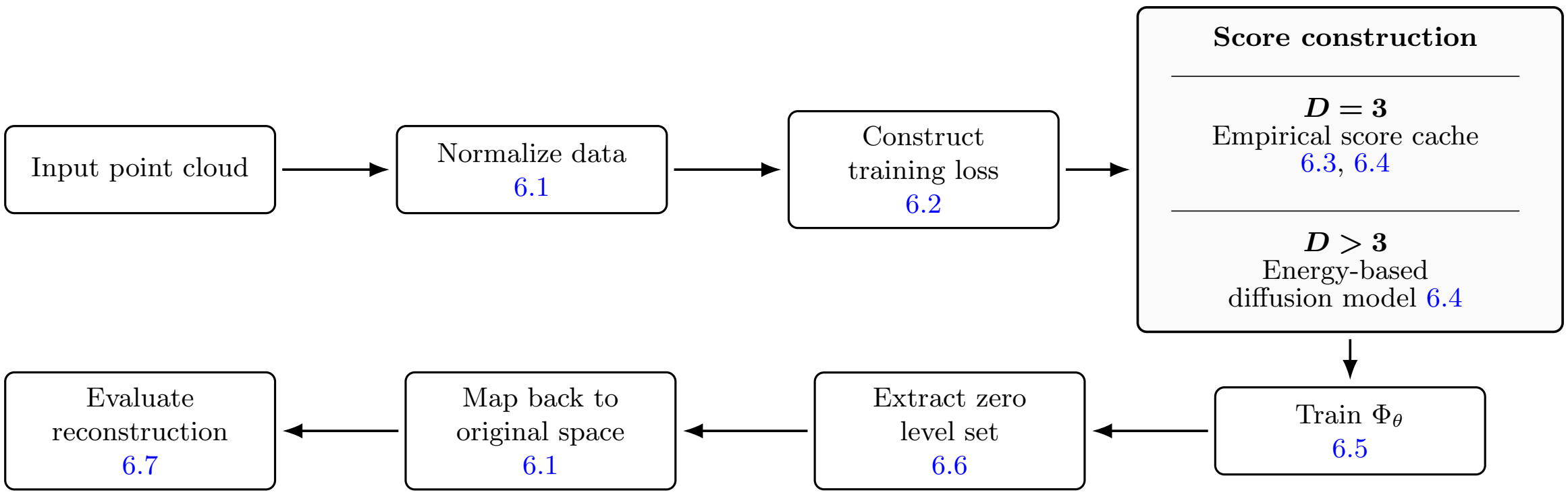
\begin{figure}[htbp]
\centering
\resizebox{0.96\linewidth}{!}{%
\begin{tikzpicture}[
    >=Latex,
    block/.style={
        rectangle,
        rounded corners=3pt,
        draw=black,
        line width=0.7pt,
        align=center,
        minimum width=3.1cm,
        minimum height=1.0cm,
        inner sep=5pt,
        font=\small
    },
    scorepanel/.style={
        rectangle,
        rounded corners=3pt,
        draw=black,
        line width=0.8pt,
        fill=gray!4,
        align=center,
        minimum width=4.8cm,
        minimum height=2.5cm,
        inner sep=5pt,
        font=\small
    },
    arrow/.style={
        ->,
        line width=0.8pt,
        shorten >=2pt,
        shorten <=2pt
    }
]

\node[block] (input) at (0,0)
    {Input point cloud};

\node[block] (norm) at (4.5,0)
    {Normalize data\\ \ref{P:Normalize}};

\node[block] (loss) at (9.0,0)
    {Construct\\ training loss\\ \ref{P:Loss}};

\node[scorepanel] (score) at (13.9,0)
{
    \begin{tabular}{c}
        \textbf{Score construction}\\[-1pt]
        \rule{4.0cm}{0.35pt}\\[2pt]
        $\boldsymbol{D=3}$\\[-2pt]
        Empirical score cache\\[-2pt]
        \ref{P:Emp score}, \ref{P:Cache}\\[2pt]
        \rule{4.0cm}{0.35pt}\\[2pt]
        $\boldsymbol{D>3}$\\[-2pt]
        Energy-based\\[-2pt]
        diffusion model \ref{P:Cache}
    \end{tabular}
};

\node[block] (train) at (13.9,-3.0)
    {Train $\Phi_\theta$\\ \ref{P:SIREN}};

\node[block] (extract) at (9.3,-3.0)
    {Extract zero\\ level set\\ \ref{P:Extraction}};

\node[block] (inverse) at (4.6,-3.0)
    {Map back to\\ original space\\ \ref{P:Normalize}};

\node[block] (eval) at (0,-3.0)
    {Evaluate\\ reconstruction\\ \ref{P:Eva}};

\draw[arrow] (input.east) -- (norm.west);
\draw[arrow] (norm.east) -- (loss.west);
\draw[arrow] (loss.east) -- (score.west);

\draw[arrow] (score.south) -- (train.north);

\draw[arrow] (train.west) -- (extract.east);
\draw[arrow] (extract.west) -- (inverse.east);
\draw[arrow] (inverse.west) -- (eval.east);

\end{tikzpicture}%
}
\caption{
Learning pipeline for three-dimensional and high-dimensional
codimension-one manifold reconstruction.
}
\label{fig:training-pipeline}
\end{figure}

\subsection{Normalization and inverse mapping}
\label{P:Normalize}
We first normalize the data before training the implicit surface network. Let
$
\mu=\frac{1}{N}\sum_{i=1}^{N}x_i
$
be the empirical mean of the point cloud, and define the global scale
$
s=\max_{1\le i\le N}\|x_i-\mu\|_2.
$
Each point is then mapped to the normalized coordinate system by
\[
\hat{x}_i=\frac{x_i-\mu}{s}.
\]

All training is performed in the normalized coordinate system. This normalization places datasets of different physical scales into a comparable coordinate range, so that the Gaussian smoothing scale $\sigma$ has a consistent geometric meaning across different shapes. In particular, the bandwidth $\sigma$ in the Gaussian convolution remains at an appropriate scale relative to the normalized manifold geometry, rather than being affected by the original coordinate magnitude.

After training, the reconstructed surface is mapped back to the original coordinate system by the inverse transformation
$
x=s\hat{x}+\mu.
$
Therefore, the reconstructed surface in the original physical coordinates is
\[
\mathcal M_\theta
=
\left\{
x=s\hat{x}+\mu:
\hat{x}\in \hat{\mathcal M}_\theta
\right\}.
\]

\subsection{Construction of loss function}
\label{P:Loss}
The training objective is constructed entirely from the empirical score
$\widehat{s}_{\sigma,N}$. Let
\[
\widehat{\mu}_N:=\frac{1}{N}\sum_{i=1}^N\delta_{x_i}
\]
denote the empirical distribution of the input point cloud. For a fixed constant
$\kappa>0$, we write
\[
    q\sim\widehat{\mathcal T}_{\kappa,N}
\]
if $q$ is generated by
\[
    x\sim\widehat{\mu}_N,
    \qquad
    u\sim\operatorname{Uniform}(\mathbb S^{D-1}),
    \qquad
    \xi\sim\mathcal N(0,1),
\]
independently, followed by 
\[
    r=\max\{\kappa\sigma+\sigma\xi,0\},
    \qquad
    q=x+ru.
\]
Here, $\widehat{\mathcal T}_{\kappa,N}$ denotes the empirical tubular neighborhood
sampling distribution induced by the above procedure. The positive parameter $\kappa$ is introduced to reduce the concentration of query points extremely close to the manifold, where the geometric projection displacement becomes small and the tangential contribution associated with nonuniform sampling density can have a comparatively large influence on training.

Combining \eqref{eq:2-loss_1} and \eqref{eq:global loss 2}, the total training loss consists of two terms. We define
\begin{equation}
\begin{aligned}
\mathcal L(\Phi)
&=
\lambda_{\mathrm{pull}}\,
\mathcal L_{\mathrm{score\text{-}pull}}(\Phi)
+
\lambda_{\mathrm{dir}}\,
\mathcal L_{\mathrm{global\text{-}direction}}(\Phi)
\\[0.4em]
&=
\lambda_{\mathrm{pull}}\,
\mathbb E_{
    q\sim\widehat{\mathcal T}_{\kappa,N}
}
\left[
\left\|
\frac{\Phi(q)\nabla\Phi(q)}
{\|\nabla\Phi(q)\|}
+
\sigma^2 s_\sigma(q)
\right\|^2
\right]
\\
&\quad
+
\lambda_{\mathrm{dir}}\,
\mathbb E_{Z\sim\nu}
\left[
1-
\left\langle
\frac{-\nabla\bigl(\Phi(Z)^2\bigr)}
{\left\|\nabla\bigl(\Phi(Z)^2\bigr)\right\|},
\frac{s_\sigma(Z)}
{\left\|s_\sigma(Z)\right\|}
\right\rangle
\right].
\end{aligned}
\label{eq:total_loss}
\end{equation}
where $\nu$ is usually chosen as the uniform distribution on $\Omega_n$.

Here, $s_\sigma$ denotes the score field used for supervision, independently of how it is obtained. In low-dimensional settings, we compute $s_\sigma$ using an empirical score estimator. In high-dimensional settings, we instead obtain a neural-network approximation of $s_\sigma$ from a learned energy-based diffusion model. For details, see Section \ref{P:Cache}.

The local score-pull term uses a normalized-gradient variant of the theoretical potential-gradient fitting condition. When $\Phi$ is an SDF, $\norm{\nabla\Phi}=1$, so $\Phi\nabla\Phi/\norm{\nabla\Phi}$ agrees with $\nabla H=\Phi\nabla\Phi$. For a general learned field, normalization removes the additional dependence of the predicted vector magnitude on $\norm{\nabla\Phi}$ and reduces sensitivity on it in training.

For illustration, consider $\Phi=c\phi$ with $c>0$, where $\phi$ is the target SDF.
For the ideal target $\phi\nabla\phi$, and a fixed distribution of query points inside the reach tube, we have
\[
        \begin{aligned}
            \E\left[
                \norm{
                    \Phi\nabla\Phi-\phi\nabla\phi
                }^2
            \right]
            &=
            (c^2-1)^2\,\E[\phi^2],\\
            \E\left[
                \norm{
                    \Phi
                    \frac{\nabla\Phi}{\norm{\nabla\Phi}}
                    -\phi\nabla\phi
                }^2
            \right]
            &=
            (c-1)^2\,\E[\phi^2].
        \end{aligned}
\]
Thus, along this scaling family, normalization changes the loss from quartic to quadratic dependence on $c$, providing a simple motivation for reducing sensitivity to function scaling.

Moreover, the score is also normalized because only its direction is used as supervision. Without this normalization, samples with larger score magnitude would contribute more strongly to the loss, thereby implicitly reweighting the training points according to $\|s_\sigma(Z)\|$, even though the score magnitude is not regarded as a reliable geometric quantity in the exterior region.

In our experiments, for $D=3$ we choose
$
    \lambda_{\mathrm{pull}}=1000,
    \kappa=2.5,
$
while $\lambda_{\mathrm{dir}}$ is chosen separately for each dataset. Specifically, $\lambda_{\mathrm{dir}}=1$ for most datasets. For the high-dimensional experiments with $D>3$, we use $\lambda_{\mathrm{dir}}=20$ for all datasets.

\subsection{Empirical score approximation}
\label{P:Emp score}
Instead of training a separate diffusion score network, we compute the empirical score from a finite surface-support set. For a noise scale $\sigma>0$, the Gaussian kernel density estimator is
$
    \widehat p_{\sigma,N}(x)
    =
    \frac1N
    \sum_{i=1}^N
    \mathcal N(x;x_i,\sigma^2I_3).
$
The corresponding empirical score is
\[
\widehat s_{\sigma,N}(x)
    =
    \nabla_x\log \widehat p_{\sigma,N}(x)=-\frac1{\sigma^2}
    \left(
    x-\sum_{i=1}^N w_i(x)x_i
    \right),
\]
where
$w_i(x)
    =
    \frac{
    \exp\left(-\frac{\|x-x_i\|^2}{2\sigma^2}\right)
    }{
    \sum_{j=1}^N
    \exp\left(-\frac{\|x-x_j\|^2}{2\sigma^2}\right)
    }.$
    
Computing the full Gaussian kernel sum over all $N$ samples at every training step is expensive. 
Therefore, in practice, we approximate the empirical score by restricting the Gaussian summation to a local KNN neighborhood. 
For each query point $x$, we retrieve its $k$ nearest neighbors using a KD-tree (a spatial data structure that recursively partitions the point cloud and enables efficient nearest-neighbor search, for details see~\cite{Bentley1975}):
\[
    \mathcal N_k(x)
    =
    \{x_{i_1},\dots,x_{i_k}\}.
\]
The Gaussian weights are then normalized only over this local neighbor set:
\[
    w_{i_m}(x)
    =
    \frac{
    \exp\left(-\frac{\|x-x_{i_m}\|^2}{2\sigma^2}\right)
    }{
    \sum_{\ell=1}^k
    \exp\left(-\frac{\|x-x_{i_\ell}\|^2}{2\sigma^2}\right)
    },
    \qquad
    m=1,\dots,k.
\]
And
\[
    \widehat s_{\sigma,N}^{\mathrm{KNN}}(x)
    =
    -\frac1{\sigma^2}
    \left(
    x-\sum_{m=1}^k w_{i_m}(x)x_{i_m}
    \right)
\]
is the resulting KNN empirical score used in implementation. 

\subsection{Score construction}
\label{P:Cache}
\paragraph{Three-dimensional setting (D=3).}
To further accelerate training, we precompute score caches before optimization. The cache stores query points and their corresponding empirical score targets. More precisely, we have the local cache (for the first term in \eqref{eq:total_loss}) and the global cache (for the second term in \eqref{eq:total_loss}). The local cache consists of i.i.d.\ tubular neighborhood query points
\[
    q_j \overset{\mathrm{i.i.d.}}{\sim}
    \widehat{\mathcal T}_{\kappa,N},
    \qquad j=1,\ldots,M,
\]
where $\widehat{\mathcal T}_{\kappa,N}$ is the empirical tubular neighborhood sampling
distribution defined in Section \ref{P:Loss}. Each query point $q_j$ is stored
together with its KNN empirical score
$\widehat s_{\sigma,N}^{\mathrm{KNN}}(q_j)$.
The global cache consists of uniformly sampled bounding-box points
\[
    z_j\sim\operatorname{Uniform}(\Omega)
\]
together with their KNN empirical scores
$\widehat s_{\sigma,N}^{\mathrm{KNN}}(z_j)$.

Therefore, each training iteration only needs to perform the following operations: sample a mini-batch from the local cache, sample a mini-batch from the global cache, evaluate $\Phi_\theta$ on these points, use automatic differentiation to compute $\nabla\Phi_\theta$, and then compute loss. 

\paragraph{High-dimensional setting (D>3).}
For $D>3$, we do not use the empirical score estimator. As the manifold
dimension increases, accurately estimating the score from neighboring samples
requires a rapidly increasing number of input points. Consequently, constructing
reliable KNN score targets and sufficiently dense score caches becomes
prohibitively expensive in high dimensions.

Instead, we employ an energy-based diffusion model
\cite{Du2023EnergyDiffusion}. Our experiments demonstrate that the conservativeness of the score significantly affects the training results.
A conventional score-based diffusion model
directly parameterizes a score vector field and therefore does not
guarantee that the learned field is conservative
\cite{Chao2023ConservativeScore}. Conservativity is particularly relevant in our small-$\sigma$ setting,
where score information is used to recover a scalar potential for manifold
reconstruction. Horvat and Pfister~\cite{HorvatPfister2024GaugeFreedom}
show that non-conservative vector fields can yield exact sampling and
density estimation when their deviation from the true score satisfies
a gauge-freedom condition. Their analysis and experiments further indicate
that conservativity is desirable for inferring local manifold information,
particularly intrinsic dimensionality. Motivated by this distinction,
we adopt an energy-based parameterization that defines a scalar energy
$E_\psi(x,\sigma)$ and obtains the score through
\[
    s_\psi(x,\sigma)
    =
    -\nabla_x E_\psi(x,\sigma),
\]
thereby ensuring that the learned score field is conservative by construction.

\subsection{Neural implicit representation}
\label{P:SIREN}
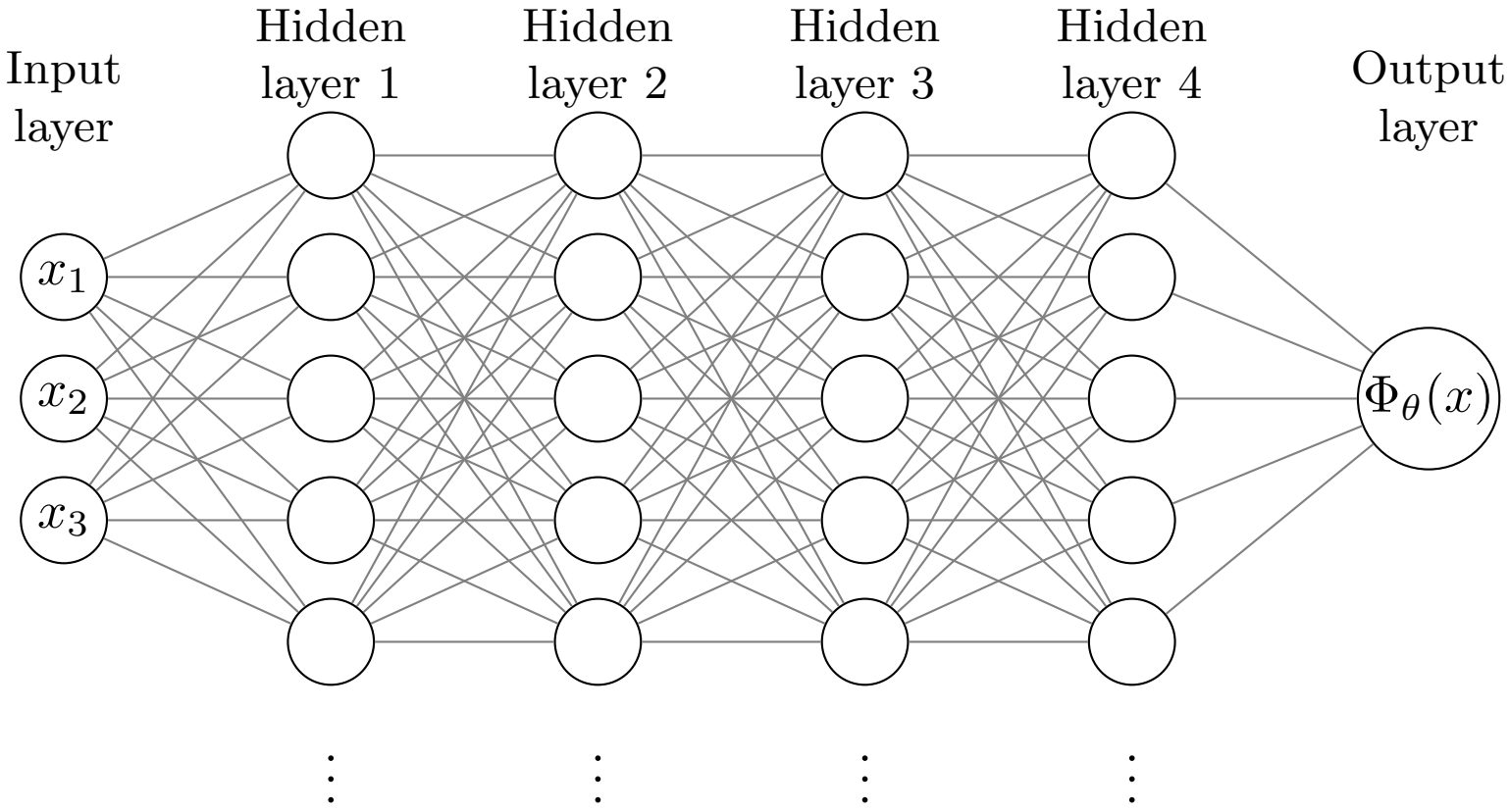
\begin{figure}[htbp]
\centering
\begin{tikzpicture}[
    x=1cm, y=0.82cm,
    neuron/.style={circle, draw, minimum size=5.8mm, inner sep=0pt},
    connect/.style={gray, thin},
    layerlabel/.style={align=center, font=\small}
]

\def\xI{0}
\def\xHone{1.8}
\def\xHtwo{3.6}
\def\xHthree{5.4}
\def\xHfour{7.2}
\def\xO{9.2}

\foreach \y/\name in {2/$x_1$,1/$x_2$,0/$x_3$}
    \node[neuron] (I-\y) at (\xI,\y) {\name};

\node[layerlabel] at (\xI,3.45) {Input\\layer};

\foreach \y in {3,2,1,0,-1}
    \node[neuron] (H1-\y) at (\xHone,\y) {};
\node at (\xHone,-2.0) {$\vdots$};
\node[layerlabel] at (\xHone,3.8) {Hidden\\layer 1};

\foreach \y in {3,2,1,0,-1}
    \node[neuron] (H2-\y) at (\xHtwo,\y) {};
\node at (\xHtwo,-2.0) {$\vdots$};
\node[layerlabel] at (\xHtwo,3.8) {Hidden\\layer 2};

\foreach \y in {3,2,1,0,-1}
    \node[neuron] (H3-\y) at (\xHthree,\y) {};
\node at (\xHthree,-2.0) {$\vdots$};
\node[layerlabel] at (\xHthree,3.8) {Hidden\\layer 3};

\foreach \y in {3,2,1,0,-1}
    \node[neuron] (H4-\y) at (\xHfour,\y) {};
\node at (\xHfour,-2.0) {$\vdots$};
\node[layerlabel] at (\xHfour,3.8) {Hidden\\layer 4};

\node[neuron, minimum size=9mm] (O) at (\xO,1) {$\Phi_\theta(x)$};
\node[layerlabel] at (\xO,3.45) {Output\\layer};

\foreach \i in {2,1,0}
    \foreach \j in {3,2,1,0,-1}
        \draw[connect] (I-\i) -- (H1-\j);

\foreach \i in {3,2,1,0,-1}
    \foreach \j in {3,2,1,0,-1}
        \draw[connect] (H1-\i) -- (H2-\j);

\foreach \i in {3,2,1,0,-1}
    \foreach \j in {3,2,1,0,-1}
        \draw[connect] (H2-\i) -- (H3-\j);

\foreach \i in {3,2,1,0,-1}
    \foreach \j in {3,2,1,0,-1}
        \draw[connect] (H3-\i) -- (H4-\j);

\foreach \i in {3,2,1,0,-1}
    \draw[connect] (H4-\i) -- (O);

\end{tikzpicture}
\caption{Architecture of the SIREN network used for implicit surface representation. The input coordinate $x\in\mathbb R^D$ is passed through four hidden layers and a final linear output layer to produce the value of the scalar implicit function $\Phi_\theta(x)$.}
\label{fig:siren-architecture}
\end{figure}

We represent the implicit function $\Phi_\theta:\mathbb R^D\to\mathbb R$ using a sinusoidal representation network (SIREN) \cite{sitzmann2020siren} (see Figure~\ref{fig:siren-architecture}). The network takes a spatial coordinate $x\in\mathbb R^D$ as input and passes it through several fully connected hidden layers with sinusoidal activations. More precisely, let
$
    h^{(0)}=x.
$
For $\ell=0,\dots,L-1$, the hidden layers are defined by
\[
    h^{(\ell+1)}
    =
    \sin\!\bigl(\omega_0(W_\ell h^{(\ell)}+b_\ell)\bigr),
\]
and the final output layer is
$
    \Phi_\theta(x)=W_L h^{(L)}+b_L.
$
Here $h^{(\ell)}$ denotes the feature vector at the $\ell$-th layer, $W_\ell$ and $b_\ell$ are the trainable weights and biases, and $\omega_0$ is the frequency parameter controlling the oscillatory scale of the sinusoidal activation. 
In our implementation, we use $L=4$ hidden layers, each with width $128$, followed by a final linear output layer. The value of $\omega_0$ we take in experiments is 20.

\subsection{Surface extraction}
\label{P:Extraction}

After training, the neural network defines a continuous scalar field $\Phi_\theta:\mathbb{R}^{D}\rightarrow\mathbb{R}$. The reconstructed manifold is represented by its zero level set
\[
    M_\theta
    =
    \left\{
        x\in\Omega:
        \Phi_\theta(x)=0
    \right\},
\]
where $\Omega$ is the bounding box of the reconstruction domain. At this stage, the implicit representation $M_\theta=\{x\in\Omega:\Phi_\theta(x)=0\}$ has already been obtained and can be used for analysis or computation of geometric objects such as tangent bundle and their properties. The extraction procedures below are used only for visualization and numerical evaluation. We use different extraction procedures for surfaces in $\mathbb{R}^{3}$ and codimension-one manifolds in higher-dimensional ambient spaces.

\paragraph{Surface extraction in $\mathbb{R}^{3}$.}
For a learned scalar field defined on $\mathbb{R}^{3}$, we extract the zero
level set using Marching Cubes. Marching Cubes is a classical isosurface
extraction algorithm that converts a scalar field evaluated on a regular
three-dimensional grid into a triangular mesh. The algorithm scans the grid
cube by cube and examines the signs of the scalar values at the eight
vertices of each cube. If both positive and negative values occur, the zero
level set intersects the cube. The intersection positions along
sign-changing edges are estimated by linear interpolation, and a precomputed
lookup table determines how the intersection points are connected into
triangles. Processing all intersected cubes produces a triangular-mesh
approximation of the zero level set~\cite{LorensenCline1987}. For the three-dimensional experiments, we take the final reconstruction
domain to be each method's input point-cloud bounding box, padded on each side
by $10\%$ of the corresponding coordinate span. Both methods use a
$360^3$ final grid, and all connected components are retained.

\paragraph{Surface extraction in higher dimension.}
For $D>3$, standard three-dimensional Marching Cubes is not applicable, and
a dense ambient grid would require a number of field evaluations that grows
exponentially with $D$. We therefore represent the learned
$(D-1)$-dimensional zero set by a collection of projected points rather
than by a complete mesh.

All projections are performed in the normalized coordinate system defined in \ref{P:Normalize}. Let $\Omega_{\mathrm{n}}$ denote the normalized bounding box, and
let
$
    \{z_j^{(0)}\}
    \subset \Omega_{\mathrm{n}}
$
denote the initial candidates for high-dimensional zero-level-set extraction
which are sampled independently and uniformly from the normalized bounding box:
$
    z_j^{(0)}
    \sim
    \operatorname{Uniform}(\Omega_{\mathrm n}).
$
Each candidate is projected
toward the learned zero level set using the Newton update
\[
    z_j^{(t+1)}
    =
    z_j^{(t)}
    -
    \frac{\Phi_\theta(z_j^{(t)})}
         {\max\!\left(
             \|\nabla\Phi_\theta(z_j^{(t)})\|_2^2,
             10^{-12}
         \right)}
    \nabla\Phi_\theta(z_j^{(t)}),
    \qquad
    t=0,\ldots,19.
\]
In implementation, each Newton displacement is rescaled, if necessary, to have norm at most $0.1$, and each updated point is clipped coordinatewise to remain within the normalized bounding box $\Omega_n$.

A projected candidate is accepted if
\[
    |\Phi_\theta(z_j^{(20)})|
    \leq 10^{-4},
    \qquad
    \|\nabla\Phi_\theta(z_j^{(20)})\|_2
    >
    10^{-6}.
\]
These accepted points are regarded as numerically valid samples of the learned
zero level set. The residual condition ensures proximity to a zero of
$\Phi_\theta$, while the gradient condition enforces regularity of the
implicit surface and excludes nearly flat regions where the surface normal
and Newton projection direction are ill-defined.

\subsection{Evaluation metrics} 
\label{P:Eva}

\paragraph{Two-dimensional surfaces in \texorpdfstring{\(\mathbb R^3\)}{R3}.}
We evaluate two-dimensional reconstructed surfaces by point-to-surface
fitting error, Chamfer distance, and ghost-zero detection.
All quantities in the $27$-dataset comparison use the common normalized
benchmark frame.
The reference mesh is either a source triangle mesh provided by the dataset or a triangle mesh obtained by discretizing a known surface with analytic expression.
Let \(X=\{x_i\}_{i=1}^{N}\) be the canonical evaluation point set, consisting
of one million independent deterministic area-weighted samples drawn from the
reference mesh, and let \(M_\theta\) be the reconstructed surface. The point-to-surface fitting error
and its root-mean-square form are
\[
    E_{\mathrm{fit}}
    =
    \frac{1}{N}
    \sum_{i=1}^{N}
    \operatorname{dist}(x_i,\mathcal M_\theta)^2,
    \qquad
    \operatorname{RMSE}_{\mathrm{fit}}
    =
    \sqrt{E_{\mathrm{fit}}}.
\]
A smaller value indicates that the reconstructed surface more accurately
matches the independent reference surface. In the
numerical implementation, distance to the triangular surface is approximated
using one million deterministic area-weighted samples from each reconstructed
mesh. For a given dataset, the same reference samples and surface-sampling seed are
used for all methods.

To compute the Chamfer distance independently of the training
samples, we draw one million deterministic area-weighted samples $P_\theta$
from the reconstructed mesh and one million samples $P_{\mathrm{gt}}$ from
the reference mesh. The squared bidirectional Chamfer distance is
\[
\begin{aligned}
    d_{\mathrm{Chamfer}}^{(2)}(P_\theta,P_{\mathrm{gt}})
    & =
    \frac{1}{|P_\theta|}
    \sum_{p\in P_\theta}
    \min_{q\in P_{\mathrm{gt}}}\|p-q\|_2^2 \\
    & \quad +
    \frac{1}{|P_{\mathrm{gt}}|}
    \sum_{q\in P_{\mathrm{gt}}}
    \min_{p\in P_\theta}\|q-p\|_2^2.
\end{aligned}
\]
This metric penalizes both missing target regions and reconstructed geometry
unsupported by the reference mesh.

For mesh-based ghost detection, we extract the complete zero-level mesh
described in Section~\ref{P:Extraction},
$
    \mathcal{M}
    =
    \bigcup_{\ell=1}^{L}\mathcal{C}_{\ell},
$
where $\{\mathcal{C}_{\ell}\}_{\ell=1}^{L}$ are its connected components.
For a method that directly outputs a mesh, we use its complete final
reconstruction. Let $X_{\mathrm{ref}}$ be the reference point cloud and let
$d_8(x)$ be the distance from $x$ to its eighth nearest neighbor in the complete canonical input point cloud. We set
\[
    s_8
    =
    \operatorname*{median}_{x} d_8(x),
    \qquad
    r_{\mathrm{out}}
    =
    3s_8.
\]
For a component $\mathcal{C}_{\ell}$ with vertex set $V_{\ell}$, define
\[
    g_{\ell}
    =
    \mathbf{1}\!\left[
        \operatorname*{median}_{v\in V_{\ell}}
        \operatorname{dist}(v,X_{\mathrm{ref}})
        >
        r_{\mathrm{out}}
    \right].
\]
The mesh-based ghost zero-surface ratio is
\[
    G_{\mathrm{area}}
    =
    \frac{
        \sum_{\ell=1}^{L}
        g_{\ell}\operatorname{Area}(\mathcal{C}_{\ell})
    }{
        \operatorname{Area}(\mathcal{M})
    }.
\]
Thus, $G_{\mathrm{area}}$ measures the fraction of reconstructed mesh area
belonging to remote connected components.

\paragraph{High-dimensional surfaces.}
For high-dimensional reconstructions, we project exactly \(100{,}000\) input
points to the learned zero set and report a run only if all projections converge.
The fitting RMSE and squared bidirectional Chamfer \(L^2\) distance are defined
analogously from point-set projection distances in normalized coordinates. For
pointwise ghost detection, \(s_8\) is the median eighth-nearest-neighbor distance
over the entire \(250{,}000\)-point reference subsample,
\(r_{\mathrm{out}}=3s_8\), and \(G_{\mathrm{point}}\) is the fraction of retained
reconstructed points whose distance to the reference manifold is strictly greater
than \(r_{\mathrm{out}}\).

\subsection{Numerical results}


\noindent\textbf{Two-dimensional surfaces.}\par

\begin{figure*}[!t]
    \centering
    \includegraphics[width=\textwidth]{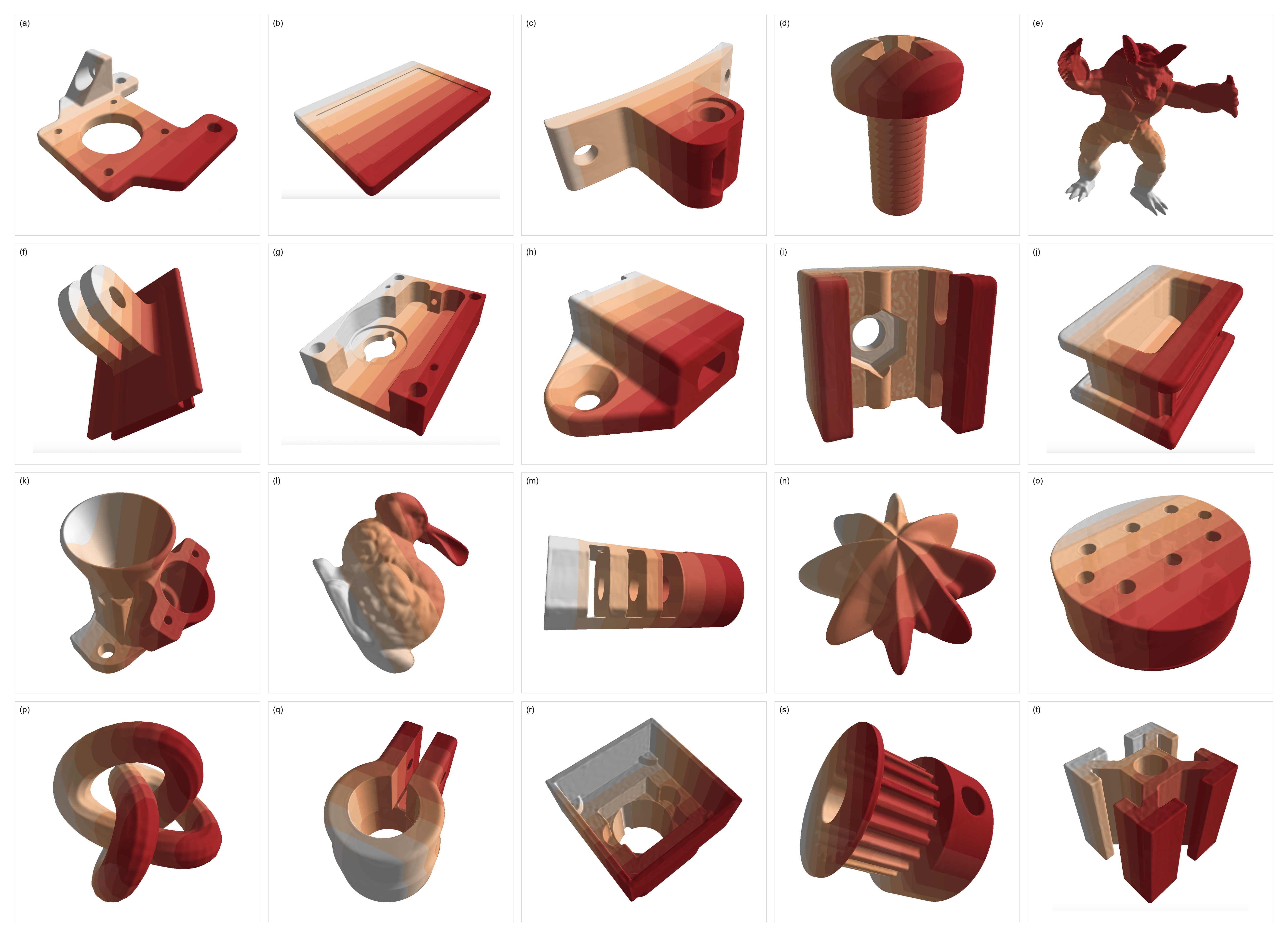}
    \caption{Qualitative reconstruction results of SGR on twenty selected
    datasets.}
    \label{fig:sgr-qualitative-results}
\end{figure*}

We compare SGR with Diffusing Winding Gradients (DWG) on $27$
surface-reconstruction datasets, including seven standard shapes and twenty
shapes from the ABC collection ~\cite{Koch2019ABC}. For both methods, we tested multiple parameter
settings and report the best-performing results. Twenty representative SGR
reconstructions are shown in Figure~\ref{fig:sgr-qualitative-results}.

\noindent\textbf{Point-to-surface RMSE.}
This metric evaluates how accurately the reconstructed surfaces match independent samples from the reference surface. SGR obtains a lower RMSE on $24$ of the $27$ datasets, while DWG
performs better on Armadillo, Monkey, and \texttt{ABC\_03\_00003214}. The median DWG/SGR ratio is 1.270, indicating that SGR generally provides more accurate point-to-surface reconstruction; see Table~\ref{tab:dwg-rmse}.

\noindent\textbf{Chamfer $L^2$ distance.}
This metric measures the two-sided geometric discrepancy between the
reconstruction and the reference surface. SGR achieves a lower Chamfer
distance on $23$ datasets, while DWG performs better on Bunny, Armadillo,
Monkey, and \texttt{ABC\_03\_00003214}. The median DWG/SGR ratio is $1.609$.
The two largest ratios occur on Sphere and
\texttt{CV2Radial\_a020\_f16}, where the DWG reconstructions also contain
detected remote components; see Table~\ref{tab:dwg-chamfer}.

\noindent\textbf{Ghost zero-surface ratio.}
This metric detects unsupported zero-level components located away from the
reference surface. No ghost component is detected in any of the $27$ SGR
reconstructions. DWG produces ghost components on \texttt{CV2Radial\_a020\_f16} and \texttt{sphere}, with
\(G_{\mathrm{area}}=4.679\%\) and \(18.386\%\), respectively. These two detections coincide with the two
largest DWG/SGR Chamfer ratios; see Table~\ref{tab:dwg-ghost}.

\noindent\textbf{Overall conclusion.}
SGR has lower error under both distance metrics on $23$ of the $27$ datasets.
DWG has lower error under both metrics on Armadillo, Monkey, and
\texttt{ABC\_03\_00003214}; Bunny is the only mixed case, with lower RMSE for
SGR and lower Chamfer distance for DWG. Together with the zero detected ghost
count for SGR, these results favor SGR on most datasets in this benchmark
without implying uniform superiority on every shape.

Beyond reconstruction accuracy, the formulation of SGR offers the following advantages over DWG:
\begin{enumerate}
    \item \textbf{Output representation and downstream analysis.}
    The released DWG pipeline outputs a triangulated mesh extracted from a generalized winding-number field, whereas SGR retains a differentiable neural implicit surface equation, $\Phi_\theta(x)=0$. At regular points, this representation directly provides normals and tangent projectors, supporting differential-geometric analysis and providing geometric information for numerical methods for PDEs on manifolds.

    \item \textbf{Extension to higher ambient dimensions.}
    Extending DWG to higher ambient dimensions would require a suitable high-dimensional winding-number framework together with practical evaluation and extraction algorithms, presenting substantial theoretical and computational challenges. In comparison, SGR can be extended more easily to higher ambient dimensions because its Gaussian smoothing and score-based theoretical formulation are naturally defined in $\mathbb{R}^{D}$. Our experiments demonstrate this applicability on codimension-one manifolds in ambient dimensions up to $\mathbb{R}^{12}$.
\end{enumerate}

\begin{table}[H]
  \centering
  \caption{Point-to-surface RMSE on independent reference-mesh samples. Both methods use $360^3$ final extraction over their respective input point-cloud bounding boxes with 10\% padding per side, followed by the same training normalization; DWG receives no input normals. The ratio is DWG/SGR, so values above one favor SGR. The lower value in each row is bold.}
  \label{tab:dwg-rmse}
  \scriptsize
  \setlength{\tabcolsep}{5pt}
  \renewcommand{\arraystretch}{0.94}
  \begin{tabular}{lrrrr}
    \toprule
    Dataset & DWG RMSE & SGR RMSE & DWG/SGR & Lower \\
    \midrule
    Bunny & \num{1.6634e-03} & \bfseries \num{1.2366e-03} & \num{1.345} & SGR \\
    Knot & \num{2.1151e-03} & \bfseries \num{2.0050e-03} & \num{1.055} & SGR \\
    Armadillo & \bfseries \num{1.4018e-03} & \num{1.4380e-03} & \num{0.975} & DWG \\
    CV2Radial\_a020\_f16 & \num{2.9463e-03} & \bfseries \num{2.1851e-03} & \num{1.348} & SGR \\
    FlowerPetal & \num{2.4106e-03} & \bfseries \num{1.8044e-03} & \num{1.336} & SGR \\
    Sphere & \num{2.6990e-03} & \bfseries \num{1.9937e-03} & \num{1.354} & SGR \\
    Monkey & \bfseries \num{2.5991e-03} & \num{5.9072e-03} & \num{0.440} & DWG \\
    ABC\_01\_00004286 & \num{1.9609e-03} & \bfseries \num{1.7745e-03} & \num{1.105} & SGR \\
    ABC\_02\_00001373 & \num{3.1427e-03} & \bfseries \num{2.1439e-03} & \num{1.466} & SGR \\
    ABC\_03\_00003214 & \bfseries \num{2.5663e-03} & \num{6.3560e-03} & \num{0.404} & DWG \\
    ABC\_04\_00009278 & \num{1.9647e-03} & \bfseries \num{1.5555e-03} & \num{1.263} & SGR \\
    ABC\_05\_00009498 & \num{1.6807e-02} & \bfseries \num{5.5904e-03} & \num{3.006} & SGR \\
    ABC\_06\_00001208 & \num{2.0842e-03} & \bfseries \num{1.7692e-03} & \num{1.178} & SGR \\
    ABC\_07\_00004477 & \num{1.7216e-03} & \bfseries \num{1.2567e-03} & \num{1.370} & SGR \\
    ABC\_08\_00002423 & \num{7.0459e-03} & \bfseries \num{2.2459e-03} & \num{3.137} & SGR \\
    ABC\_09\_00000117 & \num{2.4136e-03} & \bfseries \num{1.4443e-03} & \num{1.671} & SGR \\
    ABC\_10\_00000552 & \num{2.4844e-03} & \bfseries \num{2.0802e-03} & \num{1.194} & SGR \\
    ABC\_11\_00000758 & \num{2.6963e-03} & \bfseries \num{2.1225e-03} & \num{1.270} & SGR \\
    ABC\_12\_00001063 & \num{2.9910e-03} & \bfseries \num{1.5817e-03} & \num{1.891} & SGR \\
    ABC\_13\_00001430 & \num{1.5625e-03} & \bfseries \num{1.1382e-03} & \num{1.373} & SGR \\
    ABC\_14\_00001828 & \num{1.5841e-03} & \bfseries \num{1.2394e-03} & \num{1.278} & SGR \\
    ABC\_15\_00002199 & \num{3.2919e-03} & \bfseries \num{2.2059e-03} & \num{1.492} & SGR \\
    ABC\_16\_00002898 & \num{2.2412e-03} & \bfseries \num{1.9110e-03} & \num{1.173} & SGR \\
    ABC\_17\_00003340 & \num{2.0364e-03} & \bfseries \num{1.8117e-03} & \num{1.124} & SGR \\
    ABC\_18\_00003838 & \num{2.0605e-03} & \bfseries \num{1.6595e-03} & \num{1.242} & SGR \\
    ABC\_19\_00005021 & \num{1.9944e-03} & \bfseries \num{1.5884e-03} & \num{1.256} & SGR \\
    ABC\_20\_00005613 & \num{2.0827e-03} & \bfseries \num{1.9839e-03} & \num{1.050} & SGR \\
    \midrule
    Wins & 3 & 24 & -- & -- \\
    \bottomrule
  \end{tabular}
\end{table}

\begin{table}[H]
  \centering
  \caption{Squared bidirectional Chamfer $L^2$ on independent reference-mesh samples. Both methods use $360^3$ final extraction over their respective input point-cloud bounding boxes with 10\% padding per side, followed by the same training normalization; DWG receives no input normals. The ratio is DWG/SGR, so values above one favor SGR. The lower value in each row is bold.}
  \label{tab:dwg-chamfer}
  \scriptsize
  \setlength{\tabcolsep}{5pt}
  \renewcommand{\arraystretch}{0.94}
  \begin{tabular}{lrrrr}
    \toprule
    Dataset & DWG Chamfer $L^2$ & SGR Chamfer $L^2$ & DWG/SGR & Lower \\
    \midrule
    Bunny & \bfseries \num{1.6432e-05} & \num{1.7165e-05} & \num{0.957} & DWG \\
    Knot & \num{8.9481e-06} & \bfseries \num{8.0329e-06} & \num{1.114} & SGR \\
    Armadillo & \bfseries \num{3.9175e-06} & \num{4.0515e-06} & \num{0.967} & DWG \\
    CV2Radial\_a020\_f16 & \num{1.2555e-02} & \bfseries \num{9.5447e-06} & \num{1315.372} & SGR \\
    FlowerPetal & \num{1.1656e-05} & \bfseries \num{6.4830e-06} & \num{1.798} & SGR \\
    Sphere & \num{5.0353e-02} & \bfseries \num{7.9452e-06} & \num{6337.625} & SGR \\
    Monkey & \bfseries \num{9.7050e-06} & \num{4.4745e-05} & \num{0.217} & DWG \\
    ABC\_01\_00004286 & \num{7.6608e-06} & \bfseries \num{6.2262e-06} & \num{1.230} & SGR \\
    ABC\_02\_00001373 & \num{1.9826e-05} & \bfseries \num{9.0879e-06} & \num{2.182} & SGR \\
    ABC\_03\_00003214 & \bfseries \num{1.3056e-05} & \num{6.2741e-05} & \num{0.208} & DWG \\
    ABC\_04\_00009278 & \num{7.7099e-06} & \bfseries \num{4.7905e-06} & \num{1.609} & SGR \\
    ABC\_05\_00009498 & \num{3.6637e-04} & \bfseries \num{1.6970e-04} & \num{2.159} & SGR \\
    ABC\_06\_00001208 & \num{8.6584e-06} & \bfseries \num{6.1808e-06} & \num{1.401} & SGR \\
    ABC\_07\_00004477 & \num{5.8873e-06} & \bfseries \num{3.1115e-06} & \num{1.892} & SGR \\
    ABC\_08\_00002423 & \num{1.0178e-04} & \bfseries \num{9.9361e-06} & \num{10.243} & SGR \\
    ABC\_09\_00000117 & \num{1.1464e-05} & \bfseries \num{4.0491e-06} & \num{2.831} & SGR \\
    ABC\_10\_00000552 & \num{1.2406e-05} & \bfseries \num{8.5290e-06} & \num{1.455} & SGR \\
    ABC\_11\_00000758 & \num{1.4568e-05} & \bfseries \num{8.9331e-06} & \num{1.631} & SGR \\
    ABC\_12\_00001063 & \num{1.7615e-05} & \bfseries \num{4.8973e-06} & \num{3.597} & SGR \\
    ABC\_13\_00001430 & \num{4.8590e-06} & \bfseries \num{2.5785e-06} & \num{1.884} & SGR \\
    ABC\_14\_00001828 & \num{4.9992e-06} & \bfseries \num{3.0589e-06} & \num{1.634} & SGR \\
    ABC\_15\_00002199 & \num{2.2869e-05} & \bfseries \num{9.4658e-06} & \num{2.416} & SGR \\
    ABC\_16\_00002898 & \num{9.9694e-06} & \bfseries \num{7.2026e-06} & \num{1.384} & SGR \\
    ABC\_17\_00003340 & \num{8.1645e-06} & \bfseries \num{6.4142e-06} & \num{1.273} & SGR \\
    ABC\_18\_00003838 & \num{8.4423e-06} & \bfseries \num{5.4390e-06} & \num{1.552} & SGR \\
    ABC\_19\_00005021 & \num{7.9151e-06} & \bfseries \num{5.0096e-06} & \num{1.580} & SGR \\
    ABC\_20\_00005613 & \num{8.6521e-06} & \bfseries \num{7.7878e-06} & \num{1.111} & SGR \\
    \midrule
    Wins & 4 & 23 & -- & -- \\
    \bottomrule
  \end{tabular}
\end{table}

\begin{table}[H]
  \centering
  \caption{Ghost-component detection on the complete meshes extracted from the respective input point-cloud bounding boxes with 10\% padding per side. ``Comp.'' is the total connected-component count, ``Ghost'' is the number classified as remote, and $G_{\mathrm{area}}$ is their percentage of total mesh area.}
  \label{tab:dwg-ghost}
  \scriptsize
  \setlength{\tabcolsep}{4pt}
  \renewcommand{\arraystretch}{0.94}
  \begin{tabular}{lrrr@{\qquad}rrr}
    \toprule
    & \multicolumn{3}{c}{DWG} & \multicolumn{3}{c}{SGR} \\
    \cmidrule(lr){2-4}\cmidrule(lr){5-7}
    Dataset & Comp. & Ghost & $G_{\mathrm{area}}$ (\%)
            & Comp. & Ghost & $G_{\mathrm{area}}$ (\%) \\
    \midrule
    Bunny & 1 & 0 & \num{0.000} & 1 & 0 & \num{0.000} \\
    Knot & 1 & 0 & \num{0.000} & 1 & 0 & \num{0.000} \\
    Armadillo & 1 & 0 & \num{0.000} & 1 & 0 & \num{0.000} \\
    CV2Radial\_a020\_f16 & 2 & 1 & \bfseries \num{4.679} & 1 & 0 & \num{0.000} \\
    FlowerPetal & 1 & 0 & \num{0.000} & 1 & 0 & \num{0.000} \\
    Sphere & 2 & 1 & \bfseries \num{18.386} & 1 & 0 & \num{0.000} \\
    Monkey & 73 & 0 & \num{0.000} & 3 & 0 & \num{0.000} \\
    ABC\_01\_00004286 & 1 & 0 & \num{0.000} & 1 & 0 & \num{0.000} \\
    ABC\_02\_00001373 & 2 & 0 & \num{0.000} & 1 & 0 & \num{0.000} \\
    ABC\_03\_00003214 & 1 & 0 & \num{0.000} & 4 & 0 & \num{0.000} \\
    ABC\_04\_00009278 & 1 & 0 & \num{0.000} & 1 & 0 & \num{0.000} \\
    ABC\_05\_00009498 & 121 & 0 & \num{0.000} & 6 & 0 & \num{0.000} \\
    ABC\_06\_00001208 & 1 & 0 & \num{0.000} & 1 & 0 & \num{0.000} \\
    ABC\_07\_00004477 & 1 & 0 & \num{0.000} & 1 & 0 & \num{0.000} \\
    ABC\_08\_00002423 & 221 & 0 & \num{0.000} & 1 & 0 & \num{0.000} \\
    ABC\_09\_00000117 & 1 & 0 & \num{0.000} & 1 & 0 & \num{0.000} \\
    ABC\_10\_00000552 & 1 & 0 & \num{0.000} & 1 & 0 & \num{0.000} \\
    ABC\_11\_00000758 & 1 & 0 & \num{0.000} & 1 & 0 & \num{0.000} \\
    ABC\_12\_00001063 & 1 & 0 & \num{0.000} & 1 & 0 & \num{0.000} \\
    ABC\_13\_00001430 & 1 & 0 & \num{0.000} & 1 & 0 & \num{0.000} \\
    ABC\_14\_00001828 & 1 & 0 & \num{0.000} & 1 & 0 & \num{0.000} \\
    ABC\_15\_00002199 & 12 & 0 & \num{0.000} & 1 & 0 & \num{0.000} \\
    ABC\_16\_00002898 & 1 & 0 & \num{0.000} & 1 & 0 & \num{0.000} \\
    ABC\_17\_00003340 & 4 & 0 & \num{0.000} & 1 & 0 & \num{0.000} \\
    ABC\_18\_00003838 & 1 & 0 & \num{0.000} & 1 & 0 & \num{0.000} \\
    ABC\_19\_00005021 & 1 & 0 & \num{0.000} & 1 & 0 & \num{0.000} \\
    ABC\_20\_00005613 & 1 & 0 & \num{0.000} & 1 & 0 & \num{0.000} \\
    \midrule
    Datasets with ghosts & \multicolumn{3}{c}{2} & \multicolumn{3}{c}{0} \\
    \bottomrule
  \end{tabular}
\end{table}

\clearpage


\noindent\textbf{High-dimensional reconstruction.}\par
We also test some high-dimensional surfaces.

\begin{table}[H]
  \centering
  \caption{Formal high-dimensional Energy--SGR reconstruction results in normalized coordinates. Here $(m,D)$ gives the intrinsic and ambient dimensions, and $G_{\mathrm{point}}$ is the pointwise high-dimensional ghost ratio. Each experiment starts from a one-million-point synthetic input cloud and uses $100{,}000$ evaluation points.}
  \label{tab:highdim-sgr}
  \scriptsize
  \setlength{\tabcolsep}{4pt}
  \renewcommand{\arraystretch}{1.05}
  \begin{tabular}{lccrrr}
    \toprule
    Example & $(m,D)$ & Topology
      & RMSE & Chamfer $L^2$ & $G_{\mathrm{point}}$ \\
    \midrule
    Wavy tube
      & $(3,4)$ & $S^1\!\times\!S^2$
      & \num{7.34687e-4} & \num{1.29127e-6} & \num{0} \\
    Twisted torus
      & $(5,6)$ & $T^2\!\times\!S^3$
      & \num{1.91479e-3} & \num{8.49488e-6} & \num{0} \\
    Coupled torus--sphere
      & $(7,8)$ & $T^3\!\times\!S^4$
      & \num{4.82662e-3} & \num{4.71773e-5} & \num{0} \\
    Four-cycle torus--sphere
      & $(8,9)$ & $T^4\!\times\!S^4$
      & \num{9.86736e-3} & \num{1.63859e-4} & \num{0} \\
    M\"obius--Clifford (10D)
      & $(9,10)$ & $S^4\!\times\!S^5$
      & \num{8.17170e-4} & \num{1.43075e-6} & \num{0} \\
    M\"obius--Clifford (12D)
      & $(11,12)$ & $S^5\!\times\!S^6$
      & \num{4.57399e-3} & \num{6.13201e-5} & \num{0} \\
    \bottomrule
  \end{tabular}
\end{table}

\noindent\textbf{Geometric accuracy.}
All six runs initialize one million projection candidates uniformly in the
normalized bounding box and retain $250{,}000$ accepted zero-set points. In
the normalized coordinates reported in Table~\ref{tab:highdim-sgr}, the
fitting RMSE ranges from \num{7.34687e-4} to \num{9.86736e-3}, and the
two-sided squared projection discrepancy ranges from \num{1.29127e-6} to
\num{1.63859e-4}. The wavy-tube example in $\mathbb{R}^{4}$ has the smallest
error under both measures, whereas
$T^4\times S^4\subset\mathbb{R}^{9}$ has the largest.

\noindent\textbf{Ghost-zero detection.}
The reported pointwise ghost-zero ratio is zero in all six experiments.
Because this ratio is evaluated on the retained finite point-set
reconstruction, a zero value does not by itself certify the complete absence
of unsupported zeros elsewhere in the bounding box.

\noindent\textbf{Interpretation and scope.}
Error is not monotone in ambient dimension. In particular, the
M\"obius--Clifford example in $\mathbb{R}^{10}$ has the second-smallest RMSE
and Chamfer value of the six cases, despite its higher ambient dimension. The
$12$-dimensional example has a lower RMSE than the coupled examples in
$\mathbb{R}^{8}$ and $\mathbb{R}^{9}$, while its Chamfer value lies between
the corresponding $8$- and $9$-dimensional values. This variation indicates
that the measured difficulty is not determined by ambient dimension alone.
The experiments support the applicability of SGR to these synthetic
high-dimensional codimension-one manifolds, but not comparative superiority:
the study contains no matched high-dimensional baseline, and a finite
point-set reconstruction does not establish connectedness, topology, or
complete recovery of the zero set.

\section{Conclusion}
We introduced a score-guided framework inspired by diffusion model for learning an implicit representation of a manifold from an unoriented point cloud. The central observation is that, in a shrinking tubular neighborhood of the data manifold, the small-noise diffusion score approximates the nearest-point displacement. This relation turns the score field into geometric supervision for learning the nonnegative potential $H_{\theta}=\tfrac12\Phi_{\theta}^{2}$. The local score-pull term fits the squared-distance geometry near the observations, while the exterior direction term constrains the global score flow without treating score magnitude as a reliable distance estimate far from the manifold. Under suitable assumptions, this construction keeps the learned potential positive away from the target and excludes unsupported exterior zeros.

The numerical experiments support the proposed local-to-global design.
Under a matched evaluation protocol, SGR outperforms DWG under both
distance measures on \(23\) of the \(27\) two-dimensional surface
benchmarks and produces no detected remote components. Experiments on
six codimension-one manifolds, with intrinsic dimensions ranging from
\(3\) to \(11\) and ambient spaces up to \(\mathbb{R}^{12}\), further
demonstrate that Energy--SGR extends beyond two-dimensional surfaces
while maintaining accurate and ghost-free reconstructions. Together,
these results indicate that the proposed potential-learning framework
combines local geometric accuracy with global control of spurious zero
sets across a broad range of dimensions.

Taken together, the theoretical analysis and numerical experiments support the
central principle of this work: low-noise diffusion-score geometry can be
transferred into a scalar potential that accurately captures the manifold near
the data while providing effective global control of the learned zero set. This
establishes a principled connection between score-based diffusion and implicit
manifold reconstruction, showing that diffusion scores can serve not only as
generative guidance but also as a practical source of geometric supervision for
recovering continuous manifold representations in both low- and
high-dimensional ambient spaces.

\section{Further Work}

Several directions remain for future investigation.

\begin{enumerate}
    \item \textbf{Extension to higher-dimensional manifolds.}
    The current numerical implementation focuses on two-dimensional closed
    manifolds embedded in $\mathbb{R}^3$, whereas the main geometric arguments
    are formulated more generally for a $d$-dimensional manifold embedded in
    $\mathbb{R}^D$. Extending the proposed framework to higher intrinsic and
    ambient dimensions is therefore a natural direction for future work. For
    manifolds of codimension greater than one, this extension may also require
    replacing the current scalar implicit representation with a vector-valued
    implicit map, a learned projection map, or another representation suitable
    for general codimensional manifolds.

    \item \textbf{More sample-efficient estimation of small-noise scores.}
    The reconstruction accuracy of our method depends strongly on the accuracy
    of the small-noise score, since the geometric supervision is based on the
    approximation
    \[
        \sigma^2 s_\sigma(x) \approx \pi(x)-x.
    \]
    For low-dimensional manifolds, an empirical Gaussian barycenter computed
    from a sufficiently dense point cloud provides an effective score
    estimator. However, the required sample size grows rapidly with the
    intrinsic dimension. In particular, our finite-sample analysis suggests a
    sample complexity of order $O(\sigma^{-(d+3)})$, making direct empirical
    score estimation impractical for high-dimensional manifolds. Future work
    should therefore investigate more sample-efficient alternatives, such as
    neural score estimation, pretrained diffusion models, hybrid neural and
    nonparametric estimators, or score learning in a lower-dimensional latent
    space. The main challenge is to maintain sufficient accuracy in the
    small-noise regime, where the score contains the most precise local
    geometric information.

    \item \textbf{Reconstruction from noisy observations.}
    The current formulation assumes that the input samples lie exactly on the
    target manifold. In practical applications, however, point clouds are
    usually corrupted by observation noise. Since diffusion models are
    naturally designed around noise perturbation and denoising, it is promising
    to extend the proposed method to a unified denoising-and-reconstruction
    framework. A key theoretical problem is to distinguish the
    observation-noise scale from the Gaussian smoothing scale used to define
    the score, and to determine how their interaction affects the
    score-to-projection relation. Establishing reconstruction guarantees that
    explicitly incorporate observation noise and score-estimation errors would
    substantially broaden the applicability of the proposed method.
\end{enumerate}

\section*{Acknowledgment}

This work is supported by NSFC under grant 12571471 and the ShanghaiTech Faculty Start-Up Fund.

\bibliographystyle{unsrt}
\bibliography{ref}

@article{Isomap,
  author = {J. B. Tenenbaum and V. de Silva and J. C. Langford},
  title = {{A global geometric framework for nonlinear dimensionality reduction}},
  year = {2000},
  journal = {Science},
  volume = {290},
  number = {5500},
  pages = {2319--2323},
  doi = {10.1126/science.290.5500.2319},
  note = {DOI: \href{https://doi.org/10.1126/science.290.5500.2319} {10.1126/science.290.5500.2319}}
}

@article{LLE,
  author = {S. T. Roweis and L. K. Saul},
  title = {{Nonlinear dimensionality reduction by locally linear embedding}},
  year = {2000},
  journal = {Science},
  volume = {290},
  number = {5500},
  pages = {2323--2326},
  doi = {10.1126/science.290.5500.2323},
  note = {DOI: \href{https://doi.org/10.1126/science.290.5500.2323} {10.1126/science.290.5500.2323}}
}

@article{LaplacianEigenmaps,
  author = {M. Belkin and P. Niyogi},
  title = {{Laplacian eigenmaps for dimensionality reduction and data representation}},
  year = {2003},
  journal = {Neural Computation},
  volume = {15},
  number = {6},
  pages = {1373--1396},
  doi = {10.1162/089976603321780317},
  note = {DOI: \href{https://doi.org/10.1162/089976603321780317} {10.1162/089976603321780317}}
}

@article{NiyogiSmaleWeinberger2008,
  author = {P. Niyogi and S. Smale and S. Weinberger},
  title = {{Finding the homology of submanifolds with high confidence from random samples}},
  year = {2008},
  journal = {Discrete \& Computational Geometry},
  volume = {39},
  number = {1--3},
  pages = {419--441},
  doi = {10.1007/s00454-008-9053-2},
  note = {DOI: \href{https://doi.org/10.1007/s00454-008-9053-2} {10.1007/s00454-008-9053-2}}
}

@article{MovingLeastSquares,
  author = {M. Alexa and J. Behr and D. Cohen-Or and S. Fleishman and D. Levin and C. T. Silva},
  title = {{Computing and rendering point set surfaces}},
  year = {2003},
  journal = {IEEE Transactions on Visualization and Computer Graphics},
  volume = {9},
  number = {1},
  pages = {3--15},
  doi = {10.1109/TVCG.2003.1175093},
  note = {DOI: \href{https://doi.org/10.1109/TVCG.2003.1175093} {10.1109/TVCG.2003.1175093}}
}

@inproceedings{PoissonReconstruction,
  author = {M. Kazhdan and M. Bolitho and H. Hoppe},
  title = {{Poisson surface reconstruction}},
  year = {2006},
  booktitle = {Proceedings of the Fourth Eurographics Symposium on Geometry Processing},
  pages = {61--70},
  doi = {10.2312/SGP/SGP06/061-070},
  note = {DOI: \href{https://doi.org/10.2312/SGP/SGP06/061-070} {10.2312/SGP/SGP06/061-070}}
}

@article{DensityRidges,
  author = {C. R. Genovese and M. Perone-Pacifico and I. Verdinelli and L. Wasserman},
  title = {{Nonparametric ridge estimation}},
  year = {2014},
  journal = {The Annals of Statistics},
  volume = {42},
  number = {4},
  pages = {1511--1545},
  doi = {10.1214/14-AOS1218},
  note = {DOI: \href{https://doi.org/10.1214/14-AOS1218} {10.1214/14-AOS1218}}
}

@inproceedings{SAL,
  author = {M. Atzmon and Y. Lipman},
  title = {{SAL: Sign agnostic learning of shapes from raw data}},
  year = {2020},
  booktitle = {Proceedings of the IEEE/CVF Conference on Computer Vision and Pattern Recognition},
  pages = {2565--2574},
  url = {https://openaccess.thecvf.com/content_CVPR_2020/html/Atzmon_SAL_Sign_Agnostic_Learning_of_Shapes_From_Raw_Data_CVPR_2020_paper.html},
  note = {Available at: \href{https://openaccess.thecvf.com/content_CVPR_2020/html/Atzmon_SAL_Sign_Agnostic_Learning_of_Shapes_From_Raw_Data_CVPR_2020_paper.html} {CVF Open Access}}
}

@inproceedings{IGR,
  author = {A. Gropp and L. Yariv and N. Haim and M. Atzmon and Y. Lipman},
  title = {{Implicit geometric regularization for learning shapes}},
  year = {2020},
  booktitle = {Proceedings of the 37th International Conference on Machine Learning},
  volume = {119},
  series = {Proceedings of Machine Learning Research},
  pages = {3789--3799},
  url = {https://proceedings.mlr.press/v119/gropp20a.html},
  note = {Available at: \href{https://proceedings.mlr.press/v119/gropp20a.html} {PMLR}}
}

@inproceedings{NeuralPull,
  author = {B. Ma and Z. Han and Y.-S. Liu and M. Zwicker},
  title = {{Neural-Pull: Learning Signed Distance Function from Point clouds by Learning to Pull Space onto Surface}},
  year = {2021},
  booktitle = {Proceedings of the 38th International Conference on Machine Learning},
  volume = {139},
  series = {Proceedings of Machine Learning Research},
  pages = {7246--7257},
  url = {https://proceedings.mlr.press/v139/ma21b.html},
  note = {Available at: \href{https://proceedings.mlr.press/v139/ma21b.html} {PMLR}}
}

@inproceedings{DiGS,
  author = {Y. Ben-Shabat and C. H. Koneputugodage and S. Gould},
  title = {{DiGS: Divergence guided shape implicit neural representation for unoriented point clouds}},
  year = {2022},
  booktitle = {Proceedings of the IEEE/CVF Conference on Computer Vision and Pattern Recognition},
  pages = {19323--19332},
  url = {https://openaccess.thecvf.com/content/CVPR2022/html/Ben-Shabat_DiGS_Divergence_Guided_Shape_Implicit_Neural_Representation_for_Unoriented_Point_CVPR_2022_paper.html},
  note = {Available at: \href{https://openaccess.thecvf.com/content/CVPR2022/html/Ben-Shabat_DiGS_Divergence_Guided_Shape_Implicit_Neural_Representation_for_Unoriented_Point_CVPR_2022_paper.html} {CVF Open Access}}
}

@inproceedings{SSP,
  author = {R. Zhu and D. Kang and K.-H. Hui and Y. Qian and S. Qiu and Z. Dong and L. Bao and P.-A. Heng and C.-W. Fu},
  title = {{SSP: Semi-signed prioritized neural fitting for surface reconstruction from unoriented point clouds}},
  year = {2024},
  booktitle = {Proceedings of the IEEE/CVF Winter Conference on Applications of Computer Vision},
  pages = {3769--3778},
  url = {https://openaccess.thecvf.com/content/WACV2024/html/Zhu_SSP_Semi-Signed_Prioritized_Neural_Fitting_for_Surface_Reconstruction_From_Unoriented_WACV_2024_paper.html},
  note = {Available at: \href{https://openaccess.thecvf.com/content/WACV2024/html/Zhu_SSP_Semi-Signed_Prioritized_Neural_Fitting_for_Surface_Reconstruction_From_Unoriented_WACV_2024_paper.html} {CVF Open Access}}
}

@article{NNVIPSS,
  author = {J. Xia and T. Ju},
  title = {{Variational surface reconstruction using natural neighbors}},
  year = {2025},
  journal = {ACM Transactions on Graphics},
  volume = {44},
  number = {4},
  pages = {Article 85},
  doi = {10.1145/3731191},
  note = {Proceedings of ACM SIGGRAPH 2025. DOI: \href{https://doi.org/10.1145/3731191} {10.1145/3731191}}
}

@article{DWG,
  author = {W. Liu and J. Li and X. Chen and F. Hou and S. Xin and X. Wang and Z. Wu and C. Qian and Y. He},
  title = {{Diffusing winding gradients (DWG): A parallel and scalable method for 3D reconstruction from unoriented point clouds}},
  year = {2025},
  journal = {ACM Transactions on Graphics},
  volume = {44},
  number = {2},
  pages = {Article 19},
  doi = {10.1145/3727873},
  note = {Presented at ACM SIGGRAPH 2025. DOI: \href{https://doi.org/10.1145/3727873} {10.1145/3727873}}
}

@inproceedings{SongEtAl2021,
  author = {Y. Song and J. Sohl-Dickstein and D. P. Kingma and A. Kumar and S. Ermon and B. Poole},
  title = {{Score-based generative modeling through stochastic differential equations}},
  year = {2021},
  booktitle = {International Conference on Learning Representations},
  url = {https://openreview.net/forum?id=PxTIG12RRHS},
  note = {Available at: \href{https://openreview.net/forum?id=PxTIG12RRHS} {OpenReview}}
}

@article{FeffermanMitterNarayanan2016,
  author = {C. Fefferman and S. Mitter and H. Narayanan},
  title = {{Testing the manifold hypothesis}},
  year = {2016},
  journal = {Journal of the American Mathematical Society},
  volume = {29},
  number = {4},
  pages = {983--1049},
  doi = {10.1090/jams/852},
  note = {DOI: \href{https://doi.org/10.1090/jams/852} {10.1090/jams/852}}
}

@inproceedings{StanczukEtAl2024,
  author = {J. P. Sta\'nczuk and G. Batzolis and T. Deveney and C.-B. Sch\"onlieb},
  title = {{Diffusion models encode the intrinsic dimension of data manifolds}},
  year = {2024},
  booktitle = {Proceedings of the 41st International Conference on Machine Learning},
  volume = {235},
  series = {Proceedings of Machine Learning Research},
  pages = {46412--46440},
  url = {https://proceedings.mlr.press/v235/stanczuk24a.html},
  note = {Available at: \href{https://proceedings.mlr.press/v235/stanczuk24a.html} {PMLR}}
}

@inproceedings{KamkariEtAl2024,
  author = {H. Kamkari and B. L. Ross and R. Hosseinzadeh and J. C. Cresswell and G. Loaiza-Ganem},
  title = {{A geometric view of data complexity: Efficient local intrinsic dimension estimation with diffusion models}},
  year = {2024},
  booktitle = {Advances in Neural Information Processing Systems},
  volume = {37},
  pages = {38307--38354},
  url = {https://proceedings.neurips.cc/paper_files/paper/2024/hash/43ab1646052dab79731f5d70bf40f6dc-Abstract-Conference.html},
  note = {Available at: \href{https://proceedings.neurips.cc/paper_files/paper/2024/hash/43ab1646052dab79731f5d70bf40f6dc-Abstract-Conference.html} {NeurIPS Proceedings}}
}

@inproceedings{KharitenkoEtAl2026,
  author = {A. Kharitenko and Z. Shen and {De Santi}, R. and N. He and F. D\"orfler},
  title = {{Landing with the score: Riemannian optimization through denoising}},
  year = {2026},
  booktitle = {International Conference on Learning Representations},
  url = {https://arxiv.org/abs/2509.23357},
  note = {arXiv: \href{https://arxiv.org/abs/2509.23357} {2509.23357}}
}

@inproceedings{liu2025improving,
  author = {Z. Liu and W. Zhang and T. Li},
  title = {{Improving the Euclidean diffusion generation of manifold data by mitigating score function singularity}},
  year = {2025},
  booktitle = {Advances in Neural Information Processing Systems},
  volume = {38},
  pages = {110885--110917},
  doi = {10.52202/085713-3704},
  url = {https://proceedings.neurips.cc/paper_files/paper/2025/hash/a0d2345b43e66fa946155c98899dc03b-Abstract-Conference.html},
  note = {DOI: \href{https://doi.org/10.52202/085713-3704} {10.52202/085713-3704}. Available at: \href{https://proceedings.neurips.cc/paper_files/paper/2025/hash/a0d2345b43e66fa946155c98899dc03b-Abstract-Conference.html} {NeurIPS Proceedings}}
}

@misc{DeBortoliEtAl2024,
  author = {{De Bortoli}, V. and M. Hutchinson and P. Wirnsberger and A. Doucet},
  title = {{Target score matching}},
  year = {2024},
  howpublished = {\emph{arXiv preprint arXiv:2402.08667}},
  eprint = {2402.08667},
  archivePrefix = {arXiv},
  url = {https://arxiv.org/abs/2402.08667},
  note = {arXiv: \href{https://arxiv.org/abs/2402.08667} {2402.08667}}
}

@article{AamariLevrard2019,
  author = {E. Aamari and C. Levrard},
  title = {{Nonasymptotic rates for manifold, tangent space and curvature estimation}},
  year = {2019},
  journal = {The Annals of Statistics},
  volume = {47},
  number = {1},
  pages = {177--204},
  doi = {10.1214/18-AOS1685},
  note = {doi: \href{https://doi.org/10.1214/18-AOS1685}{10.1214/18-AOS1685}}
}

@book{BoucheronLugosiMassart2013,
  author = {S. Boucheron and G. Lugosi and P. Massart},
  title = {{Concentration Inequalities: A Nonasymptotic Theory of Independence}},
  year = {2013},
  publisher = {Oxford University Press}
}

@article{AbsilMahonyAndrews2005,
  author = {P.-A. Absil and R. Mahony and B. Andrews},
  title = {{Convergence of the iterates of descent methods for analytic cost functions}},
  year = {2005},
  journal = {SIAM Journal on Optimization},
  volume = {16},
  number = {2},
  pages = {531--547},
  doi = {10.1137/040605266},
  note = {\href{https://doi.org/10.1137/040605266}{doi:10.1137/040605266}}
}

@misc{pavlova_low_noise,
  author = {E. Pavlova and X.-X. Wei},
  title = {{Diffusion models under low-noise regime}},
  year = {2025},
  howpublished = {\emph{arXiv preprint arXiv:2506.07841}},
  eprint = {2506.07841},
  archivePrefix = {arXiv},
  url = {https://arxiv.org/abs/2506.07841},
  note = {arXiv: \href{https://arxiv.org/abs/2506.07841}{2506.07841}}
}

@misc{zhang_score_decomp,
  author = {Z. Zhang and K. Huang and T. Zhao and M. Wang and M. Chen},
  title = {{Diffusion model for manifold data: Score decomposition, curvature, and statistical complexity}},
  year = {2026},
  howpublished = {\emph{arXiv preprint arXiv:2603.20645}},
  eprint = {2603.20645},
  archivePrefix = {arXiv},
  url = {https://arxiv.org/abs/2603.20645},
  note = {arXiv: \href{https://arxiv.org/abs/2603.20645}{2603.20645}}
}

@article{FukunagaHostetler1975,
  author = {K. Fukunaga and L. D. Hostetler},
  title = {{The estimation of the gradient of a density function, with applications in pattern recognition}},
  year = {1975},
  journal = {IEEE Transactions on Information Theory},
  volume = {21},
  number = {1},
  pages = {32--40},
  doi = {10.1109/TIT.1975.1055330},
  note = {DOI: 10.1109/TIT.1975.1055330}
}

@article{ComaniciuMeer2002,
  author = {D. Comaniciu and P. Meer},
  title = {{Mean shift: A robust approach toward feature space analysis}},
  year = {2002},
  journal = {IEEE Transactions on Pattern Analysis and Machine Intelligence},
  volume = {24},
  number = {5},
  pages = {603--619},
  doi = {10.1109/34.1000236},
  note = {DOI: 10.1109/34.1000236}
}

@article{Bentley1975,
  author = {J. L. Bentley},
  title = {{Multidimensional binary search trees used for associative searching}},
  year = {1975},
  journal = {Communications of the ACM},
  volume = {18},
  number = {9},
  pages = {509--517},
  doi = {10.1145/361002.361007},
  note = {doi: \href{https://doi.org/10.1145/361002.361007}{10.1145/361002.361007}}
}

@article{LorensenCline1987,
  author = {W. E. Lorensen and H. E. Cline},
  title = {{Marching cubes: A high resolution 3D surface construction algorithm}},
  year = {1987},
  journal = {ACM SIGGRAPH Computer Graphics},
  volume = {21},
  number = {4},
  pages = {163--169},
  doi = {10.1145/37402.37422},
  note = {doi: \href{https://doi.org/10.1145/37402.37422}{10.1145/37402.37422}}
}

@inproceedings{Koch2019ABC,
  author = {S. Koch and A. Matveev and Z. Jiang and F. Williams and A. Artemov and E. Burnaev and M. Alexa and D. Zorin and D. Panozzo},
  title = {{{ABC}: A big {CAD} model dataset for geometric deep learning}},
  year = {2019},
  booktitle = {Proceedings of the IEEE/CVF Conference on Computer Vision and Pattern Recognition},
  pages = {9601--9611},
  url = {https://arxiv.org/abs/1812.06216},
  note = {arXiv: \href{https://arxiv.org/abs/1812.06216}{1812.06216}}
}

@inproceedings{Du2023EnergyDiffusion,
  author = {Y. Du and C. Durkan and R. Strudel and J. B. Tenenbaum and S. Dieleman and R. Fergus and J. Sohl-Dickstein and A. Doucet and W. S. Grathwohl},
  title = {{Reduce, reuse, recycle: Compositional generation with energy-based diffusion models and MCMC}},
  year = {2023},
  booktitle = {Proceedings of the 40th International Conference on Machine Learning},
  volume = {202},
  pages = {8489--8510},
  url = {https://proceedings.mlr.press/v202/du23a.html},
  note = {URL: \href{https://proceedings.mlr.press/v202/du23a.html} {https://proceedings.mlr.press/v202/du23a.html}}
}

@inproceedings{Chao2023ConservativeScore,
  author = {C.-H. Chao and W.-F. Sun and B.-W. Cheng and C.-Y. Lee},
  title = {{On investigating the conservative property of score-based generative models}},
  year = {2023},
  booktitle = {Proceedings of the 40th International Conference on Machine Learning},
  volume = {202},
  pages = {4076--4095},
  url = {https://proceedings.mlr.press/v202/chao23a.html},
  note = {URL: \href{https://proceedings.mlr.press/v202/chao23a.html} {https://proceedings.mlr.press/v202/chao23a.html}}
}

@inproceedings{HorvatPfister2024GaugeFreedom,
  author = {C. Horvat and J.-P. Pfister},
  title = {{On gauge freedom, conservativity and intrinsic dimensionality estimation in diffusion models}},
  year = {2024},
  booktitle = {International Conference on Learning Representations},
  url = {https://arxiv.org/abs/2402.03845},
  note = {arXiv: \href{https://arxiv.org/abs/2402.03845}{2402.03845}}
}

@inproceedings{sitzmann2020siren,
  author = {V. Sitzmann and J. N. P. Martel and A. W. Bergman and D. B. Lindell and G. Wetzstein},
  title = {{Implicit neural representations with periodic activation functions}},
  year = {2020},
  booktitle = {Advances in Neural Information Processing Systems},
  volume = {33},
  pages = {7462--7473},
  url = {https://arxiv.org/abs/2006.09661},
  note = {arXiv: \href{https://arxiv.org/abs/2006.09661}{2006.09661}}
}

\newpage
\appendix
\renewcommand{\thesection}{\Alph{section}}

\begin{center}
    {\LARGE\bfseries Appendix}
\end{center}

\titleformat{\section}
  {\normalfont\Large\bfseries\centering}
  {Appendix \thesection.}
  {0.5em}
  {}

\section{A Uniform Projection Estimate for the Gaussian-Smoothed Score}\label{Appendix A}

\begin{lemma}[Gaussian moment estimate]
\label{lem:gaussian-second-moment}
Let $d\ge 1$, $\ell\in\mathbb Z_{\ge 0}$, $c>0$, and $\sigma>0$.
Then there exists a constant $C=C(d,\ell,c)>0$ such that, for every $R>0$,
\addtocounter{equation}{3}
\begin{equation}
\label{eq:gaussian-moment-scaling}
    \int_{\|u\|\le R}
    \|u\|^\ell
    \exp\left(-\frac{c\|u\|^2}{\sigma^2}\right)\,du
    \le
    C\sigma^{d+\ell}.
\end{equation}
\addtocounter{equation}{2}
\end{lemma}

\begin{proof}
By the change of variables $u=\sigma v$,
\[
\begin{aligned}
    \int_{\|u\|\le R}
    \|u\|^\ell
    \exp\left(-\frac{c\|u\|^2}{\sigma^2}\right)\,du
    &\le
    \int_{\mathbb R^d}
    \|u\|^\ell
    \exp\left(-\frac{c\|u\|^2}{\sigma^2}\right)\,du \\
    &=
    \sigma^{d+\ell}
    \int_{\mathbb R^d}
    \|v\|^\ell e^{-c\|v\|^2}\,dv.
\end{aligned}
\]
The last integral is finite and depends only on $d$, $\ell$, and $c$.
\end{proof}

\begin{lemma}[Gaussian tail estimate]
\label{lem:gaussian-tail}
Let $d\ge 1$ and $\ell\in\mathbb Z_{\ge 0}$. For $\delta>0$ and $\sigma>0$,
define
\[
    T_\ell(\delta,\sigma)
    :=
    \int_{\|u\|\ge \delta}
    \|u\|^\ell
    \exp\left(-\frac{\|u\|^2}{2\sigma^2}\right)\,du .
\]
If $\delta/\sigma\ge 1$, then there exists a constant $C=C(d,\ell)>0$,
such that
\begin{equation}
\label{eq:moment-bound}
    T_\ell(\delta,\sigma)
    \le
   C
    \sigma^{d+\ell}
    \left(\frac{\delta}{\sigma}\right)^{d+\ell-2}
    \exp\left(-\frac{\delta^2}{2\sigma^2}\right).
\end{equation}

In particular, for every $N>0$, let $A_N:=\sqrt{2(N+1)}$ and,
if
$
    R_\sigma:=A_N\sigma\sqrt{\log(1/\sigma)},
$
then
\begin{equation}
\label{eq:tail-R}
    \int_{\|u\|\ge R_\sigma}
    \|u\|^\ell
    \exp\left(-\frac{\|u\|^2}{2\sigma^2}\right)\,du
    =
    O\left(\sigma^{d+\ell+N}\right),
    \qquad
    \sigma\to 0,
\end{equation}
where the implicit constant $C=C(d,\ell,N)$ in \eqref{eq:tail-R} only depends on $d,\ell$ and $N$.
\end{lemma}

\begin{proof}
By polar coordinates in $\mathbb R^d$,
\[
\begin{aligned}
    T_\ell(\delta,\sigma)
    &=
    \omega_{d-1}
    \int_\delta^\infty
    r^{d+\ell-1}
    \exp\left(-\frac{r^2}{2\sigma^2}\right)\,dr,
\end{aligned}
\]
where $\omega_{d-1}$ is the surface area of $\mathbb S^{d-1}$.

Let
$
    r=\sigma t,
    dr=\sigma\,dt,
    a:=\frac{\delta}{\sigma},
$
then
\[
\begin{aligned}
    T_\ell(\delta,\sigma)
    &=
    \omega_{d-1}
    \sigma^{d+\ell}
    \int_a^\infty
    t^{d+\ell-1}e^{-t^2/2}\,dt .
\end{aligned}
\]
Set
$
    m:=d+\ell-1.
$
Since $a\ge 1$, it is enough to prove
\[
    \int_a^\infty t^m e^{-t^2/2}\,dt
    \le
    C a^{m-1}e^{-a^2/2}.
\]

If $m=0$, then for $t\ge a$,
\[
    1\le \frac{t}{a}.
\]
Hence
\[
    \int_a^\infty e^{-t^2/2}\,dt
    \le
    \frac1a
    \int_a^\infty t e^{-t^2/2}\,dt
    =
    \frac1a e^{-a^2/2}.
\]

Now suppose $m\ge 1$. We have
\[
\begin{aligned}
    \int_a^\infty t^m e^{-t^2/2}\,dt
    &=
    \int_a^\infty t^{m-1}\cdot t e^{-t^2/2}\,dt        \\
    &=
    a^{m-1}e^{-a^2/2}
    +(m-1)\int_a^\infty t^{m-2}e^{-t^2/2}\,dt .
\end{aligned}
\]
Repeating this estimate finitely many times gives
\[
    \int_a^\infty t^m e^{-t^2/2}\,dt
    \le
    C a^{m-1}e^{-a^2/2},
    \qquad a\ge 1.
\]
Therefore,
\[
\begin{aligned}
    T_\ell(\delta,\sigma)
    &\le
   C
    \sigma^{d+\ell}
    a^{d+\ell-2}
    e^{-a^2/2}        \\
    &=
   C
    \sigma^{d+\ell}
    \left(\frac{\delta}{\sigma}\right)^{d+\ell-2}
    \exp\left(-\frac{\delta^2}{2\sigma^2}\right).
\end{aligned}
\]
This proves \eqref{eq:moment-bound}.

It remains to prove the logarithmic cutoff estimate. Let
\[
    R_\sigma=A_N\sigma\sqrt{\log(1/\sigma)}.
\]
Then
\[
    \frac{R_\sigma}{\sigma}
    =
    A_N\sqrt{\log(1/\sigma)}.
\]
For $\sigma>0$ sufficiently small, we have $R_\sigma/\sigma\ge 1$.
Applying \eqref{eq:moment-bound} with $\delta=R_\sigma$, we obtain
\[
\begin{aligned}
    &\int_{\|u\|\ge R_\sigma}
    \|u\|^\ell
    \exp\left(-\frac{\|u\|^2}{2\sigma^2}\right)\,du             \\
    &\qquad\le
   C
    \sigma^{d+\ell}
    \left(A_N\sqrt{\log(1/\sigma)}\right)^{d+\ell-2}
    \exp\left(
        -\frac{A_N^2\log(1/\sigma)}{2}
    \right)                                                     \\
    &\qquad=
   C
   A_N^{d+\ell-2}
    \sigma^{d+\ell}
    \left(\log\frac1\sigma\right)^{(d+\ell-2)/2}
    \sigma^{A_N^2/2}.
\end{aligned}
\]
Since any fixed power of $\log(1/\sigma)$ is dominated by a small negative
power of $\sigma$, we can choose $A_N^2/2=N+1$, and hence
\[
    \left(\log\frac1\sigma\right)^{(d+\ell-2)/2}
    \sigma^{A_N^2/2}
    =
    O(\sigma^N).
\]
Hence
\[
    \int_{\|u\|\ge R_\sigma}
    \|u\|^\ell
    \exp\left(-\frac{\|u\|^2}{2\sigma^2}\right)\,du
    =
    O\left(\sigma^{d+\ell+N}\right).
\]
The proof is complete.
\end{proof}

We now prove Theorem~\ref{thm:local-score-projection}.

\begin{proof}[Proof of Theorem~\ref{thm:local-score-projection}]
All constants below are uniform in $p\in{\mathcal M}$, in $x\in T_\sigma$, and in all sufficiently small $\sigma$. We always take $\sigma_0$ small enough that $C_0\sigma_0<\tau$, so the nearest-point projection is well-defined. Put
\[
  p:=\pi(x),
  \qquad
  \eta:=x-p .
\]
Then $\eta\in N_p{\mathcal M}$ and $\norm{\eta}\leq C_0\sigma$.

\noindent\textbf{1. Reduction to a weighted average.}
Write
\[
  c_\sigma:=(2\pi\sigma^2)^{-D/2},
  \qquad
  \psi_\sigma(z):=\exp\!\left(-\frac{\norm{z}^2}{2\sigma^2}\right),
\]
so that $\varphi_\sigma=c_\sigma\psi_\sigma$. Define
\begin{equation}
  I:=\int_{\mathcal M} \psi_\sigma(x-y)\rho(y)\dd\vol_\mathcal M(y),
  \qquad
  J:=\int_{\mathcal M} y\,\psi_\sigma(x-y)\rho(y)\dd\vol_\mathcal M(y).
  \label{eq:A-def_IJ}
\end{equation}

Then
\[
  p_\sigma(x)=\int_{\mathcal M}\varphi_\sigma(x-y)\rho(y)\dd\vol_\mathcal M(y)=c_\sigma I,
\]
and the normalizing constant cancels in the score:
\[
  s_\sigma(x)
  =\frac{\nabla_xp_\sigma(x)}{p_\sigma(x)}
  =\frac{c_\sigma\nabla_xI}{c_\sigma I}
  =\frac{\nabla_xI}{I}.
\]
Moreover,
\[
  \nabla_x\psi_\sigma(x-y)
  =\frac{y-x}{\sigma^2}\psi_\sigma(x-y),
\]
and hence
\[
  \nabla_xI
  =\frac{1}{\sigma^2}\int_{\mathcal M} (y-x)\psi_\sigma(x-y)\rho(y)\dd\vol_\mathcal M(y)
  =\frac{J-xI}{\sigma^2}.
\]
Consequently
\begin{equation}\label{eq:J-over-I}
  x+\sigma^2s_\sigma(x)
  =x+\frac{J-xI}{I}
  =\frac{J}{I}.
\end{equation}
Since $\psi_\sigma>0$ and $\rho\geq\rho_{\min}>0$, we have $I>0$. It remains to prove
\begin{equation}\label{eq:goal-ratio}
  \norm{\frac{J}{I}-p}\leq C\sigma^2.
\end{equation}

\noindent\textbf{2. Uniform graph coordinates and the estimations.}
Since ${\mathcal M}$ is compact and $C^3$, and since $\reach({\mathcal M})= \tau>0$,
we may choose tangent-space graph coordinates uniformly in $p$. The reach
lower bound gives the curvature estimate
\[
  \norm{II_q^{\mathcal M}}_{\mathrm{op}}
  \le \reach({\mathcal M})^{-1}
  = \tau^{-1},
  \qquad q\in{\mathcal M},
\]
see Niyogi--Smale--Weinberger~\cite[Proposition~6.1]{NiyogiSmaleWeinberger2008}.
Together with compactness, this yields a uniform graph radius and uniform
derivative bounds; see Aamari--Levrard
\cite[Section~2.2, Lemma~1 and Definition~1]{AamariLevrard2019}.

More precisely, after possibly decreasing the radius, there exist
$\delta=\delta({\mathcal M})>0$ and $K=K({\mathcal M})>0$, independent of $p$, such that for every
$p\in{\mathcal M}$, the nearby part of ${\mathcal M}$ can be written as a graph over
$T_p{\mathcal M}$:
\[
  F_p(u)=p+u+h_p(u),
  \qquad
  u\in B_{2\delta}^d(0)\subset T_p{M}\simeq\R^d,
\]
where $h_p(u)\in N_p{\mathcal M}$,
\[
  h_p(0)=0,
  \qquad
  Dh_p(0)=0,
  \qquad
  B_r^d(0)=\{x\in\R^d:\norm{x}\le r\}.
\]
Here $N_p\mathcal M$ denotes the normal space of $\mathcal M$ at $p$, and
\[
Dh_p(u)\colon \mathbb{R}^d\to N_p\mathcal M,
\qquad
D^2h_p(u)\colon \mathbb{R}^d\times\mathbb{R}^d\to N_p\mathcal M
\]
denote the first and second derivatives of $h_p$ at $u$, respectively.

Moreover,
\begin{equation}\label{eq:D2h-bound}
  \sup_{p\in{\mathcal M}}\sup_{\norm{u}\le 2\delta}
  \norm{D^2h_p(u)}\le K .
\end{equation}
see Niyogi--Smale--Weinberger
\cite[Proposition~6.1]{NiyogiSmaleWeinberger2008};
this is consistent with the above uniform second-derivative bound in
normal graph coordinates.

Therefore, by Taylor's formula with integral remainder,
\[
  h_p(u)
  =h_p(0)+Dh_p(0)u
  +\int_0^1(1-t)D^2h_p(tu)[u,u]\dd t
  =\int_0^1(1-t)D^2h_p(tu)[u,u]\dd t.
\]
Using \eqref{eq:D2h-bound}, then
\[
  \norm{h_p(u)}
  \le
  \int_0^1(1-t)K\norm{u}^2\dd t
  \le
  \frac{K}{2}\norm{u}^2.
\]
Similarly, for every $v\in T_p{\mathcal M}$,
\[
  Dh_p(u)v-Dh_p(0)v
  =
  \int_0^1D^2h_p(tu)[u,v]\dd t,
\]
and since $Dh_p(0)=0$,
\[
  \norm{Dh_p(u)v}
  \le K\norm{u}\norm{v}.
\]
Taking the supremum over $\norm{v}=1$ gives
\[
  \norm{Dh_p(u)}\le K\norm{u}.
\]
Thus, uniformly in $p$,
\begin{equation}\label{eq:h-Dh-D2h}
  \norm{h_p(u)}\le K\norm{u}^2,
  \qquad
  \norm{Dh_p(u)}\le K\norm{u},
  \qquad
  \norm{D^2h_p(u)}\le K .
\end{equation}
Furthermore, we have the uniform second-order expansion
\begin{equation}\label{eq:h-second-order}
  h_p(u)=\frac12D^2h_p(0)[u,u]+O(\norm{u}^3).
\end{equation}

The volume density in this chart is
\[
  \dd\vol_{\mathcal M}(F_p(u))=\Jac_p(u)\dd u,
\]
where
\[
  \Jac_p(u)=\sqrt{\det G_p(u)},
  \qquad
  G_p(u)=(DF_p(u))^TDF_p(u).
\]
Since $DF_p(u)=I+Dh_p(u)$, and the tangent and normal components are
orthogonal,
\[
  G_p(u)=I+(Dh_p(u))^TDh_p(u).
\]
Set
\[
  A_p(u):=(Dh_p(u))^TDh_p(u).
\]
From \eqref{eq:h-Dh-D2h},
\[
  \norm{A_p(u)}\le  K^2\norm{u}^2.
\]
For small $A$,
\[
  \det(I+A)=1+\operatorname{tr}(A)+O(\norm{A}^2),
  \qquad
  (1+t)^{1/2}=1+\frac12t+O(t^2).
\]
Hence
\begin{equation}\label{eq:Jac-estimate}
  \Jac_p(u)=1+O(\norm{u}^2).
\end{equation}

Also, since $\rho\in C^2({\mathcal M})$ and ${\mathcal M}$ is compact, Taylor's formula on
${\mathcal M}$ gives
\begin{equation}\label{eq:rho-estimate}
  \rho(F_p(u))
  =
  \rho(p)+\ip{\nabla_M\rho(p)}{u}+O(\norm{u}^2),
\end{equation}
uniformly in $p$. 
Indeed, by the definition of the Riemannian gradient,
\[
    \langle \nabla_\mathcal M \rho(p),v\rangle
    =
    d\rho_p(v),
    \qquad v\in T_p\mathcal M.
\]
Hence
\[
    \|\nabla_\mathcal M\rho(p)\|
    =
    \sup_{\substack{v\in T_p\mathcal M\\ \|v\|=1}}
    |d\rho_p(v)|.
\]
Since $\rho\in C^2(\mathcal M)$, the differential $p\mapsto d\rho_p$ is continuous.
Therefore $p\mapsto \|\nabla_\mathcal M\rho(p)\|$ is continuous on the compact
manifold $\mathcal M$, and thus
\[
    C_{\rho,1}
    :=
    \sup_{p\in \mathcal M}\|\nabla_\mathcal M\rho(p)\|
    <\infty.
\]
In particular, for every $p\in \mathcal M$ and $u\in T_p\mathcal M$,
$
    |\langle\nabla_\mathcal M\rho(p),u\rangle|
    \le C_{\rho,1}\|u\|.
$
Hence the weaker estimate
\[
  \rho(F_p(u))=\rho(p)+O(\norm{u})
\]
also holds.

Choose
\begin{equation}\label{eq:R-def}
  R=4\sigma\sqrt{\log(1/\sigma)}.
\end{equation}

Then choose $\sigma_0>0$ so small that
$R<\delta$ for $0<\sigma\le \sigma_0$.

For the rest of the proof we fix $p$, and abbreviate
\[
  F=F_p,
  \qquad
  h=h_p,
  \qquad
  \Jac=\Jac_p.
\]
Define the local sets
\[
  \mathcal M_R:=F(B_R^d(0)),
  \qquad
  \mathcal M_\delta:=F(B_\delta^d(0)).
\]

Finally, by Aamari--Levrard
\cite[Lemma~2(ii)]{AamariLevrard2019}, after possibly shrinking
$\delta$, $\mathcal M_\delta$
satisfies
\[
  \mathcal M\cap B\left(p,\frac{3\delta}{5}\right)
  \subset \mathcal M_{\delta}
\]
uniformly in $p\in \mathcal M$. Hence
\begin{equation}\label{eq:nonlocal-separation}
  y\in \mathcal M\setminus \mathcal M_{\delta}
  \quad\Longrightarrow\quad
  \norm{y-p}^2\ge m_\delta,
  \qquad
  m_\delta:=\left(\frac{3\delta}{5}\right)^2.
\end{equation}

\noindent\textbf{3. Detailed estimate of the denominator.}
Split
\[
  I=I_1+I_2+I_3,
\]
where
\[
\begin{aligned}
  I_1&:=\int_{\mathcal M_R}\psi_\sigma(x-y)\rho(y)\dd\vol_\mathcal M(y),\\
  I_2&:=\int_{\mathcal M_\delta\setminus \mathcal M_R}\psi_\sigma(x-y)\rho(y)\dd\vol_\mathcal M(y),\\
  I_3&:=\int_{{\mathcal M}\setminus \mathcal M_\delta}\psi_\sigma(x-y)\rho(y)\dd\vol_\mathcal M(y).
\end{aligned}
\]
On the chart, since $x=p+\eta$ and $F(u)=p+u+h(u)$,
\[
  x-F(u)=\eta-u-h(u)=(\eta-h(u))-u.
\]
Here $\eta-h(u)\in N_p{\mathcal M}$ and $u\in T_p{\mathcal M}$, so they are orthogonal. Therefore
\begin{equation}\label{eq:distance-expansion}
\begin{aligned}
  \norm{x-F(u)}^2
  &=\norm{\eta-h(u)}^2+\norm{u}^2 \\
  &=\norm{\eta}^2+\norm{u}^2-2\ip{\eta}{h(u)}+\norm{h(u)}^2.
\end{aligned}
\end{equation}
Using $\norm{\eta}\leq C_0\sigma$ and
$\norm{h(u)}\leq K\norm{u}^2$, we obtain
\[
  \bigl|2\ip{\eta}{h(u)}\bigr|
  \leq
  2C_0K\sigma\norm{u}^2,
  \qquad
  \norm{h(u)}^2
  \leq
  K^2\norm{u}^4.
\]
Since $\norm{u}\leq\delta$ and $\sigma$ is small, the last two terms are lower order relative to $\norm{u}^2$. Thus, after decreasing $\delta$ and $\sigma_0$ if necessary,
\begin{equation}\label{eq:distance-two-sided}
  \norm{\eta}^2+1/2\norm{u}^2
  \leq \norm{x-F(u)}^2
  \leq \norm{\eta}^2+3/2\norm{u}^2,
  \qquad \norm{u}\leq\delta.
\end{equation}

For $I_1$, changing variables $y=F(u)$ gives
\[
  I_1=\int_{\norm{u}\leq R}
  \exp\!\left(-\frac{\norm{x-F(u)}^2}{2\sigma^2}\right)
  \rho(F(u))\Jac(u)\dd u.
\]
By $\rho_{\min}\leq\rho\leq\rho_{\max}$
and $\Jac(u)=1+O(\norm{u}^2)$, after shrinking $\delta$ we have
\[
  0<
  \rho_{\min}/2
  \leq
  \rho(F(u))\Jac(u)
  \leq
  3\rho_{\max}/2
  \qquad (\norm{u}\leq\delta).
\]
Using \eqref{eq:distance-two-sided},
\[
\begin{aligned}
  I_1
  &\leq
  \frac{3\rho_{\max}}{2}
  \exp\!\left(-\frac{\norm{\eta}^2}{2\sigma^2}\right)
  \int_{\norm{u}\leq R}
  \exp\!\left(
    -\frac{1/2\norm{u}^2}{2\sigma^2}
  \right)\dd u \\
  &\leq
    \frac{3\rho_{\max}}{2}(4\pi)^{d/2}
  \exp\!\left(-\frac{\norm{\eta}^2}{2\sigma^2}\right)
  \sigma^d,
\end{aligned}
\]
where the last inequality follows from
\eqref{eq:gaussian-moment-scaling}.
For the lower bound,
\[
\begin{aligned}
  I_1
  &\geq
  \rho_{\min}/2
  \exp\!\left(-\frac{\norm{\eta}^2}{2\sigma^2}\right)
  \int_{\norm{u}\leq R}
  \exp\!\left(
    -\frac{3/2\norm{u}^2}{2\sigma^2}
  \right)\dd u \\
  &=
 \rho_{\min}/2
  \exp\!\left(-\frac{\norm{\eta}^2}{2\sigma^2}\right)
  \sigma^d
  \int_{\norm{v}\leq
   4\sqrt{\log(1/\sigma)}}
  \exp\!\left(
    -\frac{3/2\norm{v}^2}{2}
  \right)\dd v .
\end{aligned}
\]
For small $\sigma$, the ball
$\{\norm{v}\leq
4\sqrt{\log(1/\sigma)}\}$
contains $B_1^d(0)$, so
\[
  I_1
  \geq
  \frac{\rho_{\min}}{2}
  \left(
    \int_{\norm{v}\leq1}
    \exp\!\left(-\frac{3\norm{v}^2}{4}\right)\dd v
  \right)
  \exp\!\left(-\frac{\norm{\eta}^2}{2\sigma^2}\right)
  \sigma^d.
\]

Define
\[
  C_I
  :=
  \max\left\{
    1,\,
    \frac{3\rho_{\max}}{2}(4\pi)^{d/2},\,
    \left[
      \frac{\rho_{\min}}{2}
      \int_{\norm{v}\leq1}
      \exp\left(-\frac{3\norm{v}^2}{4}\right)\dd v
    \right]^{-1}
  \right\}.
\]
Then $C_I=C_I(\mathcal M,\rho)$ ,and
\begin{equation}\label{eq:I1-two-sided}
  C_I^{-1}
  \exp\left(-\frac{\norm{\eta}^2}{2\sigma^2}\right)\sigma^d
  \leq I_1
  \leq
  C_I
  \exp\left(-\frac{\norm{\eta}^2}{2\sigma^2}\right)\sigma^d.
\end{equation}

Hence
\begin{equation}\label{eq:I1-asymp}
  I_1\asymp
  \exp\!\left(-\frac{\norm{\eta}^2}{2\sigma^2}\right)\sigma^d.
\end{equation}

For $I_2$, again using \eqref{eq:distance-two-sided},
\[
\begin{aligned}
  I_2
  &\leq
  \frac{3\rho_{\max}}{2}
  \exp\!\left(-\frac{\norm{\eta}^2}{2\sigma^2}\right)
  \int_{R<\norm{u}\leq\delta}
  \exp\!\left(
    -\frac{1/2\norm{u}^2}{2\sigma^2}
  \right)\dd u \\
  &=O\!\left(
  \exp\!\left(-\frac{\norm{\eta}^2}{2\sigma^2}\right)
  \sigma^{d+3}\right).
\end{aligned}
\]
Here, in the last step,
we apply \eqref{eq:tail-R} with $\ell=0$, $N=3$.
Thus
\begin{equation}\label{eq:I2-bound}
  I_2=O\!\left(
  \exp\!\left(-\frac{\norm{\eta}^2}{2\sigma^2}\right)
  \sigma^{d+3}\right).
\end{equation}

For $I_3$, use the separation \eqref{eq:nonlocal-separation}.
Since $M$ is compact, there is
$L_M=L_M(\mathcal M)>0$ such that
$\norm{p-y}\leq L_M$ for all $p,y\in \mathcal M$. For
$y\in \mathcal M\setminus \mathcal M_\delta$,
\[
\begin{aligned}
  \norm{x-y}^2
  &=\norm{p+\eta-y}^2 \\
  &=\norm{p-y}^2+\norm{\eta}^2+2\ip{p-y}{\eta} \\
  &\geq m_\delta+\norm{\eta}^2-2L_MC_0\sigma.
\end{aligned}
\]
Taking $\sigma_0$ smaller if necessary so that
\[
  2L_MC_0\sigma_0\leq\frac{m_\delta}{2},
\]
we obtain
\begin{equation}
    \norm{x-y}^2
  \geq
  \norm{\eta}^2+\frac{m_\delta}{2}.
  \label{eq:distxy}
\end{equation}
Therefore,
\[
\begin{aligned}
  I_3
  &\leq
  \rho_{\max}\operatorname{vol}_\mathcal M(\mathcal M)
  \exp\!\left(-\frac{\norm{\eta}^2}{2\sigma^2}\right)
  \exp\!\left(-\frac{m_\delta}{4\sigma^2}\right) \\
  &=O\!\left(
  \exp\!\left(-\frac{\norm{\eta}^2}{2\sigma^2}\right)
  \sigma^{d+3}\right),
\end{aligned}
\]
because $e^{-m_\delta/(4\sigma^2)}$ is smaller than any power of
$\sigma$. Thus
\begin{equation}\label{eq:I3-bound}
  I_3=O\!\left(
  \exp\!\left(-\frac{\norm{\eta}^2}{2\sigma^2}\right)
  \sigma^{d+3}\right).
\end{equation}
Combining \eqref{eq:I1-asymp}, \eqref{eq:I2-bound}, and \eqref{eq:I3-bound}, we have
\begin{equation}\label{eq:I-total-asymp}
  I=I_1+I_2+I_3
  \asymp
  \exp\!\left(-\frac{\norm{\eta}^2}{2\sigma^2}\right)\sigma^d,
\end{equation}
and more precisely
\begin{equation}\label{eq:RI-bound}
  R_I:=I_2+I_3
  =O\!\left(
  \exp\!\left(-\frac{\norm{\eta}^2}{2\sigma^2}\right)
  \sigma^{d+3}\right).
\end{equation}

\noindent\textbf{4. Reduction of the numerator to the main local piece.}
Split the vector integral $J$ in the same way:
\[
  J=J_1+J_2+J_3,
\]
where
\[
\begin{aligned}
  J_1&:=\int_{\mathcal M_R}y\,\psi_\sigma(x-y)\rho(y)\dd\vol_\mathcal M(y),\\
  J_2&:=\int_{\mathcal M_\delta\setminus \mathcal M_R}y\,\psi_\sigma(x-y)\rho(y)\dd\vol_\mathcal M(y),\\
  J_3&:=\int_{{\mathcal M}\setminus \mathcal M_\delta}y\,\psi_\sigma(x-y)\rho(y)\dd\vol_\mathcal M(y).
\end{aligned}
\]
Since ${\mathcal M}$ is compact, there exists $C_M=C_M({\mathcal M})>0$ such that $\norm{y}\leq C_M$ on ${\mathcal M}$. Hence
\[
  \norm{J_1}\leq C_M I_1,
  \qquad
  \norm{J_2}\leq C_M I_2,
  \qquad
  \norm{J_3}\leq C_M I_3.
\]
Using the denominator estimates above,
\begin{equation}\label{eq:J-main-remainder}
  \norm{J_1}=O\!\left(
  \exp\!\left(-\frac{\norm{\eta}^2}{2\sigma^2}\right)
  \sigma^d\right),
\end{equation}
and
\begin{equation}\label{eq:RJ-bound}
  R_J:=J_2+J_3
  =O\!\left(
  \exp\!\left(-\frac{\norm{\eta}^2}{2\sigma^2}\right)
  \sigma^{d+3}\right).
\end{equation}
Now compare $J/I$ with $J_1/I_1$. Since $I=I_1+R_I$ and $J=J_1+R_J$,
\[
\begin{aligned}
  \frac{J}{I}-\frac{J_1}{I_1}
  &=\frac{J_1+R_J}{I_1+R_I}-\frac{J_1}{I_1}  \\
  &=\frac{I_1(J_1+R_J)-J_1(I_1+R_I)}{I_1(I_1+R_I)} \\
  &=\frac{I_1R_J-J_1R_I}{I_1(I_1+R_I)}.
\end{aligned}
\]
By \eqref{eq:I1-asymp}, \eqref{eq:I-total-asymp}, \eqref{eq:RI-bound}, \eqref{eq:J-main-remainder}, and \eqref{eq:RJ-bound}, there exists some constant $C_R=C_R(\mathcal M,\rho,C_0)$ such that
\[
\begin{aligned}
  \norm{\frac{J}{I}-\frac{J_1}{I_1}}
  &\leq
  \frac{I_1\norm{R_J}+\norm{J_1}|R_I|}{I_1(I_1+R_I)} \\
  &\leq
  \frac{C_RC_I\left(e^{-\norm{\eta}^2/(2\sigma^2)}\sigma^d\right)
  \left(e^{-\norm{\eta}^2/(2\sigma^2)}\sigma^{d+3}\right)}
  {C_I^{-2}\left(e^{-\norm{\eta}^2/(2\sigma^2)}\sigma^d\right)^2} \\
  &\leq C_RC_I^3\sigma^3.
\end{aligned}
\]
Thus it is enough to prove that there exists some constant C such that
\begin{equation}\label{eq:main-local-ratio-goal}
  \norm{\frac{J_1}{I_1}-p}\leq C\sigma^2.
\end{equation}
Indeed, the comparison error is even $O(\sigma^3)$.

\noindent\textbf{5. The main local ratio.}
In the chart,
\[
  J_1=\int_{\norm{u}\leq R}F(u)\,
  \psi_\sigma(x-F(u))\rho(F(u))\Jac(u)\dd u.
\]
Since $F(u)=p+u+h(u)$,
\begin{equation}\label{eq:J1-decomp}
  J_1=pI_1+B_u+B_h,
\end{equation}
where
\[
  B_u:=\int_{\norm{u}\leq R}u\,
  \psi_\sigma(x-F(u))\rho(F(u))\Jac(u)\dd u,
\]
and
\[
  B_h:=\int_{\norm{u}\leq R}h(u)\,
  \psi_\sigma(x-F(u))\rho(F(u))\Jac(u)\dd u.
\]
Therefore
\begin{equation}\label{eq:J1-I1-p}
  \frac{J_1}{I_1}-p=\frac{B_u+B_h}{I_1}.
\end{equation}
We estimate $B_u$ and $B_h$ separately.

First rewrite the Gaussian factor more precisely. From \eqref{eq:distance-expansion},
\[
\begin{aligned}
  \psi_\sigma(x-F(u))
  &=\exp\!\left(-\frac{\norm{\eta}^2+\norm{u}^2-2\ip{\eta}{h(u)}+\norm{h(u)}^2}{2\sigma^2}\right) \\
  &=\exp\!\left(-\frac{\norm{\eta}^2}{2\sigma^2}\right)
    \exp\!\left(-\frac{\norm{u}^2}{2\sigma^2}\right)
    W_\eta(u),
\end{aligned}
\]
where
\begin{equation}\label{eq:W-def}
  W_\eta(u):=
  \exp\!\left(
  \frac{\ip{\eta}{h(u)}-\norm{h(u)}^2/2}{\sigma^2}
  \right).
\end{equation}
For $\norm{u}\leq R$, using $\norm{\eta}\leq C_0\sigma$ and $\norm{h(u)}\leq K\norm{u}^2$, there exists $C_1=C_1(M,C_0)$ such that
\[
  \left|
  \frac{\ip{\eta}{h(u)}-\norm{h(u)}^2/2}{\sigma^2}
  \right|
  \leq C_1\left(\frac{\norm{u}^2}{\sigma}+\frac{\norm{u}^4}{\sigma^2}\right)
  \leq 256C_1\bigl(\sigma\log(1/\sigma)+\sigma^2\log^2(1/\sigma)\bigr).
\]
For small $\sigma$, this is at most a fixed small constant. Hence $|e^t-1|\leq e|t|$ ($|t|\leq 1$) gives
\begin{equation}\label{eq:W-expansion}
  W_\eta(u)
  =1+O\!\left(\frac{\norm{u}^2}{\sigma}+\frac{\norm{u}^4}{\sigma^2}\right)
  \qquad(\norm{u}\leq R).
\end{equation}
Combining \eqref{eq:Jac-estimate}, \eqref{eq:rho-estimate}, and \eqref{eq:W-expansion}, we obtain
\begin{equation}\label{eq:G-expansion}
  W_\eta(u)\rho(F(u))\Jac(u)
  =\rho(p)+\ip{\nabla_M\rho(p)}{u}+E(u),
\end{equation}
where
\begin{equation}\label{eq:E-bound}
  |E(u)|
  \leq C_2\left(
  \norm{u}^2+\frac{\norm{u}^2}{\sigma}+\frac{\norm{u}^4}{\sigma^2}
  \right),
  \qquad \norm{u}\leq R
\end{equation}
and $C_2$ depends on $M,\rho,C_0$.

\medskip
\noindent\emph{Estimate of $B_u$.}
Using \eqref{eq:G-expansion},
\[
\begin{aligned}
  B_u
  &=e^{-\norm{\eta}^2/(2\sigma^2)}
  \int_{\norm{u}\leq R}u
  e^{-\norm{u}^2/(2\sigma^2)}
  \Bigl[\rho(p)+\ip{\nabla_\mathcal M\rho(p)}{u}+E(u)\Bigr]\dd u  \\
  &=:e^{-\norm{\eta}^2/(2\sigma^2)}(B_{u,0}+B_{u,1}+B_{u,E}).
\end{aligned}
\]
The constant part vanishes by oddness, since $B_R^d(0)$ is symmetric:
\begin{equation}\label{eq:Bu0-zero}
  B_{u,0}=\rho(p)
  \int_{\norm{u}\leq R}u e^{-\norm{u}^2/(2\sigma^2)}\dd u=0.
\end{equation}
For the second part, write $g:=\nabla_M\rho(p)$. By \eqref{eq:gaussian-moment-scaling},
\[
  \norm{B_{u,1}}
  \leq \norm{g}
  \int_{\norm{u}\leq R}\norm{u}^2e^{-\norm{u}^2/(2\sigma^2)}\dd u.
\]
Consequently, there exists $C_3=C_3(\rho,M)$, such that
\begin{equation}\label{eq:Bu1-moment}
  \norm{B_{u,1}}\leq C_3\sigma^{d+2}.
\end{equation}
This bound is uniform in $p$, because $\rho\in C^2({\mathcal M})$ and ${\mathcal M}$ is compact.

For the error term, use \eqref{eq:E-bound} and \eqref{eq:gaussian-moment-scaling}, there exists $C_4=C_4(\mathcal M,\rho,C_0)$, such that
\[
\begin{aligned}
  \norm{B_{u,E}}
  &\leq C_2\int_{\norm{u}\leq R}\norm{u}
  \left(\norm{u}^2+\frac{\norm{u}^2}{\sigma}+\frac{\norm{u}^4}{\sigma^2}\right)
  e^{-\norm{u}^2/(2\sigma^2)}\dd u  \\
  &\leq C_4\left(
  \sigma^{d+3}+\sigma^{-1}\sigma^{d+3}+\sigma^{-2}\sigma^{d+5}
  \right)
  \leq 3C_4\sigma^{d+2}.
\end{aligned}
\]
Combining this with \eqref{eq:Bu0-zero} and \eqref{eq:Bu1-moment}, let $C_5=C_3+3C_4,$ we have
\begin{equation}\label{eq:Bu-bound}
  \norm{B_u}
  \leq C_5
  \exp\!\left(-\frac{\norm{\eta}^2}{2\sigma^2}\right)
  \sigma^{d+2}.
\end{equation}

\medskip
\noindent\emph{Estimate of $B_h$.}
The crude bound $\norm{h(u)}\leq K\norm{u}^2$ already gives the right order, but we spell out the second-moment calculation. From \eqref{eq:h-second-order},
\[
  h(u)=\frac12H_p[u,u]+O(\norm{u}^3),
  \qquad
  H_p:=D^2h_p(0).
\]
Therefore, using \eqref{eq:G-expansion},
\[
\begin{aligned}
  B_h
  &=e^{-\norm{\eta}^2/(2\sigma^2)}
  \int_{\norm{u}\leq R}h(u)e^{-\norm{u}^2/(2\sigma^2)}
  \Bigl[\rho(p)+\ip{\nabla_\mathcal M\rho(p)}{u}+E(u)\Bigr]\dd u \\
  &=e^{-\norm{\eta}^2/(2\sigma^2)}(B_{h,0}+B_{h,\mathrm{rem}}),
\end{aligned}
\]
where the leading second-order part is
\[
  B_{h,0}:=\frac{\rho(p)}{2}
  \int_{\norm{u}\leq R}H_p[u,u]
  e^{-\norm{u}^2/(2\sigma^2)}\dd u.
\]

By \eqref{eq:gaussian-moment-scaling}, there exists $C_6=C_6(M,\rho)$ such that
\begin{equation}\label{eq:Bh0-main}
\begin{aligned}
  \norm{B_{h,0}}
  &\leq 
  \frac{\rho_{\max}}{2}\int_{\norm{u}\leq R} K \norm{u}^2e^{-\norm{u}^2/(2\sigma^2)}\dd u
  \leq C_6\sigma^{d+2}.
\end{aligned}
\end{equation}

It remains to check that the omitted terms are no larger. Using 
\[
  \norm{H_p[u,u]}\leq K\norm{u}^2,
  \qquad
  \norm{h(u)-\tfrac12H_p[u,u]}
  \leq C_7\norm{u}^3 \quad \text{for some constant} \quad C_7=C_7(M),
\]
together with $\norm{h(u)}\leq K\norm{u}^2$ and
\eqref{eq:E-bound}, we obtain that there exists $C_8=C_8(\mathcal M,\rho,C_0), C_9=C_9(\mathcal M,\rho,C_0)$ such that
\[
\begin{aligned}
  \norm{B_{h,\mathrm{rem}}}
  &\leq C_8
  \int_{\norm{u}\leq R}
  \Biggl[
    \norm{u}^3
    +\norm{u}^3
    +\norm{u}^4
    +\frac{\norm{u}^4}{\sigma}
    +\frac{\norm{u}^6}{\sigma^2}
  \Biggr]
  e^{-\norm{u}^2/(2\sigma^2)}\dd u \\
  &\leq C_9
  \left(
    \sigma^{d+3}
    +\sigma^{d+4}
    +\sigma^{-1}\sigma^{d+4}
    +\sigma^{-2}\sigma^{d+6}
  \right) \\
  &\leq 4C_9\sigma^{d+3}.
\end{aligned}
\]
Thus, in particular, we can take $C_{10}=C_6+4C_9$ such that
\begin{equation}\label{eq:Bh-bound}
  \norm{B_h}
  \leq C_{10}
  \exp\!\left(-\frac{\norm{\eta}^2}{2\sigma^2}\right)
  \sigma^{d+2}.
\end{equation}

Finally, \eqref{eq:J1-I1-p}, \eqref{eq:Bu-bound}, \eqref{eq:Bh-bound}, and the lower bound in \eqref{eq:I1-asymp} give
\[
  \norm{\frac{J_1}{I_1}-p}
  \leq
  \frac{(C_5+C_{10}) e^{-\norm{\eta}^2/(2\sigma^2)}\sigma^{d+2}}
       {C_I^{-1} e^{-\norm{\eta}^2/(2\sigma^2)}\sigma^d}
  =\frac{C_5+C_{10}}{C_I^{-1}}\sigma^2
\]
This proves \eqref{eq:main-local-ratio-goal}. Combining it with the comparison estimate in Step 4 gives that there exists some constant $C_A=C_A(\mathcal M,\rho,C_0)$ such that
\[
  \norm{\frac{J}{I}-p}\leq C_A\sigma^2.
\]
By \eqref{eq:J-over-I},
\[
  \norm{x+\sigma^2s_\sigma(x)-\pi(x)}\leq C_A\sigma^2,
\]
which is the desired estimate.
\end{proof}

\begin{remark}[Uniform density]
If $\rho$ is constant, then $\nabla_\mathcal M\rho(p)=0$, so $B_{u,1}=0$. The remaining curvature contribution is bounded by \eqref{eq:Bh0-main}, which is sufficient for the uniform $O(\sigma^2)$ projection estimate.
\end{remark}

\newpage
\section{An Empirical Projection Estimate}\label{Appendix B}
Throughout this appendix, we keep the assumptions and notation of Appendix \ref{Appendix A}.  
Define 
\begin{equation}
    I(x):=\int_\mathcal M \psi_\sigma(x-y)\rho(y)\,d\vol_\mathcal M(y),
    \qquad
    J(x):=\int_\mathcal M y\psi_\sigma(x-y)\rho(y)\,d\vol_\mathcal M(y).
    \label{eq:B-IJ-pop}
\end{equation}
For a fixed $x$, we shall often write simply $I$ and $J$.  Appendix \ref{Appendix A} proves
\begin{equation}
    \frac{J(x)}{I(x)}=x+\sigma^2s_\sigma(x),
    \qquad
    \left\|\frac{J(x)}{I(x)}-\pi(x)\right\|\leq C_A\sigma^2.
    \label{eq:B-pop-ratio-A}
\end{equation}
Here $C_A=C_A(M,\rho,C_0)>0$ is the constant from Appendix \ref{Appendix A}.

Let $X_1,\ldots,X_N$ be i.i.d. samples from
\[ 
    \mu(dy)=\rho(y)\,d\vol_\mathcal M(y)
\]
on $\mathcal{M}$.  Define the empirical analogues of the two quantities in
\eqref{eq:B-IJ-pop} by
\begin{equation}
    \widehat I_N(x):=\frac1N\sum_{i=1}^N\psi_\sigma(x-Y_i),
    \qquad
    \widehat J_N(x):=\frac1N\sum_{i=1}^NY_i\psi_\sigma(x-Y_i),
    \label{eq:B-IJ-emp}
\end{equation}
and
\begin{equation}
    \widehat\pi_{\sigma,N}(x):=\frac{\widehat J_N(x)}{\widehat I_N(x)}.
    \label{eq:B-emp-proj-def}
\end{equation}
Thus $\widehat\pi_{\sigma,N}(x)$ is the empirical version of the weighted average
$J(x)/I(x)$ used in Appendix \ref{Appendix A}.

Then we start to prove Theorem \ref{thm:empirical-projection}.
\begin{proof}[Proof of Theorem \ref{thm:empirical-projection}]
After decreasing $\sigma_0$ if necessary, we assume
$\sigma_0\le 1$. All constants below are uniform in
$x\in T_\sigma$ and $0<\sigma\le\sigma_0$.

\noindent\textbf{Step 1. Lower bound for the population denominator.}
The denominator estimate (\ref{eq:I-total-asymp}) in Appendix \ref{Appendix A} gives
\[
    I(x)\asymp \exp\!\left(-\frac{\norm{\eta}^2}{2\sigma^2}\right)\sigma^d.
\]
Since $\norm{\eta}\leq C_0\sigma$, the exponential factor is bounded above and below by
positive constants.  Hence, for some constant $C_{11}=C_{11}(\mathcal M,\rho,C_0)>0$,
\begin{equation}
    C_{11}^{-1}\sigma^d\leq I(x)\leq C_{11}\sigma^d .
    \label{eq:B-I-size}
\end{equation}
Moreover, by the same argument as for $I(x)$, there exists some constant $C_{12}=C_{12}(M,\rho,C_0)>0$ such that
\begin{equation}
    \mathbb{E}\,\psi_\sigma(x-Y)^2
    =\int_\mathcal M \exp\!\left(-\frac{\norm{x-y}^2}{\sigma^2}\right)\rho(y)\,d\vol_\mathcal M(y)
    \leq C_{12}\sigma^d,
    \label{eq:B-weight-second-moment}
\end{equation}

\noindent\textbf{Step 2. Second moment of the centered weighted sample.}
Define
\begin{equation}
    \xi_i(x):=\psi_\sigma(x-Y_i)\left(Y_i-\frac{J(x)}{I(x)}\right).
    \label{eq:B-xi-def}
\end{equation}
Then
\[
    \mathbb{E}\xi_i(x)=J(x)-I(x)\frac{J(x)}{I(x)}=0.
\]
We claim that
\begin{equation}
    \mathbb{E}\norm{\xi_i(x)}^2\leq C_{15}\sigma^{d+2}.
    \label{eq:B-xi-second-moment}
\end{equation}
Indeed, by the definition of $\xi_i(x)$,
\[
    \mathbb{E}\norm{\xi_i(x)}^2
    =
    \int_\mathcal M
    \psi_\sigma(x-y)^2
    \left\|y-\frac{J(x)}{I(x)}\right\|^2
    \rho(y)\,d\vol_\mathcal M(y).
\]
We split the integral into the local part over $F_p(B_\delta^d(0))$ and the
remaining part over $\mathcal M\setminus F_p(B_\delta^d(0))$.

For the local part, use the same tangent-space graph coordinates as in Appendix~\ref{Appendix A}:
\[
    F_p(u)=p+u+h_p(u),\qquad h_p(0)=0,\qquad Dh_p(0)=0,
\]
with
\[
    \norm{h_p(u)}\leq K\norm{u}^2,
    \qquad d\vol_\mathcal M(F_p(u))=\mathcal J_p(u)\,du,
    \qquad \mathcal J_p(u)=1+O(\norm{u}^2).
\]
By \eqref{eq:B-pop-ratio-A},
\[
    \left\|\frac{J(x)}{I(x)}-p\right\|\leq C_A\sigma^2.
\]
Hence, for $\norm{u}\leq\delta$,
\begin{equation}
    \left\|F_p(u)-\frac{J(x)}{I(x)}\right\|
    \leq \norm{u}+\norm{h_p(u)}+\norm{p-\frac{J(x)}{I(x)}}
    \leq C_{13}(\norm{u}+\sigma^2)
    \leq 2C_{13}\sqrt{\norm{u}^2+\sigma^4},
    \label{eq:B-local-distance-to-ratio}
\end{equation}
for some constant $C_{13}=C_{13}(\mathcal M,\rho,C_0)>0$.

Also, by (\ref{eq:distance-two-sided}), 
\[
    \norm{x-F_p(u)}^2
    \geq \norm{\eta}^2+\frac12\norm{u}^2,
    \qquad \norm{u}\leq\delta.
\]
then
\[
    \psi_\sigma(x-F_p(u))^2
    =
    \exp\!\left(-\frac{\norm{x-F_p(u)}^2}{\sigma^2}\right)
     \leq
    \exp\!\left(-\frac{\norm{\eta}^2}{\sigma^2}\right)
    \exp\!\left(-\frac{\norm{u}^2}{2\sigma^2}\right).
\]
Moreover, by the choice of $\delta$ in Appendix \ref{Appendix A},
\[
    \rho(F_p(u))\mathcal J_p(u)
    \le \frac{3\rho_{\max}}{2},
    \qquad \|u\|\le\delta.
\]
Therefore the local contribution to $\mathbb{E}\norm{\xi_i(x)}^2$ is bounded by
\[
    C_{14}
    \exp\!\left(-\frac{\norm{\eta}^2}{\sigma^2}\right)
    \int_{\norm{u}\leq\delta}
    e^{-\norm{u}^2/(2\sigma^2)}
    \bigl(\norm{u}^2+\sigma^4\bigr)\,du,
\]
for some constant $C_{14}=C_{14}(\mathcal M,\rho,C_0)$. 
By Lemma~\ref{lem:gaussian-second-moment},
\[
    \int_{\norm{u}\leq\delta}
    e^{-\norm{u}^2/(2\sigma^2)}
    \bigl(\norm{u}^2+\sigma^4\bigr)\,du
    \leq C\bigl(\sigma^{d+2}+\sigma^{d+4}\bigr).
\]
Hence the local contribution is bounded by
\[
    CC_{14}\bigl(\sigma^{d+2}+\sigma^{d+4}\bigr)
    \leq 2CC_{14}\sigma^{d+2}.
\]

For the contribution from $M\setminus F_p(B_\delta^d(0))$, (\ref{eq:distxy}) gives that
\[
    \norm{x-y}^2
    \geq \norm{\eta}^2+\frac{m_\delta}{2},
    \qquad
    y\in M\setminus F_p(B_\delta^d(0)).
\]
Since $M$ is compact, there exists $C_M=C_M(\mathcal M)>0$ such that
$\norm{y}\leq C_M$ for every $y\in \mathcal M$. Moreover, since $J(x)/I(x)$ is a
weighted average of points of $M$,
$
    \left\|J(x)/I(x)\right\|\leq C_M.
$
Thus
\[
    \left\|y-\frac{J(x)}{I(x)}\right\|\leq 2C_M,
    \qquad y\in \mathcal M.
\]
Consequently, the contribution from
$\mathcal M\setminus F_p(B_\delta^d(0))$ is bounded by
\[
    4C_M^2\rho_{\max}\vol_\mathcal M(\mathcal M)
    \exp\!\left(-\frac{\norm{\eta}^2}{\sigma^2}\right)
    \exp\!\left(-\frac{m_\delta}{2\sigma^2}\right),
\]
which is exponentially small in $\sigma^{-2}$ and hence is
$O(\sigma^{d+2})$. Hence there exists $C_{15}=C_{15}(\mathcal M,\rho,C_0)>0$ such that \eqref{eq:B-xi-second-moment} holds.

Finally, since $0\leq\psi_\sigma\leq1$ and
\[
    \left\|Y_i-\frac{J(x)}{I(x)}\right\|\leq 2C_M,
\]
we have
\begin{equation}
    \norm{\xi_i(x)}
    =
    \psi_\sigma(x-Y_i)
    \left\|Y_i-\frac{J(x)}{I(x)}\right\|
    \leq 2C_M.
    \label{eq:B-xi-bounded}
\end{equation}

\noindent\textbf{Step 3. Concentration for the centered numerator.}
We next invoke the standard scalar Bernstein inequality
\cite[Chapter~2]{BoucheronLugosiMassart2013}.

\begin{lemma}[Scalar Bernstein inequality]
\label{lem:scalar-bernstein}
Let $Z_1,\ldots,Z_N$ be independent real-valued random variables with mean zero.
Assume that there exist constants $v>0$ and $b>0$ such that
\[
    \mathbb E[Z_i^2]\le v,
    \qquad
    |Z_i|\le b
    \quad \text{a.s.}
\]
for every $1\le i\le N$. Then, for every $t\ge 1$, with probability at least
$1-2e^{-t/C_{\mathrm{Ber}}}$,
\[
    \left|
    \frac1N\sum_{i=1}^N Z_i
    \right|
    \le
    C_{\mathrm{Ber}}\left(
    \sqrt{\frac{vt}{N}}
    +
    \frac{bt}{N}
    \right),
\]
where $C_{\mathrm{Ber}}>0$ is an absolute constant.
\end{lemma}

\noindent
Fix $x\in T_\sigma$. For each coordinate $1\le k\le D$, set
\[
    Z_i^{(k)}:=\xi_i^{(k)}(x).
\]
Since $\xi_i(x)$ is mean zero, each $Z_i^{(k)}$ is also mean zero. Moreover,
by \eqref{eq:B-xi-second-moment} and \eqref{eq:B-xi-bounded},
\[
    \mathbb E\bigl[(Z_i^{(k)})^2\bigr]
    =
    \mathbb E\bigl[(\xi_i^{(k)}(x))^2\bigr]
    \le
    \mathbb E\|\xi_i(x)\|^2
    \le
    C_{15}\sigma^{d+2},
\]
and
\[
    |Z_i^{(k)}|
    =
    |\xi_i^{(k)}(x)|
    \le
    \|\xi_i(x)\|
    \le
    2C_M.
\]
Therefore, applying Lemma~\ref{lem:scalar-bernstein} with
\[
    v=C_{15}\sigma^{d+2},
    \qquad
    b=2C_M,
\]
we obtain, for each fixed coordinate $k$, that with probability at least
$1-2e^{-t/C_{\mathrm{Ber}}}$,
\[
    \left|
    \frac1N\sum_{i=1}^N \xi_i^{(k)}(x)
    \right|
    \le
    C_{16}
    \left(
    \sqrt{\frac{\sigma^{d+2}t}{N}}
    +
    \frac{t}{N}
    \right).
\]
where $C_{16}=C_{16}(\mathcal M,\rho,C_0)>0$.  Taking a union bound over the $D$ coordinates gives, with probability at least
$1-2De^{-t/C_{\mathrm{Ber}}}$,
\[
    \max_{1\le k\le D}
    \left|
    \frac1N\sum_{i=1}^N \xi_i^{(k)}(x)
    \right|
    \le
    C_{16}
    \left(
    \sqrt{\frac{\sigma^{d+2}t}{N}}
    +
    \frac{t}{N}
    \right).
\]
Meanwhile we have
\[
    \left\|
    \frac1N\sum_{i=1}^N \xi_i(x)
    \right\|
    \le
    \sqrt D
    \max_{1\le k\le D}
    \left|
    \frac1N\sum_{i=1}^N \xi_i^{(k)}(x)
    \right|.
\]
Absorbing the fixed factor $\sqrt D$ into the constant $C_{17}=C_{17}(\mathcal M,\rho,C_0,D)>0$, we conclude that,
with probability at least $1-2De^{-t/C_{\mathrm{Ber}}}$,
\begin{equation}
      \left\|
    \frac1N\sum_{i=1}^N \xi_i(x)
    \right\|
    \le
    C_{17}
    \left(
    \sqrt{\frac{\sigma^{d+2}t}{N}}
    +
    \frac{t}{N}
    \right).
    \label{eq:B-xi_sun_bound}
\end{equation}

\noindent\textbf{Step 4. Concentration for the empirical denominator.}
Similarly, the random variables $\psi_\sigma(x-Y_i)$ satisfy $0\leq\psi_\sigma(x-Y_i)\leq1$ and,
by \eqref{eq:B-weight-second-moment},
\[
    \operatorname{Var}(\psi_\sigma(x-Y_i))
    \leq \mathbb{E} \psi_\sigma(x-Y_i)^2\leq C_{12}\sigma^d.
\]
Then we use a similar idea to prove and get, with probability at least $1-2e^{-t/C_{\mathrm{Ber}}}$,
\begin{equation}
    \bigl|\widehat I_N(x)-I(x)\bigr|
    \leq C_{18}\left(
        \sqrt{\frac{\sigma^dt}{N}}+\frac{t}{N}
    \right).
    \label{eq:B-I-concentration}
\end{equation}
Here $C_{18}=C_{18}(\mathcal M,\rho,C_0)>0$.  If $t\leq c_0N\sigma^d$, with $c_0=c_0(\mathcal M,\rho,C_0)>0$ sufficiently small so that
$C_{18}(\sqrt{c_0}+c_0)\leq (2C_{11})^{-1}$, then \eqref{eq:B-I-size} and
\eqref{eq:B-I-concentration} imply
\begin{equation}
    \widehat I_N(x)\geq \frac{1}{2C_{11}}\sigma^d.
    \label{eq:B-Ihat-lower}
\end{equation}

\noindent\textbf{Step 5. Ratio estimate.}
Using the definitions of $\widehat I_N(x)$, $\widehat J_N(x)$, and $J(x)/I(x)$,
\begin{align}
    \widehat\pi_{\sigma,N}(x)-\frac{J(x)}{I(x)}
    &=\frac{\widehat J_N(x)-\widehat I_N(x)J(x)/I(x)}{\widehat I_N(x)} \notag\\
    &=\frac{\frac1N\sum_{i=1}^N\psi_\sigma(x-Y_i)\left(Y_i-J(x)/I(x)\right)}
            {\widehat I_N(x)}
      =\frac{\frac1N\sum_{i=1}^N\xi_i(x)}{\widehat I_N(x)} .
    \label{eq:B-ratio-identity}
\end{align}
Combining \eqref{eq:B-xi_sun_bound} and \eqref{eq:B-Ihat-lower}, we obtain
\[
    \left\|\widehat\pi_{\sigma,N}(x)-\frac{J(x)}{I(x)}\right\|
    \leq C_{19}\left(
        \frac{t}{N\sigma^d}
        +\frac{\sqrt{\sigma^{d+2}t/N}}{\sigma^d}
    \right),
\]
where $C_{19}:=2C_{11}C_{17}=C_{19}(M,\rho,C_0,D)$.  Since the two concentration estimates hold simultaneously with probability at least
$1-(2D+2)e^{-t/C_{\mathrm{Ber}}}$, there exists a constant
$C_B=C_B(\mathcal M,\rho,C_0,D)>0$ such that, with probability at least
$1-C_Be^{-t/C_B}$,
\[
    \left\|
        \widehat\pi_{\sigma,N}(x)-\frac{J(x)}{I(x)}
    \right\|
    \le
    C_B\left(
        \frac{t}{N\sigma^d}
        +
        \sqrt{\frac{t}{N\sigma^{d-2}}}
    \right).
\]

Now assume $N\geq C_{B}\sigma^{-(d+3)}$ and choose $t=\sigma^{-1}$.  For sufficiently small
$\sigma$, the condition $t\leq c_0N\sigma^d$ is satisfied.  Then
\[
    \frac{t}{N\sigma^d}\leq C_{B}^{-1}\sigma^2,
    \qquad
    \frac{\sqrt{\sigma^{d+2}t/N}}{\sigma^d}\leq C_{B}^{-1/2}\sigma^2.
\]
Therefore
\[
    \left\|\widehat\pi_{\sigma,N}(x)-\frac{J(x)}{I(x)}\right\|\leq C_{B}\sigma^2
\]
with probability at least $1-C_{B}e^{-1/(C_{B}\sigma)}$.  Finally, by \eqref{eq:B-pop-ratio-A},
\[
    \norm{\widehat\pi_{\sigma,N}(x)-\pi(x)}
    \leq \left\|\widehat\pi_{\sigma,N}(x)-\frac{J(x)}{I(x)}\right\|
       + \left\|\frac{J(x)}{I(x)}-\pi(x)\right\|
    \leq C_{B}\sigma^2.
\]
The proof is complete.
\end{proof}

\newpage

\section{Global Non-Vanishing from the Score-Flow Alignment Loss}\label{Appendix C}

Throughout this appendix, we keep the assumptions and notation of Appendix \ref{Appendix A} and Appendix \ref{Appendix B}.

In this appendix we choose the radius of tubular neighborhood to be
$
r_\sigma:=C_0\sigma,
$
where
$
C_0>\sqrt D.
$
We always take $0<\sigma\le \sigma_0$, with $\sigma_0$ sufficiently small so
that
$
r_\sigma=C_0\sigma<\operatorname{reach}(\mathcal M).
$
Define the closed tubular neighborhood and its exterior by
\begin{equation}
    T_\sigma:=\{x\in\mathbb R^D:dist(x,\mathcal M)\le r_\sigma\}
\qquad
and
\qquad
E_\sigma
:=
\mathbb R^D\setminus \operatorname{int}(T_\sigma)
=
\{x\in\mathbb R^D:dist(x,\mathcal M)\ge r_\sigma\}.
  \label{eq:C-def_Tu}
\end{equation}

We first introduce the learned potential $H:\mathbb R^D\to\mathbb R$. In this appendix, $H$ itself is the potential function to be learned. The local constraint will force $H$ to agree with the squared-distance potential $\frac12 dist(x,\mathcal M)^2$ inside the tubular neighborhood $T_\sigma$, while the global direction loss is used to control $H$ in the exterior region $E_\sigma$.

More precisely, the global direction loss aligns $-\nabla H$ with the score field $s_\sigma=\nabla f_\sigma$. Thus, in the ideal pointwise case, there exists $a(x)>0$ such that
\[
    -\nabla H(x)=a(x)s_\sigma(x),
\]
wherever the two normalized vectors are defined. In particular,
\[
    \langle \nabla H(x),s_\sigma(x)\rangle
    =
    -a(x)\|s_\sigma(x)\|^2
    \le0.
\]
This is the monotonicity condition that will be used along the score flow.

To prove that this monotonicity prevents exterior spurious zeros, we first need some structural information about the score field $s_\sigma=\nabla f_\sigma$. The next lemma records two basic identities: the score is the displacement from $x$ to the Gaussian barycenter, and the Hessian of $f_\sigma$ is determined by the covariance of the Gaussian-weighted measure on $\mathcal{M}$.

\begin{lemma}[Barycenter and Hessian identities]
For each $x\in\mathbb R^D$, to simplify our notation, define $m_\sigma(x):=J(x)/I(x)$, where $I(x)$ and $J(x)$ are defined in \eqref{eq:A-def_IJ}. Equivalently, if
\[
    d\nu_x(y):=
    \frac{\psi_\sigma(x-y)\rho(y)\,d\mathrm{vol}_\mathcal M(y)}{I(x)}
    =
    \frac{\phi_\sigma(x-y)\rho(y)\,d\mathrm{vol}_\mathcal M(y)}{p_\sigma(x)},
\]
then $m_\sigma(x)=\int_\mathcal M y\,d\nu_x(y)$. Define
\[
    \Sigma_\sigma(x):=
    \int_\mathcal M
    (y-m_\sigma(x))(y-m_\sigma(x))^T\,d\nu_x(y).
\]
Then
\begin{equation}
        s_\sigma(x)=\frac{m_\sigma(x)-x}{\sigma^2},
    \qquad
    \nabla^2 f_\sigma(x)=\frac{1}{\sigma^4}\Sigma_\sigma(x)-\frac{1}{\sigma^2}I_D.
    \label{eq:C-Score_and_Hessian}
\end{equation}
\label{lem:C-Score_and_Hessian}
\end{lemma}

\begin{proof}
We have proved the score part in Appendix A.
It remains to prove the Hessian identity. Differentiating the Gaussian kernel twice with respect to $x$, we obtain
\[
    \nabla_x^2\phi_\sigma(x-y)
    =
    \left[
        \frac{(y-x)(y-x)^T}{\sigma^4}
        -
        \frac{1}{\sigma^2}I_D
    \right]\phi_\sigma(x-y).
\]
Therefore,
\[
    \frac{\nabla^2p_\sigma(x)}{p_\sigma(x)}
    =
    \frac{1}{\sigma^4}
    \int_M (y-x)(y-x)^T\,d\nu_x(y)
    -
    \frac{1}{\sigma^2}I_D.
\]
Since $f_\sigma=\log p_\sigma$, we have 
\[
\nabla^2 f_\sigma=\frac{\nabla^2p_\sigma}{p_\sigma}-\frac{\nabla p_\sigma\nabla p_\sigma^T}{p_\sigma^2}.
\]
Using $\nabla p_\sigma(x)/p_\sigma(x)=s_\sigma(x)=(m_\sigma(x)-x)/\sigma^2$, we get
\[
    \nabla^2 f_\sigma(x)
    =
    \frac{1}{\sigma^4}
    \left[
        \int_M (y-x)(y-x)^T\,d\nu_x(y)
        -
        (m_\sigma(x)-x)(m_\sigma(x)-x)^T
    \right]
    -
    \frac{1}{\sigma^2}I_D.
\]
Finally, since $y-x=(y-m_\sigma(x))+(m_\sigma(x)-x)$ and $\int_M (y-m_\sigma(x))\,d\nu_x(y)=0$, the cross terms vanish after integration. Thus the bracketed term is exactly $\Sigma_\sigma(x)$, and therefore
\[
    \nabla^2 f_\sigma(x)
    =
    \frac{1}{\sigma^4}\Sigma_\sigma(x)
    -
    \frac{1}{\sigma^2}I_D.
\]
The proof is complete.
\end{proof}

We now verify that the score flow is defined for all positive and negative times. For each $x\in\mathbb R^D$, let
$t\mapsto\Psi_t(x)$ denote the maximal solution of
\[
    \frac{d}{dt}\Psi_t(x)
    =
    s_\sigma(\Psi_t(x))
    =
    \nabla f_\sigma(\Psi_t(x)),
    \qquad
    \Psi_0(x)=x.
\]
Since $\mu$ is a nonzero finite positive measure and the Gaussian
kernel is strictly positive, $p_\sigma(x)>0$ for every $x\in\mathbb R^D$. Moreover,
\[
    p_\sigma(x)
    =
    \frac{e^{-\|x\|^2/(2\sigma^2)}}{(2\pi\sigma^2)^{D/2}}
    \int_{\mathcal M}
    e^{x\cdot y/\sigma^2-\|y\|^2/(2\sigma^2)}\,d\mu(y).
\]
Since $\mu$ has compact support, the power series of the exponential in $x$ converges absolutely and uniformly in $y\in\mathcal M$ on every bounded neighborhood of $x$, and may be integrated term by term. Thus $p_\sigma$, and hence $f_\sigma=\log p_\sigma$, are real analytic on $\mathbb R^D$. In particular, $s_\sigma=\nabla f_\sigma$ is smooth.

Let
$
    R_M:=\max_{y\in M}\|y\|<\infty.
$
Then the barycenter
$m_\sigma(x)$ satisfies
\[
    \|m_\sigma(x)\|
    =
    \left\|
        \int_M y\,d\nu_x(y)
    \right\|
    \le
    \int_M\|y\|\,d\nu_x(y)
    \le R_M.
\]
Therefore, by Lemma \ref{lem:C-Score_and_Hessian},
\[
    \|s_\sigma(x)\|
    =
    \frac{\|m_\sigma(x)-x\|}{\sigma^2}
    \le
    \frac{R_M+\|x\|}{\sigma^2}.
\]
Thus $s_\sigma$ has at most linear growth.

Let
$
    z:(\alpha,\beta)\to\mathbb R^D
$
be a maximal solution of
$
    \dot z(t)=s_\sigma(z(t)),
    z(0)=x.
$
For $0\le t<\beta$, we have
\[
\begin{aligned}
    \|z(t)\|
    &\le
    \|x\|
    +
    \int_0^t\|s_\sigma(z(u))\|\,du\\
    &\le
    \|x\|
    +
    \frac{1}{\sigma^2}
    \int_0^t
    \bigl(R_M+\|z(u)\|\bigr)\,du.
\end{aligned}
\]
Hence, by Gronwall's inequality,
\[
    \|z(t)\|+R_M
    \le
    \bigl(\|x\|+R_M\bigr)e^{t/\sigma^2}.
\]
In particular, $z(t)$ remains bounded on every bounded positive time interval. The standard continuation theorem for ordinary differential equations therefore shows that $\beta=\infty.$

Applying the same argument to the reversed equation
$
    \dot z(t)=-s_\sigma(z(t))
$
gives that $\alpha=-\infty$. Thus the score flow $\Psi_t(x)$ is defined for every
$
    (t,x)\in\mathbb R\times\mathbb R^D.
$

Moreover, since $s_\sigma$ is smooth, each flow map
$
    \Psi_t:\mathbb R^D\to\mathbb R^D
$
is a smooth diffeomorphism and
$
    \Psi_t^{-1}=\Psi_{-t}.
$

\begin{lemma}[Gaussian smoothing creates no exterior local maxima]
Let $x_*\in\mathbb R^D$ be a local maximum of $f_\sigma=\log p_\sigma$.
Then
\[
dist(x_*,\mathcal M)\le \sqrt D\,\sigma.
\]
Consequently, if $C_0\ge\sqrt D$ in \eqref{eq:C-def_Tu}, then $f_\sigma$ has no local maximum in
$
\operatorname{int}(E_\sigma)
=
\{x:dist(x,\mathcal M)>r_\sigma\}.
$
\label{lem:C-local_max}
\end{lemma}

\begin{proof}
Let $x_*$ be a local maximum of $f_\sigma$. Since $f_\sigma$ is smooth,
\[
\nabla f_\sigma(x_*)=0,
\qquad
\nabla^2 f_\sigma(x_*)\preceq 0.
\]
Here, for symmetric matrices, $A\preceq B$ means that $B-A$ is positive semidefinite.

By Lemma \ref{lem:C-Score_and_Hessian}, we have
\[
\nabla f_\sigma(x_*)=0
\quad
\Longrightarrow
\quad
m_\sigma(x_*)=x_*
\qquad
and
\qquad
\frac{1}{\sigma^4}\Sigma_\sigma(x_*)
-
\frac{1}{\sigma^2}I_D=
\nabla^2 f_\sigma(x_*)
\preceq 0.
\]
Hence we have
$
\Sigma_\sigma(x_*)\preceq \sigma^2 I_D
$
and taking traces gives
\[
\operatorname{tr}\Sigma_\sigma(x_*)\le D\sigma^2.
\]
Notice that for any vector $a\in \mathbb{R}^D,$ we have $tr(aa^T)=\norm{a}^2.$ Then since 
$m_\sigma(x_*)=x_*$,
\[
\operatorname{tr}\Sigma_\sigma(x_*)
=
\int_M
\|y-x_*\|^2\,d\nu_{x_*}(y).
\]
But for every $y\in M$,
$
\|y-x_*\|\ge dist(x_*,\mathcal M).
$
Therefore
\[
\operatorname{tr}\Sigma_\sigma(x_*)
\ge
dist(x_*,\mathcal M)^2.
\]
Combining the two inequalities,
\[
dist(x_*,\mathcal M)^2\le D\sigma^2\quad \Longrightarrow \quad dist(x_*,\mathcal M)\le \sqrt D\,\sigma.
\]

Now suppose $C_0>\sqrt D$. If $x\in\operatorname{int}(E_\sigma)$, then
\[
dist(x,\mathcal M)>r_\sigma=C_0\sigma\ge\sqrt D\,\sigma.
\]
Thus $x$ cannot be a local maximum of $f_\sigma$.
\end{proof}

For $x\in E_\sigma$, define its $\omega$-limit set in the ambient
space by
\[
    \omega(x)
    :=
    \left\{
        y\in\mathbb R^D:
        \text{there exists }t_n\to\infty
        \text{ such that }\Psi_{t_n}(x)\to y
    \right\},
\]
or equivalently,
\[
    \omega(x)
    =
    \bigcap_{n=0}^{\infty}
    \overline{\{\Psi_t(x):t\ge n\}},
\]
where the closure is taken in $\mathbb R^D$.

We call $x\in E_\sigma$ boundary-reachable if its score trajectory
reaches $\partial T_\sigma$ in finite time or has an
$\omega$-limit point on $\partial T_\sigma$. Define
\[
    \mathcal R_\sigma
    :=
    \left\{
        x\in E_\sigma:
        \exists t\ge0
        \text{ such that }
        \Psi_t(x)\in\partial T_\sigma
    \right\}
\]
\[
    \qquad\qquad\qquad
    \cup
    \left\{
        x\in E_\sigma:
        \omega(x)\cap\partial T_\sigma\neq\varnothing
    \right\}.
\]
Observe that  $\partial T_\sigma\subset\mathcal R_\sigma$, because every $x\in\partial T_\sigma$ reaches $\partial T_\sigma$ at time $t=0$.

For an exterior critical point
$x_*\in\operatorname{int}(E_\sigma)$, define its stable set by
\[
    W^s(x_*)
    :=
    \left\{
        x\in\mathbb R^D:
        \lim_{t\to\infty}\Psi_t(x)=x_*
    \right\}.
\]

\begin{lemma}[Non-reachable points lie in stable manifolds]
For the Gaussian score flow $\Psi_t$ and the sets $E_\sigma$ and $\mathcal R_\sigma$ defined above, we have
\[
E_\sigma\setminus \mathcal R_\sigma
\subset
\bigcup_{x_*\in \operatorname{Crit}(f_\sigma)\cap\operatorname{int}(E_\sigma)}
W^s(x_*),
\]
where
\[
\operatorname{Crit}(f_\sigma)
:=
\{x:\nabla f_\sigma(x)=0\}.
\]
\label{lem:C-NRP_in_stable_mani}
\end{lemma}

\begin{proof}
Let $x\in E_\sigma\setminus\mathcal R_\sigma$. Since $\partial T_\sigma\subset\mathcal R_\sigma$, we have
$
    x\in\operatorname{int}(E_\sigma).
$
We claim that the entire forward trajectory remains in $\operatorname{int}(E_\sigma)$. Suppose, to the contrary, that there exists $t_1>0$ such that
$
    \Psi_{t_1}(x)\in\operatorname{int}(T_\sigma).
$
Consider the continuous function
\[
    g(t):=d_M(\Psi_t(x))-r_\sigma.
\]
Since $x\in\operatorname{int}(E_\sigma)$, we have
$
    g(0)>0.
$
On the other hand,
\[
    \Psi_{t_1}(x)\in\operatorname{int}(T_\sigma)
    \quad\Longrightarrow\quad
    g(t_1)<0.
\]
By the intermediate value theorem, there exists $\tau\in(0,t_1)$ such that
$
    g(\tau)=0.
$
Equivalently,
\[
    \Psi_\tau(x)\in\partial T_\sigma.
\]
This would imply $x\in\mathcal R_\sigma$, a contradiction. Hence
\[
    \Psi_t(x)\in\operatorname{int}(E_\sigma)
    \qquad
    \text{for every }t\ge0.
\]
Since $E_\sigma$ is closed, every accumulation point of the forward trajectory belongs to $E_\sigma$. Moreover, $x\notin\mathcal R_\sigma$ implies
$
    \omega(x)\cap\partial T_\sigma=\varnothing.
$
Therefore
\[
    \omega(x)\subset\operatorname{int}(E_\sigma).
\]

We first show that the trajectory is contained in a compact set. Since $\mathcal{M}$ is compact, choose $R_M>0$ such that $\|y\|\le R_M$ for all $y\in M$. For $\|z\|\ge R_M$, we have $\|z-y\|\ge \|z\|-R_M$. Hence, using $\rho\le \rho_{\max}$ and $\operatorname{vol}_M(M)<\infty$,
\[
    p_\sigma(z)
    \le
    (2\pi\sigma^2)^{-D/2}\rho_{\max}\operatorname{vol}_M(M)
    \exp\left(-\frac{(\|z\|-R_M)^2}{2\sigma^2}\right).
\]
Therefore
\[
p_\sigma(z)\rightarrow 0, \qquad f_\sigma(z)=\log p_\sigma(z) \rightarrow -\infty \quad as \quad \norm{z} \rightarrow \infty.
\]
Hence every superlevel set of $f_\sigma$ is bounded.

Along the score flow,
\[
\frac{d}{dt}f_\sigma(\Psi_t(x))
=
\left\langle
\nabla f_\sigma(\Psi_t(x)),
\frac{d}{dt}\Psi_t(x)
\right\rangle
=
\|\nabla f_\sigma(\Psi_t(x))\|^2
=
\|s_\sigma(\Psi_t(x))\|^2
\ge0.
\]
Therefore
\[
f_\sigma(\Psi_t(x))\ge f_\sigma(x),
\qquad t\ge0
\]
Define the superlevel set \[ K_x:=\{z\in\mathbb R^D:f_\sigma(z)\ge f_\sigma(x)\}. \] Then $\Psi_t(x)\in K_x$ for every $t\ge0$. Since $f_\sigma$ is continuous, $K_x=f_\sigma^{-1}([f_\sigma(x),\infty))$ is closed. Moreover, as shown above, $f_\sigma(z)\to-\infty$ as $\|z\|\to\infty$, so $K_x$ is bounded. Hence $K_x$ is compact.

Now let's talk about some properties of $\omega(x).$
\begin{enumerate}[label=\textbf{(\Roman*)}]
    \item \textbf{Non-emptiness.}
    Since $\Psi_t(x)\in K_x$ and $K_x$ is compact, then for any sequence
    $t_n\rightarrow\infty$, there exists a convergent subsequence of
    $\Psi_{t_n}(x)$. Thus $\omega(x)$ is nonempty.

    \item \textbf{Compactness.}
    Since $\omega(x)\subseteq K_x$, then $\omega(x)$ is bounded.
    Since $\omega(x)$ is the countable intersection of closed sets,
    then $\omega(x)$ is closed. Hence $\omega(x)$ is compact.

    \item \textbf{Connectedness.}
    For each $T\in\mathbb Z_+$, set
    \[
        \Gamma_T:=\overline{\{\Psi_t(x):t\ge T\}}.
    \]
    The set $\{\Psi_t(x):t\ge T\}$ is connected, because it is the
    continuous image of the connected interval $[T,\infty)$.
    Hence $\Gamma_T$ is connected. Moreover, the family
    $\{\Gamma_T\}_{T\in\mathbb Z_+}$ is nested: if $T_2\ge T_1$,
    then $\Gamma_{T_2}\subseteq\Gamma_{T_1}$. Since all $\Gamma_T$
    are compact subsets of $K_x$, their nested intersection is connected.
    Therefore
    \[
        \omega(x)=\bigcap_{T\ge0}\Gamma_T
    \]
    is connected.

    \item \textbf{Invariance.}
    We prove that $\Psi_s(\omega(x))=\omega(x)$ for every $s\ge0$.
    First, let $z\in\omega(x)$. Then there exists a sequence
    $t_n\to\infty$ such that $\Psi_{t_n}(x)\to z$. By continuity
    of the flow,
    \[
        \Psi_s(z)
        =\lim_{n\to\infty}\Psi_s(\Psi_{t_n}(x))
        =\lim_{n\to\infty}\Psi_{t_n+s}(x).
    \]
    Since $t_n+s\to\infty$, this shows $\Psi_s(z)\in\omega(x)$.
    Hence $\Psi_s(\omega(x))\subseteq\omega(x)$.

    Conversely, let $z\in\omega(x)$. Choose $t_n\to\infty$ such that
    $\Psi_{t_n}(x)\to z$. For $n$ large enough, $t_n\ge s$.
    Since the trajectory is contained in the compact set $K_x$,
    the sequence $\Psi_{t_n-s}(x)$ has a convergent subsequence.
    Passing to this subsequence, assume $\Psi_{t_n-s}(x)\to w$.
    Because $t_n-s\to\infty$, we have $w\in\omega(x)$.
    By continuity of the flow,
    \[
        \Psi_s(w)
        =\lim_{n\to\infty}\Psi_s(\Psi_{t_n-s}(x))
        =\lim_{n\to\infty}\Psi_{t_n}(x)
        =z.
    \]
    Thus $z\in\Psi_s(\omega(x))$, and so
    $\omega(x)\subseteq\Psi_s(\omega(x))$. Therefore
    $\Psi_s(\omega(x))=\omega(x)$ for every $s\ge0$.
\end{enumerate}

Therefore $\omega(x)$ is nonempty, compact, connected, and invariant under the flow. Since $f_\sigma(\Psi_t(x))$ is monotone nondecreasing and bounded above on $K_x$, the limit
$
\ell
:=
\lim_{t\to\infty}f_\sigma(\Psi_t(x))
$
exists.

For every $y\in\omega(x)$, there exists $t_n\to\infty$ such that
$
\Psi_{t_n}(x)\to y.
$
By continuity,
$
f_\sigma(y)=\ell.
$
Since $\omega(x)$ is invariant, for every $s\ge0$,
$
\Psi_s(y)\in\omega(x).
$
Hence
\[
f_\sigma(\Psi_s(y))=\ell
\qquad
\text{for every }s\ge0.
\]
Differentiating in $s$ gives
\[
0
=
\frac{d}{ds}f_\sigma(\Psi_s(y))
=
\|\nabla f_\sigma(\Psi_s(y))\|^2.
\]
Taking $s=0$, we obtain
$
\nabla f_\sigma(y)=0.
$
Thus
\[
\omega(x)\subset
\operatorname{Crit}(f_\sigma)\cap \operatorname{int}(E_\sigma).
\]

Since $f_\sigma$ is real analytic, we may apply \cite[Theorem~2.2]{AbsilMahonyAndrews2005} with $\phi=-f_\sigma$ and $x(t)=\Psi_t(x)$. Indeed, $\dot x(t)=-\nabla \phi(x(t))$, so
\[
    \frac{d}{dt}\phi(x(t))
    =-\|\nabla \phi(x(t))\|^2
    =-\|\nabla \phi(x(t))\|\,\|\dot x(t)\|,
\]
and
\[
\frac{d}{dt}\phi(x(t))=0 \implies \dot x(t)=-\nabla \phi(x(t))=0,
\]
both of which are the angle condition and weak decrease condition in that theorem holds with constant $\delta=1$. Since $x(t)\in K_x$ and $K_x$ is compact, by that theorem, the alternative of escape to infinity is excluded, and there exists $x_*$ such that
\[
    \lim_{t\to\infty}\Psi_t(x)=x_*.
\]
The limit belongs to $\omega(x)$, which has already been shown to lie in
$\operatorname{Crit}(f_\sigma)\cap\operatorname{int}(E_\sigma)$.
Consequently, $\omega(x)=\{x_*\}$ and $x\in W^s(x_*)$. Hence
\[
    E_\sigma\setminus\mathcal R_\sigma
    \subset
    \bigcup_{x_*\in\operatorname{Crit}(f_\sigma)
        \cap\operatorname{int}(E_\sigma)}
    W^s(x_*).
\]
\end{proof}

\begin{lemma}[Density of boundary-reachable points]
Assume that $C_0>\sqrt D$. Then
\[
    \overline{\mathcal R_\sigma}=E_\sigma.
\]
\label{lem:C-density_of_RP}
\end{lemma}

\begin{proof}
Set
\[
    \mathcal C_\sigma
    :=\operatorname{Crit}(f_\sigma)\cap\operatorname{int}(E_\sigma).
\]
By Lemma~\ref{lem:C-NRP_in_stable_mani},
\[
    E_\sigma\setminus\mathcal R_\sigma
    \subset\bigcup_{x_*\in\mathcal C_\sigma}W^s(x_*).
\]
If $\mathcal C_\sigma=\varnothing$, then $\mathcal R_\sigma=E_\sigma$, and the conclusion follows immediately. Now, assume that $\mathcal C_\sigma\ne\varnothing$.

Fix $x_*\in\mathcal C_\sigma$ and write
$A_*:=\nabla^2f_\sigma(x_*)$.
By Lemma~\ref{lem:C-Score_and_Hessian},
$m_\sigma(x_*)=x_*$, and therefore
\[
\begin{aligned}
    \operatorname{tr}A_*
    &=\frac{1}{\sigma^4}
      \int_{\mathcal M}\|y-x_*\|^2\,d\nu_{x_*}(y)
      -\frac{D}{\sigma^2}\\
    &\ge\frac{\operatorname{dist}(x_*,\mathcal M)^2-D\sigma^2}{\sigma^4}
     \ge\frac{C_0^2-D}{\sigma^2}>0.
\end{aligned}
\]
Since $A_*$ is symmetric,
\[
    \lambda_{\max}(A_*)
    \ge\frac{\operatorname{tr}A_*}{D}
    \ge\frac{C_0^2-D}{D\sigma^2}>0.
\]
Thus every exterior critical point has a strictly unstable linear
direction for the score flow, even when its Hessian is singular.

Consider the time-one map $F:=\Psi_1$, which is a smooth
diffeomorphism of $\mathbb R^D$, with inverse $F^{-1}=\Psi_{-1}$.
Since $x_*$ is an equilibrium, $F(x_*)=x_*$.
The variational equation at this equilibrium is
$\frac{d}{dt}D_x\Psi_t(x_*)=A_*D_x\Psi_t(x_*)$, with
$D_x\Psi_0(x_*)=I_D$. Hence
\[
    DF(x_*)=e^{A_*}.
\]
The eigenvalues of $DF(x_*)$ are therefore $e^{\lambda_j(A_*)}$.
Let $k_*$ be the number of nonpositive eigenvalues of $A_*$,
counted with multiplicity. Since $A_*$ has a positive eigenvalue,
$k_*\le D-1$.

By the center-stable manifold theorem, there exist an open neighborhood
$U_*$ of $x_*$, which we may shrink to lie in
$\operatorname{int}(E_\sigma)$, and a $k_*$-dimensional
$C^1$ embedded local center-stable manifold
$W^{cs}_{\mathrm{loc}}(x_*)$, such that
\[
    F^n(z)\in U_*\ \text{for every integer }n\ge0
    \quad\Longrightarrow\quad
    z\in W^{cs}_{\mathrm{loc}}(x_*).
\]
Here the center-stable directions correspond to the eigenvalues of
$DF(x_*)$ with modulus at most $1$, or equivalently to the
nonpositive eigenvalues of $A_*$.

We next relate this local manifold to the stable set $W^s(x_*)$.
If $x\in W^s(x_*)$, then $\Psi_t(x)\to x_*$, so the trajectory
eventually remains in $U_*$. For some integer $n\ge0$,
$F^k(\Psi_n(x))=\Psi_{n+k}(x)\in U_*$ for every integer $k\ge0$.
The preceding property gives
$\Psi_n(x)\in W^{cs}_{\mathrm{loc}}(x_*)$. Consequently,
\[
    W^s(x_*)
    \subset\bigcup_{n=0}^{\infty}
    \Psi_{-n}\bigl(W^{cs}_{\mathrm{loc}}(x_*)\bigr).
\]
Let $\mathcal L^D$ denote $D$-dimensional Lebesgue measure on
$\mathbb R^D$. Each manifold in this countable union has dimension
$k_*\le D-1$, since $\Psi_{-n}$ is a smooth diffeomorphism.
Thus $\mathcal L^D(W^s(x_*))=0$.

The critical set $\mathcal C_\sigma$ need not be countable, we therefore use a countable-cover argument to control all its stable sets simultaneously.
For each $x_*\in\mathcal C_\sigma$, choose $U_*$ and
$W^{cs}_{\mathrm{loc}}(x_*)$ as above.
Since $\mathbb R^D$ is second countable, this open cover of
$\mathcal C_\sigma$ has an at most countable subcover
$\{U_i\}_{i\in\mathcal I}$, where $\mathcal I\subseteq\mathbb N$.
Write $W_i^{cs}$ for the local center-stable manifold associated
with $U_i$.

Let $x\in E_\sigma\setminus\mathcal R_\sigma$.
By Lemma~\ref{lem:C-NRP_in_stable_mani}, its trajectory converges to
some $x_*\in\mathcal C_\sigma$.
Choose $i\in\mathcal I$ with $x_*\in U_i$.
Since $U_i$ is open, there exists an integer $N\ge0$ such that
$\Psi_t(x)\in U_i$ for every $t\ge N$.
Hence all forward iterates of $F^N(x)$ remain in $U_i$, and the
center-stable manifold property yields $F^N(x)\in W_i^{cs}$.
Therefore
\[
    E_\sigma\setminus\mathcal R_\sigma
    \subset\bigcup_{i\in\mathcal I}\ \bigcup_{N=0}^{\infty}
    \Psi_{-N}(W_i^{cs}).
\]
Every set on the right is an embedded submanifold of dimension at most
$D-1$, and hence is Lebesgue-null. The union is countable, so
\[
    \mathcal L^D(E_\sigma\setminus\mathcal R_\sigma)=0.
\]

It remains to prove the density of $\mathcal R_\sigma$ in $E_\sigma$.
Suppose, to the contrary, that
$\overline{\mathcal R_\sigma}\neq E_\sigma$.
Then there exists
$x\in E_\sigma\setminus\overline{\mathcal R_\sigma}$.
Since
$\partial T_\sigma\subset\mathcal R_\sigma
\subset\overline{\mathcal R_\sigma}$,
we have $x\in\operatorname{int}(E_\sigma)$.
Therefore, for some $\varepsilon>0$,
\[
    B(x,\varepsilon)\subset \operatorname{int}(E_\sigma)\setminus\overline{\mathcal R_\sigma} \subset E_\sigma\setminus\mathcal R_\sigma,
\]
since $\operatorname{int}(E_\sigma)\setminus\overline{\mathcal R_\sigma}$ is open. However, $B(x,\varepsilon)$ has positive $D$-dimensional Lebesgue
measure, contradicting
$\mathcal L^D(E_\sigma\setminus\mathcal R_\sigma)=0$.
Hence
\[
    \overline{\mathcal R_\sigma}=E_\sigma.
\]
\end{proof}

We now prove Theorem~\ref{thm:global-nonvanishing}.

\begin{proof}[Proof of Theorem~\ref{thm:global-nonvanishing}]
We first prove the claim inside the tubular neighborhood. If $x\in T_\sigma$, then by \textnormal{(C1)}, $H(x)=\frac12 dist(x,\mathcal M)^2$. Therefore $H(x)=0$ if and only if $dist(x,\mathcal M)=0$, which is equivalent to $x\in \mathcal M$. Thus
\[
    H^{-1}(0)\cap T_\sigma=\mathcal M.
\]

It remains to prove that $H$ has no zeros in $E_\sigma$. By Lemma \ref{lem:C-density_of_RP},
\[
    \overline{\mathcal R_\sigma}=E_\sigma.
\]
We first show that $H$ is uniformly positive on $\mathcal R_\sigma$. Let $x\in\mathcal R_\sigma$ and without loss of generality, assume $x\in\mathcal R_\sigma\setminus\partial T_\sigma$. We distinguish two cases.

\begin{enumerate}[
    label=\textnormal{Case \arabic*:},
    leftmargin=*,
    itemsep=1em
]
\item \textnormal{The score flow reaches
$\partial T_\sigma$ in finite time.}

In this case
$
    A_x
    :=
    \left\{
        t\ge0:
        \Psi_t(x)\in\partial T_\sigma
    \right\}
$
is nonempty, and define the first hitting time
$
 \tau_x
    :=
    \inf A_x.
$
Since
$
    t\longmapsto d_{\mathcal M}(\Psi_t(x))
$
is continuous, the set $A_x$ is closed. Hence
\[
    \Psi_{\tau_x}(x)\in\partial T_\sigma.
\]
Moreover,
\[
    \Psi_t(x)\in\operatorname{int}(E_\sigma)
    \qquad
    \text{for every }0\le t<\tau_x.
\]

By \textnormal{(C2)},
\[
    \frac{d}{dt}H(\Psi_t(x))
    =
    \langle
        \nabla H(\Psi_t(x)),
        s_\sigma(\Psi_t(x))
    \rangle
    \le0
\]
for $0\le t<\tau_x$. Integrating and using continuity at
$t=\tau_x$, we obtain
\[
    H(\Psi_{\tau_x}(x))-H(x)
    =
    \int_0^{\tau_x}
    \langle
        \nabla H(\Psi_t(x)),
        s_\sigma(\Psi_t(x))
    \rangle\,dt
    \le0.
\]
Therefore
\[
    H(x)\ge H(\Psi_{\tau_x}(x)).
\]
Since
$
    \Psi_{\tau_x}(x)\in\partial T_\sigma,
$
condition \textnormal{(C1)} gives
$
    H(\Psi_{\tau_x}(x))
    =
    \frac12r_\sigma^2.
$
Thus
\[
    H(x)\ge\frac12r_\sigma^2.
\]

\item \textnormal{The score flow does not reach
$\partial T_\sigma$ in finite time.}

In this case $A_x=\varnothing$. Since
$x\in\mathcal R_\sigma$, the definition of
$\mathcal R_\sigma$ implies that
\[
    \omega(x)\cap\partial T_\sigma\neq\varnothing.
\]
Choose
$
    y\in\omega(x)\cap\partial T_\sigma.
$
Then there exists $t_n\to\infty$ such that
$
    \Psi_{t_n}(x)\to y.
$

Since the trajectory never reaches $\partial T_\sigma$, continuity
implies
\[
    \Psi_t(x)\in\operatorname{int}(E_\sigma)
    \qquad
    \text{for every }t\ge0.
\]
Consequently, by \textnormal{(C2)},
\[
    \frac{d}{dt}H(\Psi_t(x))\le0
    \qquad
    \text{for every }t\ge0.
\]
Thus
\[
    H(x)\ge H(\Psi_{t_n}(x))
    \qquad
    \text{for every }n.
\]
Passing to the limit and using continuity of $H$, we obtain
\[
    H(x)\ge H(y).
\]
Since $y\in\partial T_\sigma$, condition
\textnormal{(C1)} gives
$
    H(y)=\frac12r_\sigma^2.
$
Therefore
\[
    H(x)\ge\frac12r_\sigma^2.
\]
\end{enumerate}
Thus we have proved that
\[
    H(x)\ge\frac12r_\sigma^2
    \qquad
    \text{for every }x\in\mathcal R_\sigma.
\]

Now let $x\in E_\sigma$. Since
$
    \overline{\mathcal R_\sigma}=E_\sigma,
$
there exists a sequence $x_n\in\mathcal R_\sigma$ such that
$
    x_n\to x.
$
By continuity of $H$,
\[
    H(x)
    =
    \lim_{n\to\infty}H(x_n)
    \ge
    \frac12r_\sigma^2.
\]
Hence
\[
    H(x)\ge\frac12r_\sigma^2
    \qquad
    \text{for every }x\in E_\sigma.
\]

Together with
$
    H^{-1}(0)\cap T_\sigma=\mathcal M,
$
this gives
\[
    H^{-1}(0)=\mathcal M.
\]
The proof is complete.
\end{proof}

\newpage
\section*{Data and Code Availability}
The code and data are available at
\par\smallskip\noindent
\url{https://github.com/zhangshiliang502-droid/score-guided-reconstruction}.

\end{document}